\documentclass[final,5p,times,twocolumn,authoryear]{elsarticle}
\usepackage[T1]{fontenc}

\usepackage{amsmath,amssymb}
\usepackage{graphicx}
\usepackage{booktabs}
\usepackage{multirow}
\usepackage{array}
\usepackage{adjustbox}
\usepackage{enumitem}
\usepackage{placeins}

\usepackage{xcolor}
\usepackage{microtype}
\usepackage{url}
\usepackage{xurl}
\usepackage{hyperref}
\usepackage{siunitx}
\usepackage{longtable}
\usepackage{tabularx}
\usepackage{caption}
\usepackage{balance}
\ifdefined\pdfminorversion
\else
  
\fi

\graphicspath{{figures/}}
\hypersetup{colorlinks=true,linkcolor=black,citecolor=black,urlcolor=blue}
\journal{Computerized Medical Imaging and Graphics}
\biboptions{authoryear,round}
\setlist[enumerate]{leftmargin=*,itemsep=2pt,topsep=3pt}
\newcommand{\cmigtablefont}{\fontsize{8.5pt}{10pt}\selectfont}
\newcommand{\cmigtablesetup}{%
  \cmigtablefont
  \renewcommand{\arraystretch}{1.12}%
  \setlength{\tabcolsep}{2.5pt}%
}

\AtBeginDocument{\raggedbottom}

\newcommand{\MainAcc}{97.90$\pm$0.22\%}
\newcommand{\MainFone}{97.94$\pm$0.25\%}

\begin{document}

\begin{frontmatter}
\date{December 11, 2026}

\title{A Pruned Multi-Scale Large-Kernel CNN for Data-Limited Brain Tumor MRI Classification}

\author[inst2]{Do-Gyeom Kim}
\author[inst1]{Sung Hoon Jung\corref{cor1}}
\ead{shjung@hansung.ac.kr}
\cortext[cor1]{Corresponding author.}

\affiliation[inst2]{
  organization={Intelligent System Track, Hansung University},
  addressline={116 Samseongyo-ro 16-gil, Seongbuk-gu},
  postcode={02876},
  city={Seoul},
  country={Republic of Korea}
}

\affiliation[inst1]{
  organization={Department of Applied Artificial Intelligence, Hansung University},
  addressline={116 Samseongyo-ro 16-gil, Seongbuk-gu},
  postcode={02876},
  city={Seoul},
  country={Republic of Korea}
}

\begin{abstract}
Medical image classification often requires capturing both fine-grained lesion characteristics and long-range contextual information from limited labeled data. However, conventional CNN architectures primarily expand the receptive field through deeper networks and repeated downsampling, which limits effective multi-scale context modeling while increasing model complexity and the risk of overfitting. To address these challenges, we propose PMSLK-Net, a shallow pruned multi-scale large-kernel CNN specifically designed for data-limited medical image classification. PMSLK-Net employs parallel $3\times3$, $9\times9$, and $15\times15$ convolutional branches to capture complementary local-to-regional features at early high-resolution stages. To improve parameter efficiency and reduce overfitting, magnitude-based unstructured pruning is applied to the large-kernel branches, followed by retraining. Experimental results on the cleaned BRISC2025 brain tumor MRI dataset demonstrate that PMSLK-Net achieves the highest mean performance among the evaluated CNN, Transformer, and hybrid models trained from scratch, reaching $97.90 \pm 0.22$\% accuracy and $97.94 \pm 0.25$\% macro-F1 score. Ablation and reduced-data studies confirm that our multi-scale design and pruning strategy maintain robust performance even under severe data scarcity. Furthermore, consistent improvements on the independent PMRAM brain MRI dataset, the Barcelona peripheral blood cell (PBC) dataset, and ImageNet subsets (Imagenette-4 and Imagewoof-4) demonstrate that PMSLK-Net learns highly generalizable local-to-regional representations that easily transfer across diverse visual domains.
\end{abstract}

\end{frontmatter}

\section{Introduction}
\label{sec:introduction}

Medical image classification supports computer-aided diagnosis by helping clinicians identify disease-related patterns. Deep learning, particularly convolutional neural networks (CNNs), has advanced many medical image analysis tasks \citep{litjens2017survey}. The development of these models is often constrained by data scarcity and limited annotations, because medical image acquisition and expert annotation are expensive and time-consuming \citep{qu2022label,liu2024datalimited}. Within this limited-data setting, network design must account for both fine-grained lesion characteristics and broader anatomical context.

CNNs commonly acquire broader spatial context by stacking convolutions and progressively reducing feature-map resolution \citep{he2016deep,huang2017densely}. As their receptive fields expand, information from larger spatial regions becomes available to deeper layers. Integrating different spatial ranges at an earlier stage allows local and broader information to interact before further downsampling. This provides a basis for incorporating contextual information into the early layers of a shallow network.

Parallel convolutional branches offer a practical way to implement this integration. Inception combines transformations with different spatial supports within a single block \citep{szegedy2015going}. Large-kernel CNNs further demonstrate how larger kernels can expand the effective receptive field (ERF) and aggregate broader spatial information \citep{ding2022replknet,liu2023slak}. Combining small and large kernels in parallel makes these different spatial ranges available at the same feature-map resolution.

Compared with smaller-kernel branches of the same convolution type and input and output channel counts, dense large-kernel branches contain more weights to learn from the available labeled data. Magnitude-based pruning provides a way to reduce active connections by removing weights with small absolute values and subsequently retraining the remaining network \citep{han2015learning,han2016deep}. Applying this procedure selectively to the larger-kernel branches reduces their connectivity while retaining a dense small-kernel pathway.

We propose PMSLK-Net, a shallow pruned multi-scale large-kernel CNN for data-limited domains, with a focus on medical image classification. Following an initial convolutional stem, PMSLK-Net combines parallel $3\times3$, $9\times9$, and $15\times15$ branches to learn local-to-regional representations at early high-resolution stages. Their outputs are fused into a shared representation. Magnitude-based unstructured pruning is applied to the $9\times9$ and $15\times15$ branches, followed by retraining, while the $3\times3$ branch remains dense.

Here we evaluate PMSLK-Net on the BRISC2025 brain tumor MRI dataset against the evaluated CNN, Transformer, and hybrid baselines trained from scratch on shared data partitions. Under the model-specific training recipes, PMSLK-Net achieves the highest mean accuracy and macro-F1 among the evaluated models, reaching $97.90 \pm 0.22$\% accuracy and $97.94 \pm 0.25$\% macro-F1 across five seeds. To determine how performance depends on the amount of labeled data, we conduct experiments with progressively smaller training and validation sets. In these reduced-data experiments, PMSLK-Net achieves the highest mean accuracy among the compared models when both sets are reduced to 5\% and 50\% of their original sizes.

To examine the design underlying these results, architectural and pruning ablations compare branch composition, connection density, pruning granularity (individual weights or whole filters), downsampling, and readout choices. ERF analysis compares input sensitivity in early and later feature maps to assess when broad spatial sensitivity becomes available. To examine how the model captures long-range spatial dependencies, we use synthetic images with separated visual cues to test how initial spatial support and readout affect recognition of their arrangement. Finally, we evaluate the design across domains by training the same architecture separately on PMRAM brain MRI, Barcelona peripheral blood cell (PBC) microscopy, and two natural-image subsets.

\section{Related work}
\label{sec:related}

\subsection{Multi-scale and large-kernel convolution}

Multi-scale convolution allows features with different spatial extents to be learned within the same layer. Inception implements this idea through parallel transformations whose outputs are concatenated into a shared representation \citep{szegedy2015going}. The combination of these outputs can also adapt to the input: Selective Kernel Networks use attention to adjust the contributions of branches with different receptive-field sizes \citep{li2019selective}. These approaches establish branch composition and feature fusion as design choices for integrating information across spatial scales.

The spatial information available to each branch also depends on the area covered by its convolutions. Large-kernel research addresses this aspect directly. RepLKNet uses large depthwise convolutions with structural re-parameterization to extend spatial support, while SLaK combines kernel factorization and dynamic sparsity to accommodate still larger kernels \citep{ding2022replknet,liu2023slak}. InceptionNeXt distributes channels among small square kernels, horizontal and vertical band kernels, and an identity path to improve the speed--accuracy trade-off \citep{yu2024inceptionnext}.

To evaluate how these architectural choices shape the spatial sensitivity of learned features, ERF analysis is widely used. \citet{luo2016effective} showed that input influence is unevenly distributed within a unit's theoretical receptive field. RepLKNet subsequently used ERF analysis to examine the broader input sensitivity associated with large-kernel models \citep{ding2022replknet}.

\subsection{Pruning and limited-data recognition}

Larger kernels increase the weight count of dense convolutions at fixed channel widths, motivating pruning to reduce active connections. Magnitude-based pruning removes weights with small absolute values, while subsequent retraining allows the remaining weights to adapt to the sparse structure and recover predictive performance \citep{han2015learning,han2016deep}. Filter pruning is a form of structured pruning that removes entire output filters and their associated feature maps \citep{li2017pruning}. In the main PMSLK-Net configuration, we apply unstructured pruning to individual weights within each large-kernel branch and retain its channel dimensions.

In data-limited settings, high-capacity models can be prone to overfitting, making it difficult to learn representations that generalize to unseen samples \citep{srivastava2014dropout}. This challenge is particularly relevant to medical image analysis, where obtaining expert annotations is costly and time-consuming, and sufficiently large labeled datasets are often unavailable \citep{tajbakhsh2016convolutional}. Under these conditions, pruning may serve not only as a compression technique but also as a form of regularization. For example, sparse subnetworks obtained through iterative pruning have outperformed their dense counterparts in the limited-data settings examined by \citet{varma2022sparse}. This motivates examining how sparse connectivity in large-kernel branches affects classification when labeled data are limited.

\begin{figure*}[!t]
\centering
\includegraphics[width=\textwidth]{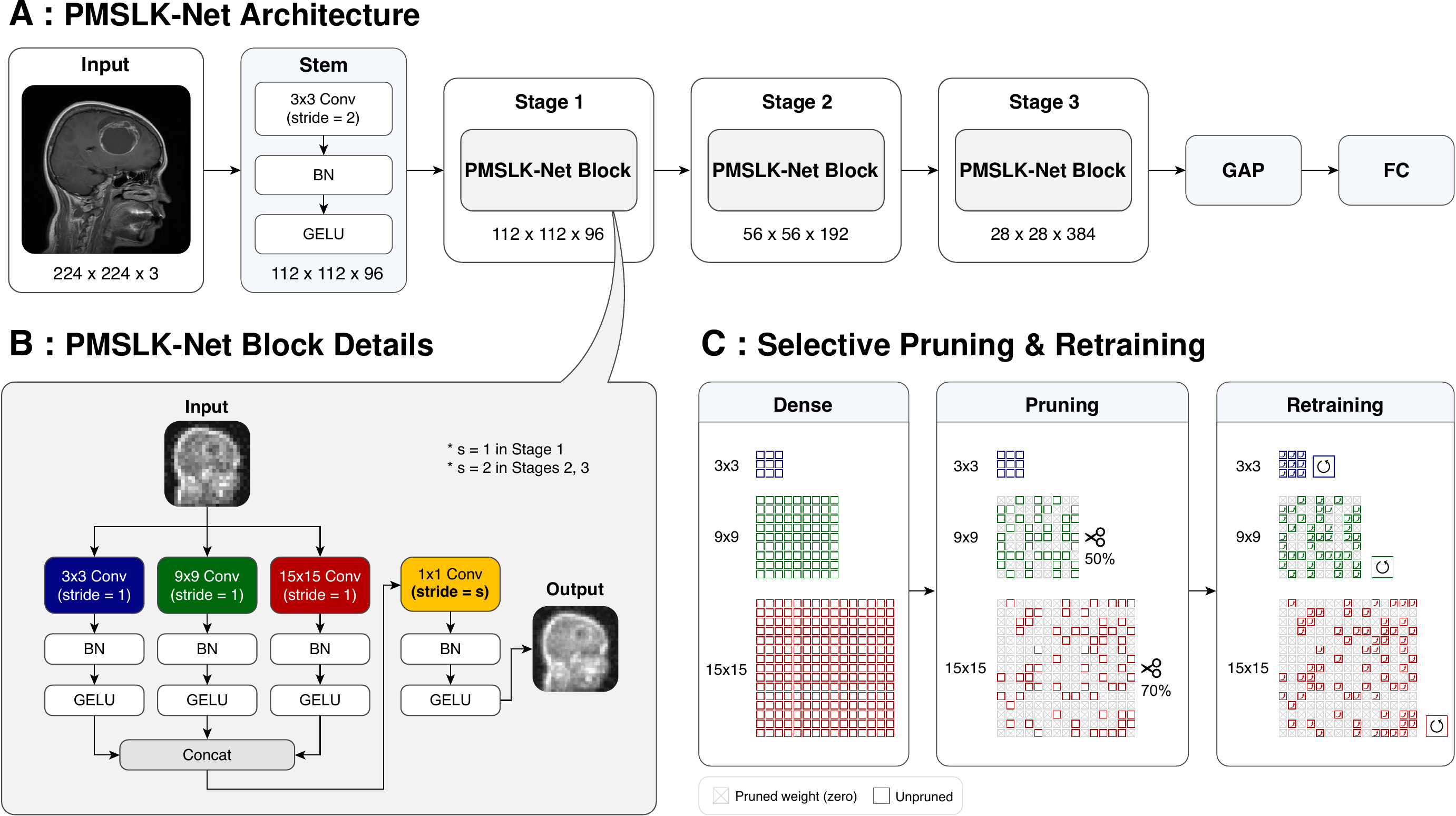}
\caption{PMSLK-Net architecture and selective pruning. (A) Single stride-2 stem, three multi-scale stages, and GAP classifier. (B) Parallel spatial branches followed by concatenation and $1\times1$ fusion. (C) Schematic of the representative 50/70 configuration. Colored squares show retained weights. The notation $a/b$ gives the percentages of weights removed from each $9\times9$ and $15\times15$ tensor, respectively. The $3\times3$ pathways remain dense, and masks remain fixed during retraining.}
\label{fig:overview}
\end{figure*}

\section{Materials and methods}
\label{sec:methods}

\subsection{PMSLK-Net architecture}
\label{subsec:architecture}
PMSLK-Net processes a $224\times224$ three-channel image through a single convolutional stem, three multi-scale stages, and a classification head (Fig.~\ref{fig:overview}). The stem uses a $3\times3$ convolution with stride 2 and 96 output channels, followed by batch normalization (BN) and a Gaussian error linear unit (GELU) activation.

Each multi-scale stage applies parallel $3\times3$, $9\times9$, and $15\times15$ convolutions to the same input. All branches use stride 1 and symmetric zero padding, and each produces one third of the stage's output channels. Their outputs are concatenated along the channel dimension and fused by a $1\times1$ convolution. BN and GELU follow every branch convolution and fusion projection. Stage widths are 96, 192, and 384 channels. Fusion uses stride 1 in Stage~1 and stride 2 in Stages~2--3, producing outputs of $112\times112\times96$, $56\times56\times192$, and $28\times28\times384$. The first stage therefore combines different spatial ranges at $112\times112$.

Global average pooling (GAP) reduces the final feature maps to 384 values, which a 384-to-4 linear layer maps to class logits. Spatial convolutions mix input channels, and all convolutional biases are disabled. The four-class model has 10,845,028 trainable scalar parameters. 

\begin{samepage}
For stage input $\mathbf X$ and output width $C$, the $C/3$-channel branches and their fusion are defined as
\begin{align}
\mathbf B_k &= \operatorname{GELU}(\operatorname{BN}(\operatorname{Conv}_{k}(\mathbf X))), \\
\mathbf Y &= \operatorname{GELU}(\operatorname{BN}(\operatorname{Conv}_{1}^{(s)}
 [\mathbf B_3;\mathbf B_9;\mathbf B_{15}])),
\end{align}\nopagebreak[4]
where $k\in\{3,9,15\}$, brackets indicate concatenation along the channel dimension, and $s$ denotes the fusion stride: $s=1$ in Stage~1 and $s=2$ in Stages~2--3.
\end{samepage}

\subsection{BRISC2025 preparation and training protocol}
\label{subsec:data_protocol}
The official BRISC2025 classification release contains 5,000 training and 1,000 test images in four categories: glioma, meningioma, no tumor, and pituitary tumor \citep{fateh2026brisc}. Released labels were retained. The ``no tumor'' class includes images of healthy brains and images with non-neoplastic space-occupying lesions. Image duplication in BRISC2025 has also been reported \citep{huang2026near}. To remove repeated images, we compared decoded RGB image dimensions and pixel values before resizing, identifying exact matches within and across the supplied training and test partitions.

We removed 101 test images matching training images, then five within-test duplicates and 38 within-training duplicates, for a total of 144 removals. The resulting partitions, comprising 894 test and 4,962 development images, formed the basis for all BRISC2025 experiments in this study. A fixed stratified 80/20 split yielded 3,969 training and 993 validation images; Supplementary Section~S1 specifies the deduplication and split implementation.

Table~\ref{tab:main_partitions} lists the retained images by class and partition.

\begin{table}[!htbp]
\centering
\caption{BRISC2025 image counts. A stratified 80/20 split of the 4,962 retained development images gives the fixed training and validation partitions.}
\label{tab:main_partitions}
\cmigtablesetup
\begin{tabular*}{\columnwidth}{@{\extracolsep{\fill}}lrrr@{}}
\toprule
\textbf{Class} & \textbf{Training} & \textbf{Validation} & \textbf{Test} \\
\midrule
Glioma & 918 & 229 & 253 \\
Meningioma & 1,049 & 263 & 207 \\
No tumor & 846 & 212 & 139 \\
Pituitary & 1,156 & 289 & 295 \\
\textbf{Total} & \textbf{3,969} & \textbf{993} & \textbf{894} \\
\bottomrule
\end{tabular*}

\end{table}

To compare classification performance across different feature-extraction strategies, we selected fourteen baselines spanning residual and densely connected CNNs, efficient and multi-branch convolutional models, large-kernel CNNs, and Transformer-based models. Supplementary Table~S1 lists their implementations and original publications.

Images were converted to RGB, resized to $224\times224$, and scaled to $[0,1]$, without augmentation or channel-wise standardization. Each MRI model was trained from scratch with five random seeds. Data partitions were fixed across models and runs, while the seeds varied model initialization and training order. We used a common initial training recipe to limit differences in optimization conditions across models. This recipe used cross-entropy loss and AdamW \citep{loshchilov2019adamw}, with constant learning rate $10^{-3}$, zero weight decay, batch size 64, and at most 500 epochs.

The checkpoint with the lowest raw validation loss was selected for evaluation. Early stopping monitored a five-epoch moving average of validation loss and stopped training after ten consecutive non-improvements. Retraining used the same checkpoint and stopping rules, batch size, weight decay, and epoch limit. It started from the surviving weights of the selected checkpoint with a new AdamW optimizer and a constant learning rate of $10^{-4}$. Neither weight rewinding nor learning-rate rewinding was used.

Table~\ref{tab:main} reports results for the configuration with the highest five-seed mean test accuracy for each model; PMSLK-Net-50/70 is evaluated after the pruning--retraining procedure described in Section~\ref{subsec:pruning_methods}. The common initial recipe also gave PMSLK-Net its highest mean accuracy after retraining. Its pruning sweep and architectural comparisons use that recipe. For the ERF, reduced-data, PMRAM, PBC, and natural-image comparisons, we carried forward the BRISC2025 recipes of PMSLK-Net and its three highest-ranked baselines.

The main comparison uses model-specific recipes for all fourteen baselines and PMSLK-Net. Supplementary Section~S14 lists all evaluated configurations, and Section~S15 (Table~S19) presents the common-recipe results for reference. Data partitions, preprocessing, scratch initialization, the five seeds, checkpoint selection, and early stopping were the same across recipes.

\subsection{Selective pruning and experimental contrasts}
\label{subsec:pruning_methods}
Selective pruning adjusted connection density in the large-kernel branches while preserving the dense $3\times3$ pathway. Magnitude-based pruning was followed by fixed-mask retraining \citep{han2015learning,han2016deep}. For each run, all twelve pruning pairs started from the same validation-selected checkpoint before pruning. A pair $a/b$ denotes pruning $a\%$ of each $9\times9$ weight tensor and $b\%$ of each $15\times15$ tensor; for example, 50/70 removes 50\% and 70\%, respectively. We evaluated twelve pruning pairs spanning different sparsity levels: 20/40, 30/50, 40/60, 50/70, 50/80, 60/80, 60/90, 70/90, 80/90, 89/96, 95/98, and 97/99 for the $9\times9$ and $15\times15$ branches, respectively. Within each $9\times9$ and $15\times15$ weight tensor in Stages~1--3, the specified fraction of entries with smallest absolute values was set to zero. Effective weights for stage $\ell$ and kernel $k$ were
\begin{equation}
\widetilde{\mathbf W}_{\ell,k}=\mathbf M_{\ell,k}\odot\mathbf W_{\ell,k},
\qquad k\in\{9,15\},
\end{equation}
where $\mathbf W_{\ell,k}$ is the weight tensor, $\odot$ denotes elementwise multiplication, and zeros in the binary mask $\mathbf M_{\ell,k}$ identify removed weights. The stem, $3\times3$ branches, fusion projections, normalization, and classifier were excluded from pruning. The representative 50/70 configuration was selected as it achieved the joint-highest mean accuracy in the twelve-pair test-set sweep (Supplementary Table~S2).

 Retraining updated surviving weights and all layers excluded from pruning. Gradient masking and mask reapplication after successful optimizer updates kept removed weights at zero.

We also compared branch-specific allocation of sparsity with global allocation at the same removal count. Both global policies excluded the stem. One ranked weights jointly across all remaining convolutions, including the $1\times1$ fusion layers; the other ranked only the stage-wise $3\times3$, $9\times9$, and $15\times15$ spatial convolutions. The stem remained trainable during retraining. Both conditions matched selective 50/70 in starting checkpoints, the number of removed weights, and the fixed-mask retraining schedule (Supplementary Section~S1).

We compared filter pruning with unstructured weight pruning at four branch targets (20/40, 50/70, 80/90, and 95/98) to test the effect of removing whole filters (Supplementary Section~S18). For each seed, both methods started from the same checkpoint before pruning. Within each $9\times9$ and $15\times15$ branch, we ranked output filters by the sum of their absolute weights \citep{li2017pruning}, removed the lowest-ranked filters, and retrained the narrower network using the same optimizer and stopping rule. The stem and $3\times3$ branches retained their full widths.

Branch ablations examined which spatial ranges contributed to classification within this architecture. Variants removed one branch or added a $21\times21$ branch. They retained the stem and total stage widths, dividing output channels equally among branches; branch widths and parameter counts therefore varied. Surviving $9\times9$ and $15\times15$ branches used 50\% and 70\% pruning, and the added $21\times21$ branch used 90\%.

Transition and readout comparisons examined when spatial resolution was reduced and how the final features were aggregated. The transition variant placed $2\times2$ stride-2 max pooling before Stage~2--3 spatial branches and used stride-1 fusion, retaining the original stage output sizes. Readout variants replaced GAP with global max pooling (GMP), which selects each channel's maximum response, or Flatten+Linear over all final spatial features. These variants used 50/70 pruning.

\subsection{Effective receptive fields}
\label{subsec:erf_methods}
We used input-gradient ERF analysis to measure which input pixels influence a response at a selected feature-map position \citep{luo2016effective}. We compared PMSLK-Net-50/70 with Inception-ResNet-v2, DenseNet-121, and Xception, the three highest-accuracy full-data baselines. For a $224\times224$ input, we compared early, higher-resolution feature maps and later, lower-resolution feature maps. Adjacent feature-map positions were spaced two input pixels apart in the early maps and eight in the later maps (output strides 2 and 8, respectively; Fig.~\ref{fig:erf}A, B). Their dimensions were $112\times112$ and $28\times28$ for PMSLK-Net and DenseNet-121, $109\times109$ and $25\times25$ for Inception-ResNet-v2, and $109\times109$ and $28\times28$ for Xception. The early comparison samples PMSLK-Net's first multi-scale stage and the baseline stems. The later comparison samples PMSLK-Net's final stage and intermediate baseline stages.

Five checkpoints per model were evaluated on the same 128 BRISC2025 test images, with 32 images per class. We held the model weights and BN statistics fixed. For each image, we computed positive input gradients for the central feature response, following the RepLKNet implementation \citep{ding2022replknet}. These gradients form a map of input sensitivity. For each run, we averaged the maps over images and normalized the resulting map to sum to one.

We summarized this distribution with $A_{90}$. Starting with the pixels with the largest gradient weights, we counted the fewest pixels needed to reach 90\% of the total weight. $A_{90}$ expresses this count as a percentage of all $224\times224$ input pixels. A larger value therefore means that sensitivity is spread over more input pixels. We report the mean and sample standard deviation (SD) across the five runs. Supplementary Section~S10 provides the gradient equations, image-selection rule, layer endpoints, channel widths, path depths, and absolute-gradient analysis.

\subsection{Controlled spatial-relation task}
\label{subsec:synthetic_protocol}
The ERF analysis describes the spatial sensitivity of learned features. To test whether early large kernels help classify relationships between separated cues, we also used a controlled spatial-relation task with simple shapes and no MRI textures (Fig.~\ref{fig:synthetic}A). Each $32\times32$ grayscale image contained a circle and triangle of nominal size five pixels. Both classes contained these shapes, and the binary label depended on their relative arrangement. Positive examples placed the circle left of the triangle at nominal center-to-center distances of 4, 6, 8, or 10 pixels, with independent one-pixel center jitter. Negatives altered order, direction, or distance. Clear and weak conditions varied cue visibility and background interference through contrast, noise, pixel dropout, and distractors (Supplementary Section~S1).

Each shallow model comprised a 16-channel convolution, a rectified linear unit (ReLU), GAP or GMP, and a two-class linear classifier. Comparing $3\times3$ and $15\times15$ stems in this arrangement examined the spatial support available before global aggregation. Six deeper model families were also compared at distance 8 to examine how the kernel comparison changed with subsequent convolutional processing. Within each family, stem-kernel comparisons retained downstream architecture and channel widths while varying parameter count. Supplementary Section~S9 defines these deeper architectures.

Each condition used 4,000/1,000/2,000 training/validation/test examples with three random seeds. The models were trained in FP32 using AdamW with learning rate $10^{-3}$, weight decay $10^{-4}$, batch size 128, and at most 25 epochs. Checkpoints maximized validation accuracy, with validation loss breaking ties and early-stopping patience six.

\subsection{Reduced-data and additional image evaluations}
\label{subsec:additional_protocols}
\subsubsection{Reduced-data classification}
Reduced-data experiments evaluated how classification performance changes as the amount of training data decreases. We randomly sampled images within each class to obtain 50\%, 25\%, 10\%, and 5\% subsets of the training and validation sets. This yielded 1,984/496, 992/248, 397/99, and 198/50 training/validation images, respectively. At each fraction, all models and runs shared the same subset memberships. The test set remained fixed at 894 images throughout.

At each fraction, we first trained PMSLK-Net and the baselines from scratch on the available subset. We then pruned PMSLK-Net at the fixed 50/70 configuration and retrained it on the same subset. Finally, we compared the retrained model with its corresponding checkpoint before pruning and with DenseNet-121, Xception, and Inception-ResNet-v2 \citep{huang2017densely,chollet2017xception,szegedy2017inceptionresnet}. These were the three highest-accuracy baselines in Table~\ref{tab:main}. This comparison evaluated the complete pruning--retraining procedure at each training-data fraction. Initial training followed Section~\ref{subsec:data_protocol}; PMSLK-Net retraining followed Section~\ref{subsec:pruning_methods}.

\subsubsection{Additional MRI, blood cell, and natural-image evaluations}
PMRAM provides a second four-category brain MRI task \citep{mannan2024pmram}. Its Raw archive contained 1,505 images. We excluded 95 repeated images within PMRAM and two images exactly matching the original BRISC2025 release, using decoded RGB dimensions and pixel values before resizing. The remaining 1,408 images were split by class stratification into 938 training, 235 validation, and 235 test images. PMSLK-Net, DenseNet-121, Xception, and Inception-ResNet-v2 were trained from scratch on these shared partitions using their full-data BRISC2025 configurations. PMSLK-Net then underwent fixed 50/70 pruning and retraining. Supplementary Section~S8 documents the exclusions and partitions, and Supplementary Table~S24 reports the individual-run results.

To evaluate whether the architecture captures both fine-grained cellular details and broader morphological context across cell maturation, we conducted experiments on the Barcelona peripheral blood cell (PBC) dataset \citep{acevedo2020pbc}, which provides standardized labels spanning neutrophil maturation stages (promyelocytes, myelocytes, metamyelocytes, band neutrophils, and segmented neutrophils). After exact-pixel duplicate and label checks, we stratified 6,019 images into 4,012 training, 1,003 validation, and 1,004 test images.  Supplementary Section~S17 details the image-level split and per-seed results.

The natural-image experiments tested whether the same architecture and pruning configuration remained effective when trained for different visual categories. Four-class subsets were drawn from Imagenette, which contains distinct object categories, and Imagewoof, which contains dog breeds \citep{howard2019imagenette,howard2019imagewoof}. All selected-class training images were retained; original validation images supplied 200 test images per class and the remaining validation images. Training/validation/test counts were 3,816/784/800 and 3,730/870/800, respectively. The same four architectures were trained from scratch using the preprocessing, five-run design, and model-specific training protocols in Section~\ref{subsec:data_protocol}. PMSLK-Net was evaluated before and after 50/70 pruning--retraining. Supplementary Section~S1 gives class and split details, and Supplementary Tables~S25--S26 report results for each seed.

\subsection{Implementation and evaluation}
\label{subsec:evaluation}

Experiments were conducted using Python 3.13.4 and PyTorch 2.11.0 with CUDA 12.8 on an NVIDIA GeForce RTX 5060 Ti GPU with 16~GB of memory. The experimental and analysis code, including data visualization, was developed with assistance from OpenAI Codex (GPT-6 and GPT-6.2). Further implementation details are provided in Supplementary Section~S1.

We report the mean and sample SD across five random seeds for the fixed MRI, PBC, and natural-image partitions; these SDs describe variation across training runs. Synthetic experiments report the mean and sample SD across three runs with varying generated examples. Within each synthetic seed and signal/distance condition, the compared model configurations used the same examples.

We report the total parameter count and the number of parameter positions retained after masking. Computational cost is expressed as convolutional and linear multiply--accumulate operations (MACs) per $224\times224$ input. Supplementary Section~S11 specifies the counting scope.

For the common- and model-specific-recipe comparisons, exploratory tests of five-run scores used two-sided $t$-tests with Welch's correction for different architectures and paired $t$-tests for pruning policies sharing a starting checkpoint before pruning. For each recipe comparison, the Holm correction \citep{holm1979simple} covered five contrasts and two metrics; pointwise 95\% confidence intervals quantify mean differences (Supplementary Sections~S13 and S14).

\section{Results}
\label{sec:results}

\subsection{Classification on BRISC2025}
On the shared 894-image test set, PMSLK-Net-50/70 achieved \MainAcc{} accuracy and \MainFone{} macro-F1, the highest means among the evaluated models under their model-specific training recipes (Table~\ref{tab:main}). PMSLK-Net-50/70 also had the smallest SD for both metrics across the five training runs. Under the model-specific training recipes, its mean accuracy was higher than that of Inception-ResNet-v2, DenseNet-121, and Xception. None of these accuracy differences was significant after Holm correction (adjusted $p=0.2406$, $0.1071$, and $0.4657$, respectively; Supplementary Table~S18).

Under the model-specific recipes, Transformer-based baselines, the CNN--Transformer hybrid MobileViTv2-1.0, and modern CNNs including ConvNeXt-Pico, UniRepLKNet-P, and SLaK-T achieved lower accuracy than the leading CNN baselines (Table~\ref{tab:main}). Prior work reports sensitivity to optimization hyperparameters in ViTs and improvements in CNN accuracy from revised training recipes \citep{touvron2021deit,liu2022convnext}. For large-kernel CNNs, training-time reparameterization can alleviate optimization difficulties \citep{ding2022replknet}.

Ten of the fourteen baselines achieved higher mean test accuracy with an alternative training recipe. For Swin-Tiny and DeiT-Tiny, recipes using a peak learning rate of $10^{-4}$, batch size 32, and five warmup epochs raised mean accuracy from 39.46\% to 90.94\% and from 78.70\% to 88.03\%, respectively. These comparisons measure the combined effect of the recipe changes. Supplementary Section~S14 reports the optimizers, schedules, and results for every configuration.

\begin{table}[!t]
\centering
\caption{BRISC2025 performance for each model at its highest five-seed mean test accuracy among the evaluated configurations. Macro-F1 uses the same five runs. Values are mean $\pm$ sample SD. The comparison is exploratory on the reused 894-image test set.}
\label{tab:main}
\cmigtablesetup
\begin{tabular*}{\columnwidth}{@{\extracolsep{\fill}}lrrr@{}}
\toprule
\textbf{Model} & \shortstack{\textbf{Params}\\\textbf{(M)}} & \shortstack{\textbf{Accuracy}\\\textbf{(\%)}} & \shortstack{\textbf{Macro-F1}\\\textbf{(\%)}} \\
\midrule
\textbf{PMSLK-Net-50/70} & 10.85 & \textbf{97.90 $\pm$ 0.22} & \textbf{97.94 $\pm$ 0.25} \\
Inception-ResNet-v2 & 54.31 & 97.16 $\pm$ 0.54 & 97.14 $\pm$ 0.55 \\
DenseNet-121 & 6.96 & 97.11 $\pm$ 0.44 & 97.14 $\pm$ 0.42 \\
Xception & 20.82 & 96.91 $\pm$ 0.94 & 96.97 $\pm$ 0.93 \\
ResNet-18 & 11.18 & 96.24 $\pm$ 0.58 & 96.20 $\pm$ 0.59 \\
MobileNetV2 & 2.23 & 96.00 $\pm$ 0.50 & 95.98 $\pm$ 0.45 \\
\begin{tabular}[c]{@{}l@{}}PMSLK-Net\\before pruning\end{tabular} & 10.85 & 95.44 $\pm$ 0.66 & 95.42 $\pm$ 0.74 \\
EfficientNet-B0 & 4.01 & 95.30 $\pm$ 1.29 & 95.25 $\pm$ 1.33 \\
Swin-Tiny & 27.52 & 90.94 $\pm$ 0.57 & 90.83 $\pm$ 0.56 \\
MobileViTv2-1.0 & 4.39 & 90.78 $\pm$ 1.43 & 90.97 $\pm$ 1.38 \\
TinyViT-5M & 5.07 & 90.34 $\pm$ 1.15 & 90.39 $\pm$ 1.24 \\
InceptionNeXt-Tiny & 25.76 & 88.99 $\pm$ 2.61 & 88.79 $\pm$ 2.75 \\
DeiT-Tiny & 5.53 & 88.03 $\pm$ 1.30 & 88.11 $\pm$ 1.30 \\
SLaK-T & 49.71 & 86.62 $\pm$ 4.54 & 86.92 $\pm$ 4.06 \\
ConvNeXt-Pico & 8.53 & 85.50 $\pm$ 0.58 & 85.33 $\pm$ 0.69 \\
UniRepLKNet-P & 10.57 & 85.21 $\pm$ 0.81 & 85.25 $\pm$ 0.76 \\
\bottomrule
\end{tabular*}
\par\vspace{3pt}
\begin{minipage}{\columnwidth}\cmigtablefont\raggedright
Params denotes total trainable tensor entries; PMSLK-Net-50/70 retains 4.154M of 10.845M positions. The two PMSLK-Net rows share the same initial-training checkpoints. Supplementary Section~S14 reports the configurations, and Supplementary Table~S19 gives the common-recipe comparison.
\end{minipage}
\end{table}

Before pruning, PMSLK-Net achieved 95.44$\pm$0.66\% accuracy, below Inception-ResNet-v2, DenseNet-121, Xception, ResNet-18, and MobileNetV2. The pruning--retraining procedure increased its accuracy in every run and raised the mean by 2.46 percentage points. Across the five runs, the total number of incorrect predictions fell from 204 to 94, and every off-diagonal confusion count decreased. As detailed in Supplementary Figure~S1 and Table~S3, glioma--meningioma confusion showed the largest reduction for a class pair, from 99 to 50 predictions, while meningioma recall increased from 91.21\% to 95.46\%. The gain therefore extended across categories and included improved separation of the most frequently confused tumor types.

PMSLK-Net requires 61.07G dense MACs per $224\times224$ input, compared with 2.83G for DenseNet-121, 4.55G for Xception, and 6.47G for Inception-ResNet-v2. The spatial branches in Stages~2--3 account for approximately 79.5\% of PMSLK-Net's MACs. After pruning, the model retains 4.154M of the 10.845M parameter positions without changing this dense operation count (Supplementary Table~S11).

\begin{figure*}[!t]
\centering
\includegraphics[width=\textwidth]{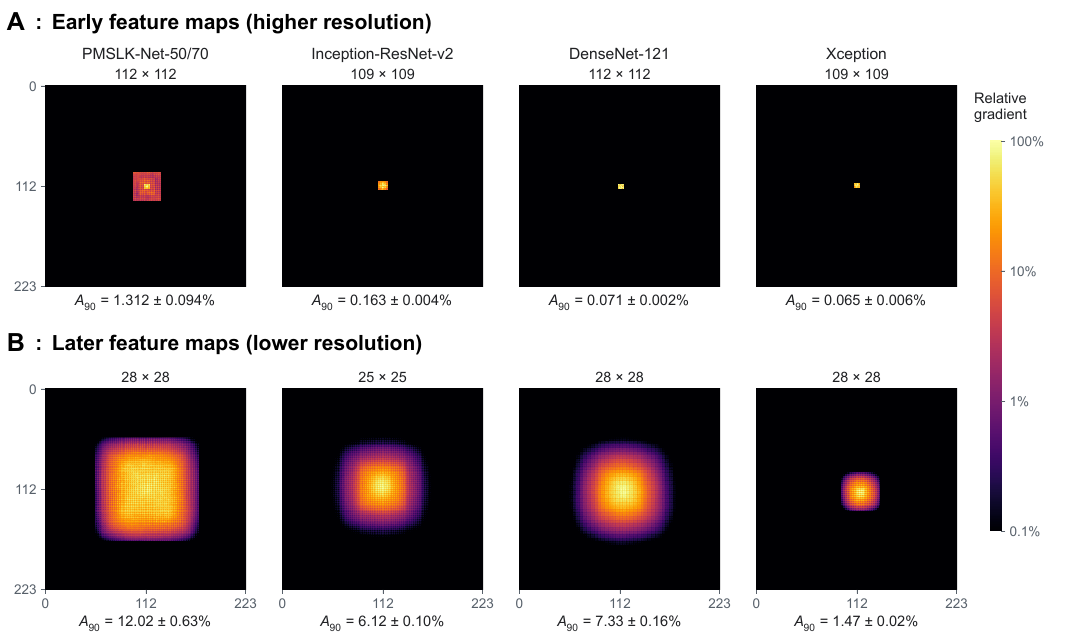}
\caption{Effective receptive fields in (A) early, higher-resolution feature maps and (B) later, lower-resolution feature maps. Adjacent feature-map positions correspond to locations two input pixels apart in A and eight in B. Columns compare PMSLK-Net-50/70, Inception-ResNet-v2, DenseNet-121, and Xception. Native feature-map dimensions are shown above each panel. Both rows use the same $224\times224$ input coordinates and shared logarithmic color scale after per-panel peak normalization. Labels report $A_{90}$ (mean $\pm$ sample SD across five seeds; 128 shared images).}
\label{fig:erf}
\end{figure*}

\begin{figure*}[!t]
\centering
\includegraphics[width=\textwidth]{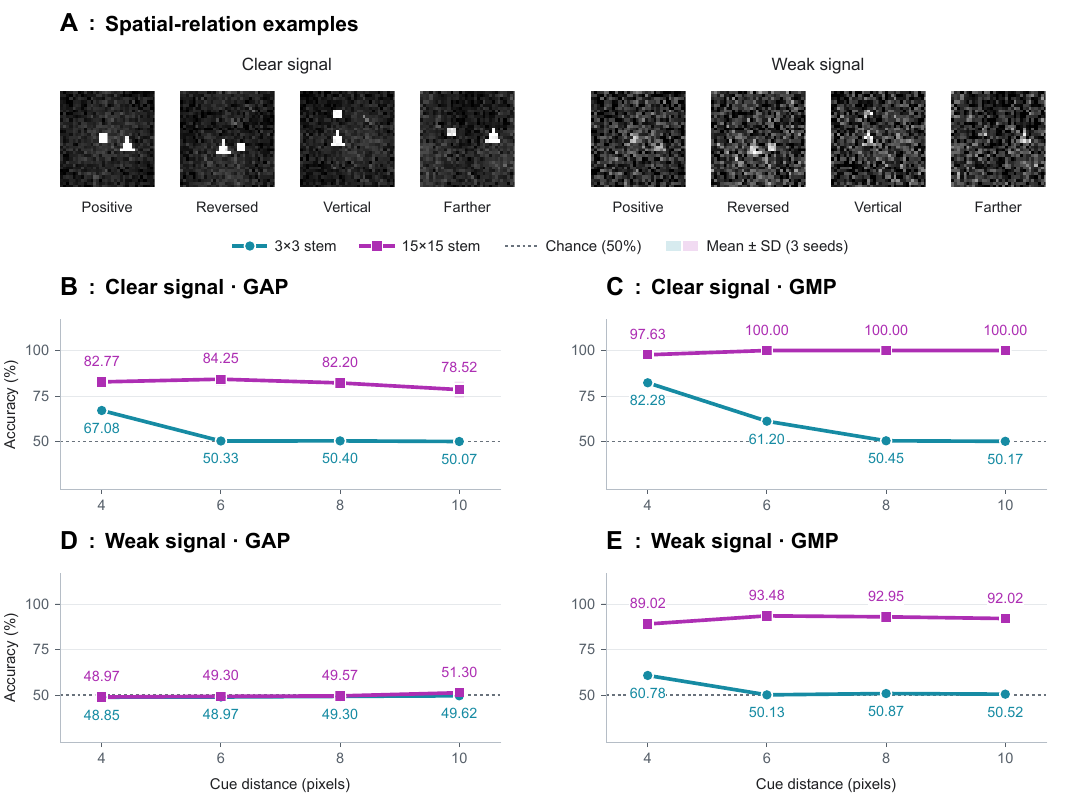}
\caption{Controlled spatial-relation task. (A) $32\times32$ test images from the clear and weak conditions at nominal distance $d=8$, showing positive and three negative relations. Examples share the 0--255 grayscale range. (B--E) Shallow-model accuracy across distances and readouts. Labels give means; individual vertical shaded segments span mean $\pm$ sample SD across three seeds. Lines connect the sampled means as visual guides; dashed lines mark 50\% chance.}
\label{fig:synthetic}
\end{figure*}

\subsection{Selective pruning ratios and architectural comparisons}
\label{subsec:pruning_results}
\begin{figure*}[!t]
\centering
\includegraphics[width=\textwidth]{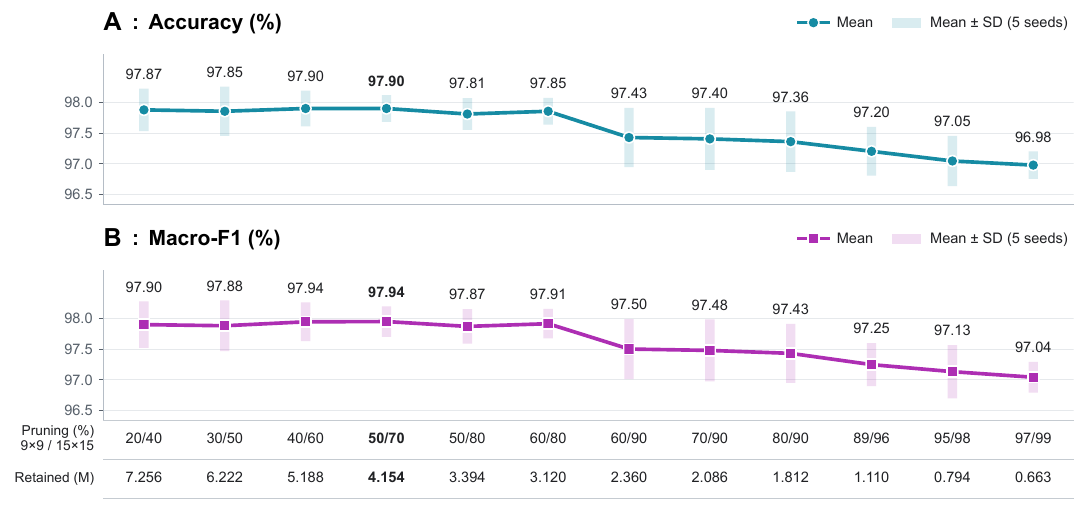}
\caption{Accuracy and macro-F1 across all twelve branch-pruning pairs on BRISC2025. Points and numerical labels show means; individual vertical shaded segments span mean $\pm$ sample SD across five seeds. Lines connect the sampled means as visual guides. Conditions are ordered by decreasing retained parameter count. The aligned rows show $9\times9$/$15\times15$ pruning percentages and retained parameter positions (M).}
\label{fig:pruning}
\end{figure*}

The pruning sweep showed a broad high-accuracy region across the six pairs from 20/40 through 60/80: mean accuracy ranged from 97.81\% to 97.90\% (Fig.~\ref{fig:pruning}). The 40/60 and 50/70 configurations shared the highest rounded mean of 97.90\%, with SDs of 0.29 and 0.22 percentage points. Both mean macro-F1 values rounded to 97.94\%. The representative 50/70 retained 4.154M positions versus 5.188M at 40/60, combining the joint-highest mean accuracy with a lower connection count.

Mean accuracy did not decrease monotonically as sparsity increased. Changing the pruning pair from 60/80 to 60/90 reduced mean accuracy from 97.85\% to 97.43\%, whereas changing it from 50/80 to 60/80 increased the mean from 97.81\% to 97.85\%. At the strongest pruning, 97/99 retained 0.663M positions, approximately 6.1\% of the total, and achieved 96.98$\pm$0.22\% accuracy. Supplementary Table~S2 reports all twelve pairs.

Both stem-excluded global-pruning policies achieved 97.83\% mean accuracy and 97.88\% macro-F1, approximately 0.07 percentage points below selective 50/70 for both metrics (Table~\ref{tab:ablations}). The paired comparisons did not detect a statistically significant difference in accuracy or macro-F1 after Holm correction (Supplementary Table~S18).

Stored masks showed how the global policies distributed the same number of removed weights. Under all-convolution and spatial-convolution pruning, respectively, 96.12\% and 97.25\% of removed weights came from the $9\times9$ and $15\times15$ branches. These policies also removed 59.67\% and 60.46\% of the $3\times3$ branch weights pooled across stages, whereas selective 50/70 preserved all of those weights (Supplementary Table~S12). The policies achieved similar mean performance with different allocations of the remaining connections.

At the representative 50/70 configuration, filter pruning required 62.7\% fewer dense convolutional and linear MACs per $224\times224$ image than unstructured weight pruning (22.78G versus 61.07G). Across five seeds, mean accuracy after retraining was 97.45\% with filter pruning and 97.90\% with unstructured weight pruning, a difference of 0.45 percentage points. Filter pruning required fewer dense MACs at all four matched branch targets, but the accuracy difference varied with the target. At 80/90, filter pruning reduced dense MACs by 84.9\%, and its mean accuracy was 0.09 percentage points lower (97.27\% versus 97.36\%). At 95/98, the MAC reduction reached 94.1\%, but the mean accuracy gap widened to 1.41 percentage points (95.64\% versus 97.05\%). Table~\ref{tab:filter_results} reports both metrics and dense MACs at all four targets.

After pruning and retraining, PMSLK-Net had the highest mean accuracy among the variants with fixed total stage widths (Table~\ref{tab:ablations}). Removing the $15\times15$ branch produced the largest decrease, to 95.35$\pm$2.91\%, and the greatest between-run variation. Removing either smaller branch also lowered the mean. Adding a $21\times21$ branch yielded 97.67$\pm$0.26\%, providing no further mean accuracy gain. The Remove-$3\times3$ and Add-$21\times21$ variants contained 15.711M and 19.361M parameters, respectively, compared with PMSLK-Net's 10.845M; both also retained more parameter positions after pruning (Supplementary Table~S5). These larger variants did not improve mean accuracy over PMSLK-Net. Before pruning, however, the Add-$21\times21$ and MaxPool variants had higher mean accuracy than PMSLK-Net (96.00\% and 96.17\% versus 95.44\%; Supplementary Table~S5). PMSLK-Net's advantage emerged after the complete pruning--retraining procedure.

\begin{table}[!htbp]
\centering
\caption{Architecture and pruning-scope comparisons: five-seed mean $\pm$ sample SD. In the selective architecture variants, surviving branches retain fixed pruning rates; the $21\times21$ extension uses 90\%. Stages 1--3 have 96, 192, and 384 output channels. Each branch receives 32/64/128 channels in the three-branch model, 48/96/192 after removing one branch, and 24/48/96 after adding the $21\times21$ branch (stage order throughout). Both global pruning policies exclude the stem.}
\label{tab:ablations}
\cmigtablesetup
\begin{tabular*}{\columnwidth}{@{\extracolsep{\fill}}lrr@{}}
\toprule
\textbf{Configuration} & \textbf{Accuracy (\%)} & \textbf{Macro-F1 (\%)} \\
\midrule
\textbf{PMSLK-Net-50/70} & \textbf{97.90 $\pm$ 0.22} & \textbf{97.94 $\pm$ 0.25} \\
Remove $3\times3$ & 97.02 $\pm$ 0.61 & 97.01 $\pm$ 0.57 \\
Remove $9\times9$ & 97.16 $\pm$ 1.01 & 97.19 $\pm$ 0.95 \\
Remove $15\times15$ & 95.35 $\pm$ 2.91 & 95.39 $\pm$ 2.94 \\
Add $21\times21$ & 97.67 $\pm$ 0.26 & 97.67 $\pm$ 0.26 \\
Strided fusion $\to$ MaxPool & 97.54 $\pm$ 0.21 & 97.57 $\pm$ 0.22 \\
GAP $\to$ GMP & 96.24 $\pm$ 0.48 & 96.16 $\pm$ 0.49 \\
GAP $\to$ Flatten & 87.67 $\pm$ 2.08 & 87.28 $\pm$ 2.12 \\
Global pruning (branches + fusion) & 97.83 $\pm$ 0.26 & 97.88 $\pm$ 0.28 \\
Global pruning (branches only) & 97.83 $\pm$ 0.28 & 97.88 $\pm$ 0.31 \\
\bottomrule
\end{tabular*}

\end{table}

\begin{table}[!htbp]
\centering
\caption{Weight and filter pruning on BRISC2025 after retraining (five-seed mean $\pm$ sample SD). Targets give the pruning percentages for the \mbox{$9\times9$} and \mbox{$15\times15$} branches, respectively. Retained (M) counts unmasked parameters after weight pruning and all remaining parameters after filter pruning. Dense MACs are per \mbox{$224\times224$} image. Differences are paired by seed (filter minus weight, in percentage points).}
\label{tab:filter_results}
\cmigtablesetup
\begin{tabular*}{\columnwidth}{@{\extracolsep{\fill}}llrrrr@{}}
\toprule
\textbf{Target} & \textbf{Pruning} & \textbf{Accuracy} & \textbf{Macro-F1} & \textbf{Retained} & \textbf{Dense} \\
 & \textbf{unit} & \textbf{(\%)} & \textbf{(\%)} & \textbf{(M)} & \textbf{MACs (G)} \\
\midrule
20/40 & Weight & 97.87 $\pm$ 0.34 & 97.90 $\pm$ 0.38 & 7.256 & 61.07 \\
 & Filter & 97.56 $\pm$ 0.24 & 97.61 $\pm$ 0.23 & 7.208 & 40.41 \\
\addlinespace[2pt]
50/70 & Weight & 97.90 $\pm$ 0.22 & 97.94 $\pm$ 0.25 & 4.154 & 61.07 \\
 & Filter & 97.45 $\pm$ 0.51 & 97.51 $\pm$ 0.44 & 4.063 & 22.78 \\
\addlinespace[2pt]
80/90 & Weight & 97.36 $\pm$ 0.49 & 97.43 $\pm$ 0.48 & 1.812 & 61.07 \\
 & Filter & 97.27 $\pm$ 0.27 & 97.32 $\pm$ 0.25 & 1.702 & 9.24 \\
\addlinespace[2pt]
95/98 & Weight & 97.05 $\pm$ 0.41 & 97.13 $\pm$ 0.43 & 0.794 & 61.07 \\
 & Filter & 95.64 $\pm$ 0.89 & 95.70 $\pm$ 0.86 & 0.684 & 3.62 \\
\bottomrule
\end{tabular*}
\par\smallskip
\begin{tabular*}{\columnwidth}{@{\extracolsep{\fill}}lrrrr@{}}
\toprule
\textbf{Difference (pp)} & \textbf{20/40} & \textbf{50/70} & \textbf{80/90} & \textbf{95/98} \\
\midrule
Accuracy & $-0.31 \pm 0.37$ & $-0.45 \pm 0.33$ & $-0.09 \pm 0.31$ & $-1.41 \pm 1.24$ \\
Macro-F1 & $-0.29 \pm 0.36$ & $-0.44 \pm 0.33$ & $-0.11 \pm 0.35$ & $-1.44 \pm 1.22$ \\
\bottomrule
\end{tabular*}
\end{table}

The MaxPool variant reduced resolution before the Stage~2--3 spatial branches and achieved 97.54$\pm$0.21\% accuracy. Retaining larger feature maps by processing the spatial branches before strided fusion gave a 0.36-percentage-point higher mean, with 61.07G MACs versus 24.66G for MaxPool.

Replacing GAP with GMP yielded 96.24$\pm$0.48\%, while Flatten+Linear yielded 87.67$\pm$2.08\%. Flatten expands the classifier from 1,540 to 1,204,228 parameters by assigning separate weights to every spatial position. Its lower accuracy is consistent with a less suitable capacity and spatial-aggregation choice for the available training data. GAP achieved the highest mean accuracy while summarizing each channel without position-specific classifier weights.

Branch removal also reallocates channels among the surviving spatial ranges, so these variants test spatial support and channel capacity together. Supplementary Table~S5 reports their parameter counts and performance before pruning and after retraining.

\subsection{Effective receptive fields}
\label{subsec:erf_results}
In the early feature maps ($109\times109$ or $112\times112$), PMSLK-Net's first multi-scale stage had an $A_{90}$ of $1.312\pm0.094\%$, compared with $0.071\pm0.002\%$ for DenseNet-121, $0.163\pm0.004\%$ for Inception-ResNet-v2, and $0.065\pm0.006\%$ for Xception (Fig.~\ref{fig:erf}A). The trained, pruned model therefore showed sensitivity over a broader input region at its first high-resolution multi-scale stage.

In the later feature maps ($25\times25$ or $28\times28$), $A_{90}$ was $12.02\pm0.63\%$ for PMSLK-Net, $7.33\pm0.16\%$ for DenseNet-121, $6.12\pm0.10\%$ for Inception-ResNet-v2, and $1.47\pm0.02\%$ for Xception (Fig.~\ref{fig:erf}B). PMSLK-Net distributed sensitivity more broadly at this shared spatial scale while retaining a $28\times28$ feature grid. This ordering also held with absolute-gradient aggregation. The theoretical receptive fields and their distinction from measured input sensitivity are detailed in Supplementary Section~S10.

At their native final maps, DenseNet-121 ($7\times7$), Inception-ResNet-v2 ($5\times5$), and Xception ($7\times7$) had larger $A_{90}$ values of 62.94\%, 37.66\%, and 46.83\%, respectively, compared with PMSLK-Net's 12.02\% at $28\times28$ (Supplementary Table~S27). These baseline endpoints include further processing and downsampling. Comparing maps with the same spacing between feature positions therefore identifies the stage at which broad sensitivity is available. Supplementary Tables~S10 and S27 report the common-recipe and model-specific endpoint measurements, respectively.

\begin{table*}[!t]
\centering
\caption{Reduced-data classification on the same 894 BRISC2025 test images. Values are mean $\pm$ sample SD across five seeds. Bold marks the highest mean within each metric and data fraction; 100\% is the full-data reference using the same model-specific recipes as the reduced fractions. Training and validation subsets are shared across models. In PMSLK-Net-50/70, 50\% of each $9\times9$ weight tensor and 70\% of each $15\times15$ tensor are pruned.}
\label{tab:reduced}
\fontsize{8.5pt}{10pt}\selectfont
\renewcommand{\arraystretch}{1.12}
\setlength{\tabcolsep}{4pt}
\begin{tabular*}{\textwidth}{@{\extracolsep{\fill}}lccccc@{}}
\toprule
\textbf{Model} & \multicolumn{5}{c}{\textbf{Training / validation fraction}} \\
\cmidrule(l){2-6}
 & \textbf{5\%} & \textbf{10\%} & \textbf{25\%} & \textbf{50\%} & \textbf{100\%} \\
\midrule
\multicolumn{6}{@{}l}{\textbf{Accuracy (\%)}} \\[2pt]
PMSLK-Net-50/70 & \textbf{78.68 $\pm$ 0.53} & 83.40 $\pm$ 1.64 & 90.74 $\pm$ 0.72 & \textbf{94.65 $\pm$ 1.16} & \textbf{97.90 $\pm$ 0.22} \\
PMSLK-Net before pruning & 66.33 $\pm$ 13.11 & 75.77 $\pm$ 4.20 & 79.66 $\pm$ 4.53 & 83.62 $\pm$ 6.25 & 95.44 $\pm$ 0.66 \\
Inception-ResNet-v2 & 71.43 $\pm$ 1.68 & \textbf{85.23 $\pm$ 0.67} & 90.92 $\pm$ 1.31 & 94.38 $\pm$ 0.31 & 97.16 $\pm$ 0.54 \\
DenseNet-121 & 78.52 $\pm$ 2.38 & 83.27 $\pm$ 2.23 & 88.88 $\pm$ 1.16 & 92.57 $\pm$ 1.84 & 97.11 $\pm$ 0.44 \\
Xception & 67.00 $\pm$ 5.87 & 78.79 $\pm$ 3.23 & \textbf{91.66 $\pm$ 1.15} & 93.85 $\pm$ 1.75 & 96.91 $\pm$ 0.94 \\
\midrule
\multicolumn{6}{@{}l}{\textbf{Macro-F1 (\%)}} \\[2pt]
PMSLK-Net-50/70 & \textbf{78.37 $\pm$ 0.62} & 83.20 $\pm$ 1.47 & 90.70 $\pm$ 0.67 & \textbf{94.73 $\pm$ 1.16} & \textbf{97.94 $\pm$ 0.25} \\
PMSLK-Net before pruning & 64.32 $\pm$ 13.53 & 75.81 $\pm$ 3.83 & 80.48 $\pm$ 4.25 & 83.78 $\pm$ 6.31 & 95.42 $\pm$ 0.74 \\
Inception-ResNet-v2 & 71.43 $\pm$ 1.62 & \textbf{85.20 $\pm$ 0.65} & 90.87 $\pm$ 1.28 & 94.25 $\pm$ 0.28 & 97.14 $\pm$ 0.55 \\
DenseNet-121 & 78.32 $\pm$ 2.25 & 82.51 $\pm$ 2.85 & 88.88 $\pm$ 1.30 & 92.49 $\pm$ 1.87 & 97.14 $\pm$ 0.42 \\
Xception & 65.90 $\pm$ 5.99 & 78.82 $\pm$ 3.33 & \textbf{91.71 $\pm$ 1.08} & 93.88 $\pm$ 1.87 & 96.97 $\pm$ 0.93 \\
\bottomrule
\end{tabular*}
\end{table*}

\subsection{Controlled spatial-relation results}
\label{subsec:synthetic_results}
With only one spatial convolution before readout, the $15\times15$ stem classified separated-cue relationships more accurately than the $3\times3$ stem (Fig.~\ref{fig:synthetic}). Under clear signals with GMP, increasing cue distance from 4 to 10 reduced the $3\times3$ model's accuracy from 82.28\% to 50.17\%, while the $15\times15$ model maintained 97.63--100.00\% across all four distances. With GAP, the corresponding accuracies at distance 10 were 78.52\% and 50.07\% for the large and small kernels, respectively. With a single spatial layer, the wider kernel can combine separated cues into a relational response before pooling, offering an explanation for its advantage under both readouts.

Under weak signals at distance 10, the large-kernel model achieved 92.02\% with GMP, compared with 50.52\% for the small-kernel model. Both shallow GAP models remained near chance across all tested distances. The dependence on readout is consistent with localized cue responses being diluted by spatial averaging; GMP preserves the strongest response.

With additional convolutional processing, compact $3\times3$ models exceeded 95\% mean accuracy with Flatten, GAP, and GMP at distance 8 under weak signals. Across all six deeper families, the $3\times3$ stem exceeded its $15\times15$ counterpart by 2.97--7.67 percentage points (Supplementary Fig.~S2 and Table~S9). Additional small-kernel layers supplied the spatial integration needed for this task; broad initial support was beneficial when subsequent spatial processing was limited.

\begin{figure*}[!t]
\centering
\includegraphics[width=\textwidth]{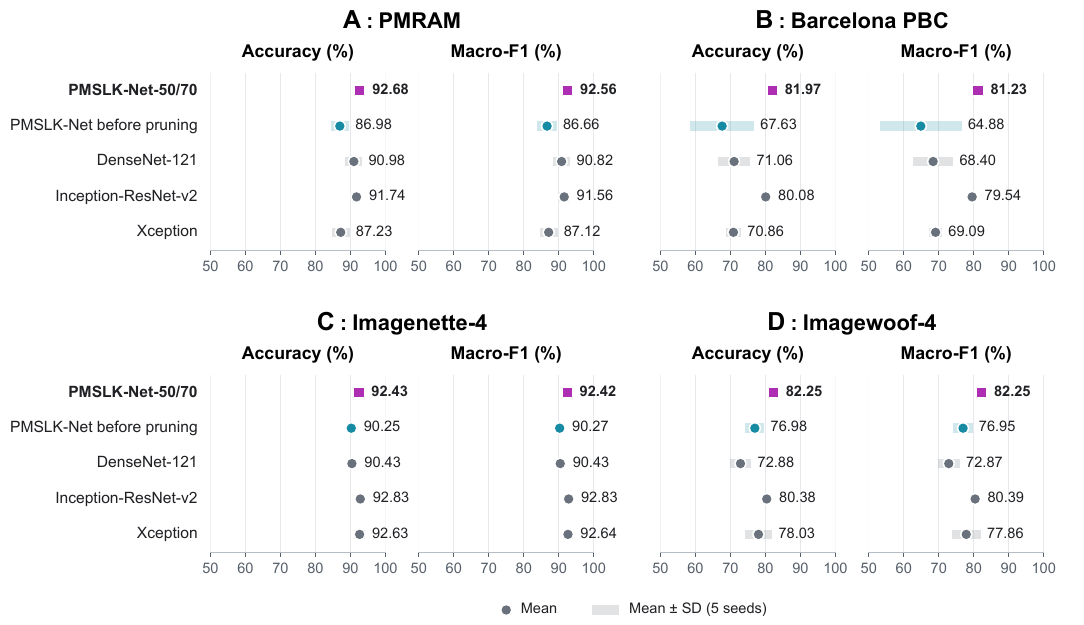}
\caption{Classification under fixed BRISC2025 recipes on (A) PMRAM brain MRI, (B) Barcelona PBC microscopy, (C) Imagenette-4, and (D) Imagewoof-4. Each dataset pairs test accuracy (left) with macro-F1 (right) on a shared 50--100\% scale. The test sets contain 235, 1,004, 800, and 800 images in A--D, respectively. Points and labels give five-seed means. Shaded horizontal segments span the mean $\pm$ one sample SD. The 50/70 label denotes 50\% and 70\% pruning in the $9\times9$ and $15\times15$ branches, respectively.}
\label{fig:natural}
\end{figure*}

\subsection{Reduced-data classification}
\label{subsec:reduced_results}

PMSLK-Net-50/70 achieved the highest mean accuracy in two of the four reduced-data fractions (Table~\ref{tab:reduced}). At the 5\% training-data fraction, with 198 training and 50 validation images, accuracy was 78.68$\pm$0.53\%, 0.16 percentage points above the strongest baseline mean. At the 10\% fraction, it trailed Inception-ResNet-v2 by 1.83 points. The PMSLK-Net and Xception means differed by 0.92 points at 25\%, where PMSLK-Net achieved 90.74\% and Xception achieved 91.66\%. At 50\%, PMSLK-Net had the highest mean, 94.65\%, compared with 94.38\% for Inception-ResNet-v2. Under the model-specific recipes used throughout Table~\ref{tab:reduced}, reducing the training and validation fractions from 100\% to 5\% lowered mean accuracy by 19.22 percentage points for PMSLK-Net-50/70, compared with 18.59--29.91 points for the three baselines.

The complete pruning--retraining procedure increased mean accuracy over the corresponding checkpoints before pruning by 7.63--12.35 percentage points across all reduced-data fractions. At the 5\% fraction, accuracy rose from 66.33$\pm$13.11\% to 78.68$\pm$0.53\%, combining a higher mean with substantially lower run-to-run variation. Accuracy after masking and before retraining ranged from 35.79\% to 51.95\% across fractions (Supplementary Table~S6), showing the importance of retraining the masked models. PMSLK-Net-50/70 had the smallest accuracy SD at the 5\% and 25\% fractions, supporting consistent performance under the evaluated limited-data conditions.

\subsection{Additional MRI, blood cell, and natural-image evaluations}
To evaluate the design beyond BRISC2025, we trained the models afresh on PMRAM, Barcelona PBC, Imagenette-4, and Imagewoof-4. On PMRAM, PMSLK-Net-50/70 achieved 92.68$\pm$1.14\% accuracy and 92.56$\pm$1.16\% macro-F1 (Fig.~\ref{fig:natural}A). Its accuracy exceeded Inception-ResNet-v2, the strongest baseline on this dataset, by 0.94 percentage points. Pruning and retraining increased PMSLK-Net's mean accuracy from 86.98\% to 92.68\%, a gain of 5.70 points. Supplementary Table~S24 reports all five runs. Section~S8 gives the measurements after masking and before retraining.

On Barcelona PBC, PMSLK-Net-50/70 achieved 81.97$\pm$1.29\% accuracy and 81.23$\pm$1.35\% macro-F1 across the five runs (Fig.~\ref{fig:natural}B and Supplementary Table~S29). Its mean accuracy exceeded that of Inception-ResNet-v2 by 1.89 percentage points and rose by 14.34 points from the corresponding PMSLK-Net checkpoints before pruning.

PMSLK-Net-50/70 ranked third in mean accuracy on Imagenette-4 and first on Imagewoof-4: 92.43$\pm$0.80\% on Imagenette-4 and 82.25$\pm$1.53\% on Imagewoof-4 (Fig.~\ref{fig:natural}C, D, and Supplementary Tables~S25--S26). Its mean accuracy was 0.40 percentage points below the strongest baseline on Imagenette-4 and 1.88 points above it on Imagewoof-4. Accuracy also increased from the corresponding means before pruning of 90.25\% and 76.98\%. Across the four tasks, the fixed 50/70 configuration improved mean accuracy over the corresponding PMSLK-Net checkpoints before pruning when the model was trained separately on each dataset.

\section{Discussion}
The central finding of this study is that jointly configuring early spatial extent and branch-specific connection density provides an effective inductive bias for data-limited medical image classification. Architectural comparisons show that combining parallel multi-scale branches (3\ensuremath{\times}3, 9\ensuremath{\times}9, and 15\ensuremath{\times}15) is more effective than simply increasing parameter count. Processing these spatial scales in parallel before aggressive downsampling allows fine lesion details and broader anatomical context to interact at high resolution.

Empirical and functional analyses substantiate this early multi-scale design. At matched feature-map resolutions, ERF measurements demonstrate that PMSLK-Net-50/70 exhibits sensitivity over a broader input region from its early high-resolution stages, confirming that wide spatial context can be captured within a shallow network depth. Complementing these gradient measurements, the controlled spatial-relation task offers a functional interpretation of early large kernels: when subsequent spatial processing is limited, a wide early kernel can directly bridge relational features between separated visual cues without relying on deep stacks of small kernels. At the same time, the sharp readout dependence observed in this task underscores that early spatial support must be matched with an appropriate aggregation mechanism, as either GMP or GAP may achieve superior performance depending on the underlying characteristics of the dataset.

Expanding spatial support with dense large kernels, however, increases the number of trainable parameters, which may increase the risk of overfitting when labeled data are limited. Selective pruning followed by fixed-mask retraining helps address this capacity bottleneck: the consistent improvements in classification accuracy and reduced variability across training runs, particularly under data scarcity, suggest that this procedure has a regularizing effect. Furthermore, analyzing sparsity levels and pruning scopes shows that keeping the local 3\ensuremath{\times}3 pathway dense while selectively pruning regional 9\ensuremath{\times}9 and 15\ensuremath{\times}15 branches provides explicit control over scale-wise capacity while maintaining high classification accuracy across a wide range of pruning ratios.

Beyond governing generalization, the choice of pruning granularity introduces a practical engineering trade-off between classification accuracy and computational cost. Structured filter pruning physically narrows the large-kernel branches and subsequent fusion inputs, substantially reducing dense MACs with only a modest accuracy difference at moderate sparsity. By contrast, unstructured weight pruning preserves higher mean accuracy at matched branch targets, with the largest advantage emerging at high sparsity. Depending on deployment constraints, the same multi-scale architecture can therefore be tailored either for lower dense arithmetic cost via filter pruning or for higher predictive accuracy via weight pruning.

The practical benefit of combining early broad context with selective pruning becomes especially clear under severe data scarcity. Across all reduced-data fractions, pruning and retraining consistently improved mean accuracy and reduced run-to-run variability relative to the unpruned model, supporting reliable classification even with severely limited training samples. This stability makes the framework particularly attractive for medical imaging applications where expert annotation is costly and sample sizes are constrained.

Beyond BRISC2025, evaluations across additional medical and natural-image datasets indicate that these design principles generalize across visual domains. When trained from scratch with the same fixed 50/70 pruning configuration on an independent brain MRI dataset (PMRAM), peripheral blood cell microscopy (Barcelona PBC), and natural-image subsets (Imagenette-4 and Imagewoof-4), PMSLK-Net-50/70 consistently outperformed its unpruned counterpart and achieved competitive cross-domain performance. These results suggest that pairing early local-to-regional context integration with selective sparsity allocation provides an effective architectural starting point for diverse visual classification tasks.

Nevertheless, several limitations should be noted. First, although unstructured pruning reduces the number of active weights, the weight-pruned network still requires 61.07G dense MACs per image, so translating weight sparsity into practical inference speedup will require sparse execution and hardware-specific optimization. Second, the branch-wise pruning ratios were selected empirically on BRISC2025, meaning that adapting the framework to new tasks may require additional tuning.

\section{Conclusion}

We presented PMSLK-Net, a shallow CNN that combines parallel 3\ensuremath{\times}3, 9\ensuremath{\times}9, and 15\ensuremath{\times}15 branches at early high-resolution stages with selective magnitude pruning of its large-kernel branches and fixed-mask retraining. On the deduplicated BRISC2025 dataset, PMSLK-Net-50/70 achieved the highest mean accuracy ($97.90 \pm 0.22$\%) and macro-F1 score ($97.94 \pm 0.25$\%) among the fourteen baselines trained from scratch, although its margins over the strongest baselines were not statistically significant after correction. Its performance arose from two components. Early large kernels provided broader input sensitivity at matched feature-map resolutions, and removing the 15\ensuremath{\times}15 branch caused the largest accuracy decrease. Pruning followed by retraining raised mean accuracy from 95.44\% to 97.90\%, with gains in every run and fewer errors in every class pair.

The pruning--retraining procedure was most beneficial under data scarcity: it improved mean accuracy by 7.63--12.35 percentage points at all reduced-data fractions and markedly reduced between-run variability. It also improved on the dense model on PMRAM, Barcelona PBC, Imagenette-4, and Imagewoof-4. Overall, these findings support configuring early spatial extent together with branch-wise connection density when designing CNNs for data-limited medical image classification. Future work will examine the mechanism underlying these gains, benchmark inference latency under sparse and filter-pruned execution, and automate the selection of branch-wise pruning ratios.

{\interlinepenalty=10000 \section*{CRediT authorship contribution statement}
\noindent \textbf{Do-Gyeom Kim:} Investigation, Formal analysis, Writing -- original draft, Writing -- review \& editing.\\
\textbf{Sung Hoon Jung:} Conceptualization, Formal analysis, Supervision, Writing -- original draft, Writing -- review \& editing.\par}

\section*{Funding}
This research was supported by Hansung University. The funding source had no role in the study design, data collection, analysis or interpretation, manuscript preparation, or decision to submit the article for publication.

\section*{Declaration of competing interest}
The authors declare that they have no known competing financial interests or personal relationships that could have appeared to influence the work reported in this paper.

\section*{Data and code availability}
BRISC2025, PMRAM, Barcelona PBC, Imagenette, and Imagewoof are publicly available from the sources cited in the Methods. The PMSLK-Net repository provides preprocessing and training code, split manifests, and results by seed. The version used for this paper, including the available trained weights and pruning masks, is archived as \href{https://github.com/DoKyems/PMSLK-Net/releases/tag/repro-v1}{GitHub release repro-v1} \citep{pmslk2026software}. The README includes instructions for reproducing the reported evaluations.

\section*{Declaration of generative AI and AI-assisted technologies in the manuscript preparation process}
The authors used ChatGPT and Codex (OpenAI), Gemini (Google), and Claude (Anthropic) for manuscript drafting and revision. Codex also assisted with plotting code. The authors reviewed and edited the content as needed and take full responsibility for the manuscript.

\balance
\bibliographystyle{cmig-datasets}
\renewcommand{\bibfont}{\fontsize{8}{9.0}\selectfont}
\setlength{\bibsep}{0pt}
\bibliography{references}

\clearpage
\onecolumn
\appendix
\begingroup

\renewcommand{\thesection}{S\arabic{section}}
\renewcommand{\thesubsection}{S\arabic{section}.\arabic{subsection}}
\renewcommand{\thetable}{S\arabic{table}}
\renewcommand{\thefigure}{S\arabic{figure}}
\renewcommand{\theequation}{S\arabic{equation}}
\setcounter{section}{0}
\setcounter{figure}{0}
\setcounter{table}{0}
\setcounter{equation}{0}

\graphicspath{{figures/}}
\providecommand{\papertablefont}{\fontsize{9pt}{10.5pt}\selectfont}
\AtBeginEnvironment{tabular}{\papertablefont}
\AtBeginEnvironment{tabularx}{\papertablefont}
\AtBeginEnvironment{longtable}{\papertablefont}

\begin{center}
{\Large\bfseries Supplementary material}\\[4pt]
{\large A Pruned Multi-Scale Large-Kernel CNN for Data-Limited Brain Tumor MRI Classification}\\[4pt]
{\normalsize Do-Gyeom Kim \quad and \quad Sung Hoon Jung}
\end{center}

\noindent This supplement reports implementation details and results for PMSLK-Net-50/70 and its comparisons. Values are mean $\pm$ sample standard deviation (SD) across five seeds, except synthetic results, which use three. Here, 50/70 denotes removal of 50\% of the weights in each $9\times9$ tensor and 70\% in each $15\times15$ tensor.

The \href{https://github.com/DoKyems/PMSLK-Net/tree/repro-v1}{versioned repository} contains the experiment code, split manifests, and results by seed. The \href{https://github.com/DoKyems/PMSLK-Net/releases/tag/repro-v1}{release assets} provide a checkpoint index, weight archives, and checksums \citep{pmslk2026software}.

\section{Implementation and protocol details}
\label{sec:supp_protocol}

\subsection{Run identities and numerical implementation}
MRI, Barcelona peripheral blood cell (PBC), and natural-image training used five random seeds: 1, 10, 11, 100, and 110. These seeds controlled model initialization and training order.

Experiments used an NVIDIA GeForce RTX 5060 Ti with 16 GB memory. The environment used Python 3.13.4, PyTorch 2.11.0+cu128, torchvision 0.26.0+cu128, and timm 1.0.26. MRI, Barcelona PBC, and natural-image CUDA training used FP16 autocast with FP32 model parameters and dynamic loss scaling initialized at 128. Validation and testing used FP32; SLaK precision exceptions are specified below. Numerical summaries and figures were generated from recorded measurements with Python and Matplotlib.

Additional recipe comparisons also evaluated FP32 training for ConvNeXt-Pico and UniRepLKNet-P. Section~S14 reports these comparisons and the retained settings.

Computational cost counts convolutional and linear multiply--accumulate operations (MACs). Normalization, activations, pooling, bias and residual additions, elementwise gating, and attention mixing are excluded. At a $224\times224$ input, PMSLK-Net requires 61.07G MACs in dense execution before and after masking. Unstructured masking leaves tensor dimensions unchanged. Parameter counts include normalization and classifier parameters. Retained parameter positions are entries left available after masking, including all parameters that were not subject to pruning. Section~S11 reports the same calculation for all baselines.

\subsection{Model implementations}
The heads produce four logits for BRISC2025, PMRAM, and the natural-image subsets, and five logits for Barcelona PBC. Table~\ref{tab:supp_impl} lists the fourteen full-data baseline implementations. Torchvision 0.26.0 and timm 1.0.26 implementations use \texttt{weights=None} or \texttt{pretrained=False}~\citep{paszke2019pytorch,wightman2019timm}. The official UniRepLKNet factory disables its ImageNet-1K checkpoint loading~\citep{ding2024unireplknet}. TinyViT-5M uses scratch training without its published pretraining procedure, and DeiT-Tiny uses the non-distilled architecture~\citep{wu2022tinyvit,touvron2021deit}.

\begin{table}[!htbp]
\centering
\caption{Baseline implementations. All models use scratch initialization.}
\label{tab:supp_impl}
\small
\begin{tabularx}{\textwidth}{@{}Xll@{}}
\toprule
\bfseries Reported model & \bfseries Implementation & \bfseries Factory or model identifier \\
\midrule
ResNet-18~\citep{he2016deep} & torchvision & \texttt{resnet18} \\
EfficientNet-B0~\citep{tan2019efficientnet} & torchvision & \texttt{efficientnet\_b0} \\
MobileNetV2, width 1.0~\citep{sandler2018mobilenetv2} & torchvision & \texttt{mobilenet\_v2} \\
DenseNet-121~\citep{huang2017densely} & torchvision & \texttt{densenet121} \\
Xception~\citep{chollet2017xception} & timm & \texttt{legacy\_xception} \\
Inception-ResNet-v2~\citep{szegedy2017inceptionresnet} & timm & \texttt{inception\_resnet\_v2} \\
InceptionNeXt-Tiny~\citep{yu2024inceptionnext} & timm & \texttt{inception\_next\_tiny} \\
MobileViTv2-1.0~\citep{mehta2022mobilevitv2} & timm & \texttt{mobilevitv2\_100} \\
ConvNeXt-Pico~\citep{liu2022convnext,wightman2019timm} & timm & \texttt{convnext\_pico} \\
Swin-Tiny~\citep{liu2021swin} & timm & \texttt{swin\_tiny\_patch4\_window7\_224} \\
TinyViT-5M~\citep{wu2022tinyvit} & timm & \texttt{tiny\_vit\_5m\_224} \\
DeiT-Tiny, non-distilled~\citep{touvron2021deit} & timm & \texttt{deit\_tiny\_patch16\_224} \\
UniRepLKNet-P~\citep{ding2024unireplknet} & official source & \texttt{unireplknet\_p} \\
SLaK-T~\citep{liu2023slak} & official source & \texttt{SLaK\_tiny} \\
\bottomrule
\end{tabularx}
\end{table}

ConvNeXt-Pico is the timm variant of the ConvNeXt family.

SLaK-T~\citep{liu2023slak} uses kernel sizes $[51, 49, 47, 13, 5]$, width factor 1.3, kernel decomposition enabled, and drop-path rate zero. Its official CUTLASS depthwise-convolution backend is retained. The input stem convolution and custom large depthwise convolutions operate in FP32 within the mixed-precision training routine. Dynamic sparsity uses SNIP initialization, sparsity 0.4, magnitude removal, random growth, and topology updates every 400 successful optimization steps. The topology-removal rate follows a cosine schedule from 0.5 to 0.005 over 100 epochs and remains at the lower bound thereafter. This schedule controls sparse topology adaptation; the AdamW learning rate remains constant.

The learning-rate setting above applies to the common recipe. The additional SLaK recipe retains the same topology rules and adds learning-rate warmup and cosine decay (Section~S14).

\subsection{Common-recipe training behavior}

All five baseline seeds contribute to each full-data comparison summary. Several ConvNeXt-Pico, Swin-Tiny, and UniRepLKNet-P runs had low validation accuracy under the common recipe. The saved classwise test metrics identify single-class predictions in three ConvNeXt-Pico runs (meningioma) and three Swin-Tiny runs (pituitary tumor). UniRepLKNet-P predicted at least two classes in every run. Table~\ref{tab:allseeds} reports the corresponding per-seed test accuracies. Swin-Tiny seed 110 uses the epoch-28 checkpoint selected by its minimum finite validation loss. The later history records non-finite training losses at epochs 29 and 30 and does not identify the reason for termination.

This paragraph and Table~\ref{tab:allseeds} describe the common recipe used in Table~\ref{tab:common_all}. Section~S14 separately reports the additional experiments and each model's configuration with the highest five-seed mean test accuracy.

\subsection{Architecture and pruning details}
The main model allocates 32, 64, and 128 channels to each branch in Stages~1--3. Two-branch variants allocate 48, 96, and 192 channels to each surviving branch; the four-branch variant allocates 24, 48, and 96 channels. All use the same $3\times3$ stride-2 stem. Thus removing the $3\times3$ branch refers to the three multi-scale blocks, while the input stem remains present. Every branch uses a bias-free spatial convolution, BN, and GELU; the fusion uses a bias-free $1\times1$ convolution, BN, and GELU.

In the max-pooling variant, pooling occurs before the spatial branches of Stages~2 and~3. Their fusion projections use stride 1. The spatial output sizes remain those of the main model, and the larger spatial branches operate on smaller stage inputs. The GMP variant replaces only the final pooling operator. Flatten uses all $384\times28\times28=301{,}056$ final features in a four-class linear layer, yielding 12,047,716 total parameters. The GAP and GMP models each contain 10,845,028 total parameters.

The GAP/GMP classifier contains $384\times4+4=1{,}540$ parameters. Flatten requires \mbox{$301{,}056\times4+4=1{,}204{,}228$}. Thus Flatten expands the learned readout while leaving the spatial extractor unchanged. Under the convolutional and linear counting rule above, moving pooling before the later spatial branches reduces cost from 61.07G to 24.66G MACs. The spatial branches of Stages~2 and~3 account for 79.50\% of the main model's MACs, explaining the computational effect of their input resolution.

The three $9\times9$ tensors contain 2,737,152 weights, and the three $15\times15$ tensors contain 7,603,200 weights. At 50/70, their removed weights total $0.5(2,737,152)+0.7(7,603,200)=6,690,816$. Magnitudes are ranked within each tensor. Both global conditions use this exact integer count, with the ranking pooled across their respective target sets. Retraining updates surviving convolutional weights, unpruned layers, normalization affine parameters and running statistics, and the classifier. Optimizer state is initialized afresh. The 50/70 configuration retains 4,154,212 of 10,845,028 parameter positions. Both global policies exclude the 2,592 stem weights, which remain trainable during retraining. Ranking across all remaining convolutional weights, including the $1\times1$ fusion layers, uses 10,838,016 candidates; ranking across only the stage-wise $3\times3$, $9\times9$, and $15\times15$ spatial convolutions uses 10,644,480. Removing the same 6,690,816 weights gives rates of 61.735\% and 62.857\%, respectively.

\subsection{Dataset membership and preprocessing}
BRISC2025 duplicate detection uses SHA-256 hashes of decoded RGB dimensions and pixel bytes before resizing. After cross-partition removals, the lexicographically first relative path for each hash is retained within each remaining partition. The test-removal rule precedes within-split deduplication, so the 101 cross-split removals and five residual test duplicates are disjoint counts. The 80/20 development split uses stratification with random state 42. Training images are shuffled using the current model-training seed.

Reduced subsets round the requested overall size, allocate samples by class proportions with at least one image per class, and distribute rounding differences using fractional remainders. The class-specific shuffled orders are fixed by subset seed 42 for training and 43 for validation.

The ImageNet-derived Imagenette-4 task includes tench, church, garbage truck, and golf ball; Imagewoof-4 includes beagle, golden retriever, Old English sheepdog, and Samoyed. Original selected-class training images supply training. With random seed 42, 200 images per class from each original validation partition form the test set; the remainder form the disjoint validation set. BRISC2025 and natural-image preprocessing directly resize RGB images to $224\times224$ and scale channel intensities to $[0,1]$. This implementation uses torchvision's default bilinear resize with antialiasing, and omits random crops, flips, color transformations, mixing augmentations, and extra intensity standardization.

PMRAM uses images from the Raw archive with the same RGB conversion, $224\times224$ resize, and $[0,1]$ intensity scaling as BRISC2025 and natural images. Section~S8 specifies duplicate removal and the fixed partitions. Barcelona PBC images were also converted to RGB, resized directly to $224\times224$, and scaled to $[0,1]$. Section~\ref{sec:pbc} describes class selection, duplicate checks, and the fixed image-level partitions.

\subsection{Synthetic construction and measurement scope}
Synthetic images contain one circle and one upward-pointing triangle defined on $5\times5$ pixel templates. Positive images place the circle to the left of the triangle at the specified nominal center-to-center distance. Negative configurations comprise reversed order, upward/downward vertical displacement, two diagonal arrangements, and a larger horizontal distance. The larger distance is the nominal distance plus six pixels. Each shape center is independently perturbed by up to one pixel along each axis; the location-jitter and global-intensity perturbation rules are shared across conditions. Class labels are balanced within each prepared split. Distinct generator seeds create training, validation, and test sets; each model seed reuses matching image arrays across kernel variants.

The clear condition uses background mean 0.12, Gaussian-noise standard deviation 0.06, shape contrast 0.90, zero pixel dropout, two distractors, and distractor strength 0.25. The weak condition uses 0.18, 0.16, 0.48, 0.18, ten distractors, and 0.35, respectively. Arrays are clipped to $[0,1]$. Shallow GAP/GMP models use 16 stem channels, ReLU, the chosen pooling operation, and a two-class linear layer. Increasing the kernel changes parameter count at fixed channel width. Section~S9 specifies the deeper distance-8 architectures and parameter counts.

Synthetic experiments use model seeds 0, 1, and 2. The image examples in main Figure~3 use seed 0 at nominal distance 8. Synthetic checkpoint selection maximizes validation accuracy, with validation loss as the tie-breaker.

\FloatBarrier
\section{Partitions and metric definitions}
Main Table~1 gives the number of images in each class and partition. The train/validation split is drawn from 4,962 development images after exact decoded-pixel deduplication.

For a confusion matrix $C$ with true classes on rows and predicted classes on columns,
\begin{equation}
\operatorname{Accuracy}=\frac{\sum_k C_{kk}}{\sum_{ij}C_{ij}},\qquad
F_{1,k}=\frac{2C_{kk}}{\sum_j C_{kj}+\sum_i C_{ik}},\qquad
\operatorname{MacroF1}=\frac1K\sum_{k=1}^K F_{1,k}.
\end{equation}
Undefined classwise precision, recall, or F1 in a zero-denominator case is assigned zero. Means are calculated from the per-seed metrics; sample SD uses denominator $n-1$. Classification results use two decimal places with decimal half-up formatting after numerical aggregation.

For MRI, Barcelona PBC, and natural-image experiments, run SD reflects training variability on fixed partitions. Synthetic examples additionally vary between seeds. Within each synthetic seed and signal/distance condition, the compared kernel variants use the same generated images (Section~\ref{sec:supp_protocol}).

\section{Complete selective-pruning sweep}
Table~\ref{tab:supp_pruning} reports all twelve pruning pairs shown in main Figure~4 and PMSLK-Net before pruning. Section~\ref{sec:filter_ablation} compares four of these targets with filter pruning. For each seed, all pruning pairs start from the corresponding validation-selected dense checkpoint and undergo fixed-mask retraining.
\begin{table}[!htbp]
\centering
\caption{Selective-pruning results on BRISC2025, ordered by decreasing retained parameter count. The pruning pair $a/b$ gives the percentages of weights removed from each $9\times9$ and $15\times15$ tensor, respectively. Retained denotes unmasked parameter positions. Total tensor entries remain 10.845M for every row. Bold identifies the representative 50/70 configuration.}
\label{tab:supp_pruning}
\small
\renewcommand{\arraystretch}{1.0}
\begin{tabular}{lrrr}
\toprule
\bfseries $a/b$ & \bfseries Retained (M) & \bfseries Accuracy (\%) & \bfseries Macro-F1 (\%) \\
\midrule
PMSLK-Net before pruning & 10.845 & 95.44 $\pm$ 0.66 & 95.42 $\pm$ 0.74 \\
20/40 & 7.256 & 97.87 $\pm$ 0.34 & 97.90 $\pm$ 0.38 \\
30/50 & 6.222 & 97.85 $\pm$ 0.40 & 97.88 $\pm$ 0.41 \\
40/60 & 5.188 & 97.90 $\pm$ 0.29 & 97.94 $\pm$ 0.31 \\
\textbf{50/70} & 4.154 & 97.90 $\pm$ 0.22 & 97.94 $\pm$ 0.25 \\
50/80 & 3.394 & 97.81 $\pm$ 0.26 & 97.87 $\pm$ 0.28 \\
60/80 & 3.120 & 97.85 $\pm$ 0.22 & 97.91 $\pm$ 0.24 \\
60/90 & 2.360 & 97.43 $\pm$ 0.48 & 97.50 $\pm$ 0.49 \\
70/90 & 2.086 & 97.40 $\pm$ 0.50 & 97.48 $\pm$ 0.50 \\
80/90 & 1.812 & 97.36 $\pm$ 0.49 & 97.43 $\pm$ 0.48 \\
89/96 & 1.110 & 97.20 $\pm$ 0.40 & 97.25 $\pm$ 0.35 \\
95/98 & 0.794 & 97.05 $\pm$ 0.41 & 97.13 $\pm$ 0.43 \\
97/99 & 0.663 & 96.98 $\pm$ 0.22 & 97.04 $\pm$ 0.25 \\
\bottomrule
\end{tabular}
\end{table}
\FloatBarrier

\section{Classwise and individual-seed results}
The pooled confusion matrices in Figure~\ref{fig:supp_confusion} contain 204 errors for PMSLK-Net before pruning and 94 for PMSLK-Net-50/70. Every off-diagonal count decreases. Glioma--meningioma confusions fall from 99 to 50 and constitute the largest remaining error pair. The improvement therefore extends across class pairs, with the largest absolute reduction occurring between these two tumor categories. Counts pool five evaluations of the same test images.
\begin{table}[!htbp]
\centering
\caption{PMSLK-Net-50/70 classwise performance on the 894-image test set. Classwise metrics are averaged over five runs; $n$ is the fixed image support per run.}
\label{tab:classwise}
\small
\begin{tabular}{lrrrr}
\toprule
\bfseries Class & \bfseries $n$ & \bfseries Precision (\%) & \bfseries Recall (\%) & \bfseries F1 (\%) \\
\midrule
Glioma & 253 & 98.01 $\pm$ 0.62 & 97.39 $\pm$ 0.66 & 97.70 $\pm$ 0.43 \\
Meningioma & 207 & 96.20 $\pm$ 0.52 & 95.46 $\pm$ 0.55 & 95.83 $\pm$ 0.47 \\
no tumor & 139 & 99.15 $\pm$ 0.78 & 99.86 $\pm$ 0.32 & 99.50 $\pm$ 0.54 \\
Pituitary & 295 & 98.39 $\pm$ 0.75 & 99.12 $\pm$ 0.45 & 98.75 $\pm$ 0.28 \\
\bottomrule
\end{tabular}
\end{table}

\begin{figure}[!htp]
\centering
\includegraphics[width=\textwidth]{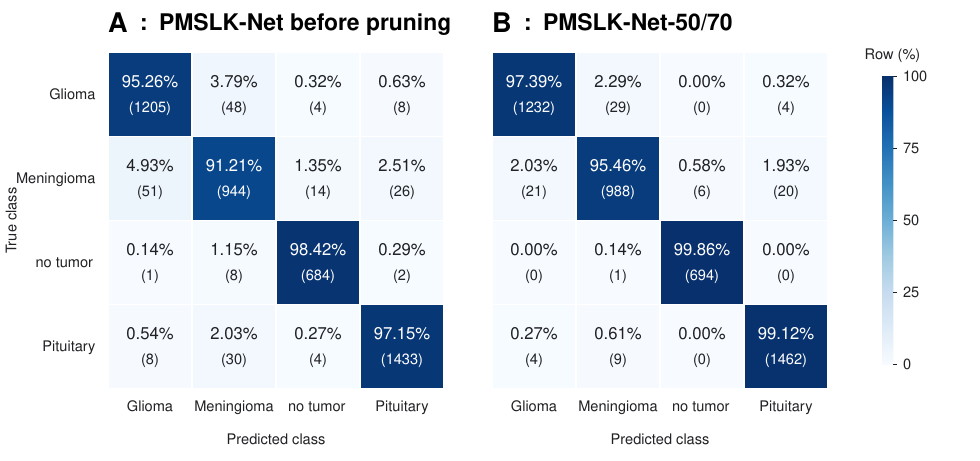}
\caption{Classwise errors for PMSLK-Net before pruning and PMSLK-Net-50/70. Each cell reports the row-normalized percentage and pooled prediction count. Matrices sum the five run-specific confusion matrices, yielding 4,470 predictions from the same 894 images. The four classes contain 253, 207, 139, and 295 unique images, respectively; percentages describe the predicted-class distribution within each true class.}
\label{fig:supp_confusion}
\end{figure}

\begin{table}[!htbp]
\centering
\caption{Full-data test accuracy (\%) for each training seed under the common training configuration used in Table~\ref{tab:common_all}. Section~S14 separately reports the additional-recipe comparison.}
\label{tab:allseeds}
\small
\begin{tabular}{lrrrrr}
\toprule
\bfseries Model & \bfseries 1 & \bfseries 10 & \bfseries 11 & \bfseries 100 & \bfseries 110 \\
\midrule
PMSLK-Net-50/70 & 97.87 & 97.76 & 98.21 & 97.99 & 97.65 \\
DenseNet-121 & 96.64 & 97.54 & 95.97 & 97.76 & 95.30 \\
Xception & 96.31 & 97.09 & 96.09 & 96.76 & 96.64 \\
Inception-ResNet-v2 & 96.76 & 95.75 & 95.86 & 97.09 & 96.64 \\
PMSLK-Net before pruning & 96.31 & 95.75 & 94.63 & 94.97 & 95.53 \\
ResNet-18 & 95.30 & 96.76 & 94.85 & 92.62 & 96.64 \\
EfficientNet-B0 & 93.06 & 92.73 & 92.95 & 94.52 & 92.95 \\
MobileNetV2 & 91.61 & 92.62 & 92.39 & 89.93 & 89.26 \\
MobileViTv2-1.0 & 90.27 & 91.72 & 88.48 & 91.72 & 91.72 \\
TinyViT-5M & 91.28 & 89.37 & 89.82 & 91.83 & 89.37 \\
InceptionNeXt-Tiny & 87.92 & 92.17 & 87.92 & 91.16 & 85.79 \\
SLaK-T & 88.48 & 88.59 & 89.26 & 78.52 & 88.26 \\
DeiT-Tiny & 77.18 & 79.75 & 77.85 & 82.21 & 76.51 \\
UniRepLKNet-P & 33.78 & 48.99 & 42.06 & 48.21 & 43.74 \\
Swin-Tiny & 51.79 & 33.00 & 46.53 & 33.00 & 33.00 \\
ConvNeXt-Pico & 46.64 & 46.64 & 23.15 & 23.15 & 23.15 \\
\bottomrule
\end{tabular}
\end{table}
\FloatBarrier

\section{Architecture and pruning-state comparisons}
The three states in Table~\ref{tab:structure_all} separate dense training, immediate application of the magnitude mask, and fixed-mask retraining. The two global policies reuse the canonical dense seed checkpoints. Branch variants preserve stage widths and change parameter counts. Model size columns count scalar parameter positions, including normalization and classification parameters. A masked position remains stored in a dense tensor.

The dense Add-$21\times21$ and MaxPool variants have higher mean accuracy than the dense main architecture; after retraining, the main architecture has the highest mean. This change in ordering supports evaluating each architectural configuration after the full pruning--retraining procedure. After masking, accuracy under the two stem-excluded global policies falls to 75.01\% and 74.09\%, followed by recovery to 97.83\% for both policies, demonstrating the contribution of adaptation after connection removal.

Section~S12 and Table~\ref{tab:mask_allocation} give the distribution of removed connections by branch and pruning policy.
\def\TableCaption{Architectural and global-pruning results before pruning, after masking, and after retraining. Table S2 reports PMSLK-Net before pruning. Both global policies exclude the stem and remove exactly 6,690,816 weights from each shared dense starting checkpoint.}
\def\TableLabel{tab:structure_all}
{\small\setlength{\tabcolsep}{5pt}\begin{longtable}{lrrrrr}
\caption{\TableCaption}\label{\TableLabel}\\
\toprule
\bfseries Configuration & \bfseries State & \bfseries Total (M) & \bfseries Retained (M) & \bfseries Accuracy (\%) & \bfseries Macro-F1 (\%) \\
\midrule
\endfirsthead
\multicolumn{6}{@{}l}{\tablename\ \thetable\ (continued)}\\
\toprule
\bfseries Configuration & \bfseries State & \bfseries Total (M) & \bfseries Retained (M) & \bfseries Accuracy (\%) & \bfseries Macro-F1 (\%) \\
\midrule
\endhead
\midrule
\multicolumn{6}{r}{\emph{Continued on next page}}\\
\endfoot
\bottomrule
\endlastfoot
GAP $\to$ GMP & Before pruning & 10.845 & 10.845 & 95.17 $\pm$ 0.87 & 95.15 $\pm$ 0.85 \\*
GAP $\to$ GMP & After masking & 10.845 & 4.154 & 53.22 $\pm$ 16.99 & 46.30 $\pm$ 24.34 \\*
GAP $\to$ GMP & After retraining & 10.845 & 4.154 & 96.24 $\pm$ 0.48 & 96.16 $\pm$ 0.49 \\
GAP $\to$ Flatten & Before pruning & 12.048 & 12.048 & 82.60 $\pm$ 3.91 & 81.60 $\pm$ 4.86 \\*
GAP $\to$ Flatten & After masking & 12.048 & 5.357 & 77.23 $\pm$ 8.89 & 75.93 $\pm$ 10.25 \\*
GAP $\to$ Flatten & After retraining & 12.048 & 5.357 & 87.67 $\pm$ 2.08 & 87.28 $\pm$ 2.12 \\
Global pruning (branches + fusion) & After masking & 10.845 & 4.154 & 75.01 $\pm$ 17.91 & 72.30 $\pm$ 21.98 \\*
Global pruning (branches + fusion) & After retraining & 10.845 & 4.154 & 97.83 $\pm$ 0.26 & 97.88 $\pm$ 0.28 \\
Global pruning (branches only) & After masking & 10.845 & 4.154 & 74.09 $\pm$ 17.78 & 71.66 $\pm$ 21.76 \\*
Global pruning (branches only) & After retraining & 10.845 & 4.154 & 97.83 $\pm$ 0.28 & 97.88 $\pm$ 0.31 \\
Strided fusion $\to$ MaxPool & Before pruning & 10.845 & 10.845 & 96.17 $\pm$ 1.18 & 96.14 $\pm$ 1.16 \\*
Strided fusion $\to$ MaxPool & After masking & 10.845 & 4.154 & 64.23 $\pm$ 5.63 & 53.61 $\pm$ 7.46 \\*
Strided fusion $\to$ MaxPool & After retraining & 10.845 & 4.154 & 97.54 $\pm$ 0.21 & 97.57 $\pm$ 0.22 \\
Remove $15\times15$ & Before pruning & 4.762 & 4.762 & 85.70 $\pm$ 9.94 & 85.98 $\pm$ 9.34 \\*
Remove $15\times15$ & After masking & 4.762 & 2.710 & 80.98 $\pm$ 10.37 & 79.66 $\pm$ 11.31 \\*
Remove $15\times15$ & After retraining & 4.762 & 2.710 & 95.35 $\pm$ 2.91 & 95.39 $\pm$ 2.94 \\
Remove $3\times3$ & Before pruning & 15.711 & 15.711 & 90.56 $\pm$ 3.81 & 90.77 $\pm$ 3.65 \\*
Remove $3\times3$ & After masking & 15.711 & 5.675 & 47.63 $\pm$ 16.63 & 37.23 $\pm$ 20.77 \\*
Remove $3\times3$ & After retraining & 15.711 & 5.675 & 97.02 $\pm$ 0.61 & 97.01 $\pm$ 0.57 \\
Remove $9\times9$ & Before pruning & 12.062 & 12.062 & 91.10 $\pm$ 3.18 & 91.07 $\pm$ 3.26 \\*
Remove $9\times9$ & After masking & 12.062 & 4.078 & 48.14 $\pm$ 15.25 & 37.37 $\pm$ 23.33 \\*
Remove $9\times9$ & After retraining & 12.062 & 4.078 & 97.16 $\pm$ 1.01 & 97.19 $\pm$ 0.95 \\
Add $21\times21$ & Before pruning & 19.361 & 19.361 & 96.00 $\pm$ 1.75 & 96.00 $\pm$ 1.75 \\*
Add $21\times21$ & After masking & 19.361 & 4.283 & 33.33 $\pm$ 3.94 & 15.74 $\pm$ 6.16 \\*
Add $21\times21$ & After retraining & 19.361 & 4.283 & 97.67 $\pm$ 0.26 & 97.67 $\pm$ 0.26 \\
\end{longtable}
}

\section{Reduced-data results under the common recipe}
Every fraction uses the same 894 test images. Table~\ref{tab:reduced_all} gives the reduced training and validation counts. ``After masking'' denotes evaluation immediately after applying the 50/70 mask to the checkpoint for that fraction; the retrained state uses those fixed masks. All models share the selected subset memberships.
After masking, PMSLK-Net reaches 35.79--51.95\% mean accuracy. Retraining raises performance above that of PMSLK-Net before pruning at every fraction, with gains of 7.63--12.35 percentage points. The reduced-data benefit is therefore observed after the surviving connections adapt to the sparse structure.
\def\TableCaption{Reduced-data results at 5\%, 10\%, 25\%, and 50\%. Each cell summarizes five seeds. Baselines share the same selected training and validation memberships. The 100\% reference values from the common training configuration appear in Table~\ref{tab:common_all}; Table~S2 reports the full-data PMSLK-Net pruning sweep.}
\def\TableLabel{tab:reduced_all}
{\small\renewcommand{\arraystretch}{1.0}\begin{longtable}{lrrlrr}
\caption{\TableCaption}\label{\TableLabel}\\
\toprule
\bfseries Fraction & \bfseries Train & \bfseries Val. & \bfseries Model & \bfseries Accuracy (\%) & \bfseries Macro-F1 (\%) \\
\midrule
\endfirsthead
\multicolumn{6}{@{}l}{\tablename\ \thetable\ (continued)}\\
\toprule
\bfseries Fraction & \bfseries Train & \bfseries Val. & \bfseries Model & \bfseries Accuracy (\%) & \bfseries Macro-F1 (\%) \\
\midrule
\endhead
\midrule
\multicolumn{6}{r}{\emph{Continued on next page}}\\
\endfoot
\bottomrule
\endlastfoot
50\% & 1,984 & 496 & Inception-ResNet-v2 & 94.90 $\pm$ 1.68 & 94.78 $\pm$ 1.78 \\*
50\% & 1,984 & 496 & PMSLK-Net-50/70 retrained & 94.65 $\pm$ 1.16 & 94.73 $\pm$ 1.16 \\*
50\% & 1,984 & 496 & Xception & 92.89 $\pm$ 2.31 & 93.15 $\pm$ 2.19 \\*
50\% & 1,984 & 496 & DenseNet-121 & 91.90 $\pm$ 2.80 & 91.96 $\pm$ 2.78 \\*
50\% & 1,984 & 496 & ResNet-18 & 91.21 $\pm$ 3.39 & 90.98 $\pm$ 3.74 \\*
50\% & 1,984 & 496 & PMSLK-Net before pruning & 83.62 $\pm$ 6.25 & 83.78 $\pm$ 6.31 \\*
50\% & 1,984 & 496 & PMSLK-Net after masking & 51.95 $\pm$ 16.13 & 40.43 $\pm$ 21.58 \\
25\% & 992 & 248 & PMSLK-Net-50/70 retrained & 90.74 $\pm$ 0.72 & 90.70 $\pm$ 0.67 \\*
25\% & 992 & 248 & DenseNet-121 & 90.49 $\pm$ 1.82 & 90.23 $\pm$ 2.11 \\*
25\% & 992 & 248 & Inception-ResNet-v2 & 90.18 $\pm$ 3.27 & 90.05 $\pm$ 3.37 \\*
25\% & 992 & 248 & Xception & 88.79 $\pm$ 1.80 & 88.71 $\pm$ 1.79 \\*
25\% & 992 & 248 & ResNet-18 & 86.42 $\pm$ 2.26 & 86.23 $\pm$ 2.54 \\*
25\% & 992 & 248 & PMSLK-Net before pruning & 79.66 $\pm$ 4.53 & 80.48 $\pm$ 4.25 \\*
25\% & 992 & 248 & PMSLK-Net after masking & 42.53 $\pm$ 10.82 & 26.99 $\pm$ 11.96 \\
10\% & 397 & 99 & PMSLK-Net-50/70 retrained & 83.40 $\pm$ 1.64 & 83.20 $\pm$ 1.47 \\*
10\% & 397 & 99 & Inception-ResNet-v2 & 82.24 $\pm$ 2.44 & 82.16 $\pm$ 2.69 \\*
10\% & 397 & 99 & DenseNet-121 & 80.27 $\pm$ 6.09 & 80.37 $\pm$ 5.15 \\*
10\% & 397 & 99 & PMSLK-Net before pruning & 75.77 $\pm$ 4.20 & 75.81 $\pm$ 3.83 \\*
10\% & 397 & 99 & ResNet-18 & 75.59 $\pm$ 1.81 & 75.55 $\pm$ 1.86 \\*
10\% & 397 & 99 & Xception & 75.01 $\pm$ 3.44 & 74.65 $\pm$ 3.67 \\*
10\% & 397 & 99 & PMSLK-Net after masking & 35.79 $\pm$ 3.15 & 18.96 $\pm$ 5.34 \\
5\% & 198 & 50 & PMSLK-Net-50/70 retrained & 78.68 $\pm$ 0.53 & 78.37 $\pm$ 0.62 \\*
5\% & 198 & 50 & Inception-ResNet-v2 & 69.46 $\pm$ 6.61 & 67.07 $\pm$ 8.16 \\*
5\% & 198 & 50 & ResNet-18 & 66.82 $\pm$ 4.01 & 65.78 $\pm$ 3.95 \\*
5\% & 198 & 50 & PMSLK-Net before pruning & 66.33 $\pm$ 13.11 & 64.32 $\pm$ 13.53 \\*
5\% & 198 & 50 & DenseNet-121 & 66.31 $\pm$ 15.06 & 62.93 $\pm$ 20.31 \\*
5\% & 198 & 50 & PMSLK-Net after masking & 41.30 $\pm$ 12.21 & 28.73 $\pm$ 9.88 \\*
5\% & 198 & 50 & Xception & 31.05 $\pm$ 7.29 & 15.65 $\pm$ 10.53 \\
\end{longtable}
}

\section{Natural-image subset results under the common recipe}
Imagenette-4 and Imagewoof-4 use the class selections and partitions specified in Section~S1 and the main Methods. Each test set contains 200 images per class. All models use random initialization.
On both tasks, immediate masking lowers accuracy and fixed-mask retraining raises it above the dense starting value. The larger increase on Imagewoof-4 (5.28 percentage points, compared with 2.18 on Imagenette-4) shows that the benefit varies with the classification task even when the architecture and pruning rates are fixed.
\begin{table}[!htbp]
\centering
\caption{Natural-image subset performance, including performance after masking. Each result is based on five seeds and 800 test images.}
\label{tab:natural_all}
\small\setlength{\tabcolsep}{4pt}
\begin{tabular}{lrrr}
\toprule
\bfseries Condition & \bfseries Model & \bfseries Accuracy (\%) & \bfseries Macro-F1 (\%) \\
\midrule
Imagenette-4 & PMSLK-Net-50/70 retrained & 92.43 $\pm$ 0.80 & 92.42 $\pm$ 0.81 \\
Imagenette-4 & Inception-ResNet-v2 & 92.00 $\pm$ 0.87 & 92.00 $\pm$ 0.87 \\
Imagenette-4 & Xception & 91.50 $\pm$ 1.50 & 91.51 $\pm$ 1.50 \\
Imagenette-4 & PMSLK-Net before pruning & 90.25 $\pm$ 1.14 & 90.27 $\pm$ 1.16 \\
Imagenette-4 & DenseNet-121 & 90.18 $\pm$ 1.09 & 90.16 $\pm$ 1.12 \\
Imagenette-4 & ResNet-18 & 89.08 $\pm$ 1.27 & 89.10 $\pm$ 1.25 \\
Imagenette-4 & PMSLK-Net after masking & 86.48 $\pm$ 2.86 & 86.58 $\pm$ 2.74 \\
Imagewoof-4 & PMSLK-Net-50/70 retrained & 82.25 $\pm$ 1.53 & 82.25 $\pm$ 1.53 \\
Imagewoof-4 & PMSLK-Net before pruning & 76.98 $\pm$ 2.75 & 76.95 $\pm$ 2.76 \\
Imagewoof-4 & Xception & 76.50 $\pm$ 1.88 & 76.36 $\pm$ 1.94 \\
Imagewoof-4 & Inception-ResNet-v2 & 76.00 $\pm$ 1.41 & 75.86 $\pm$ 1.43 \\
Imagewoof-4 & DenseNet-121 & 73.98 $\pm$ 5.67 & 73.83 $\pm$ 5.82 \\
Imagewoof-4 & ResNet-18 & 68.48 $\pm$ 2.93 & 68.37 $\pm$ 3.15 \\
Imagewoof-4 & PMSLK-Net after masking & 62.68 $\pm$ 5.15 & 62.42 $\pm$ 5.98 \\
\bottomrule
\end{tabular}
\end{table}
\FloatBarrier

\section{PMRAM partitions and training results under the common recipe}
\label{sec:pmram}
The PMRAM v1 Raw archive contained 1,505 JPG images of size $512\times512$ across four classes \citep{mannan2024pmram}. The dataset description lists 1,600 raw images; the counts and splits here use the 1,505 files present in the downloaded archive. The supplied augmented archive was not used. We compared decoded RGB dimensions and pixel bytes, retained the first path for each exact match, and removed 95 internal duplicates. Comparison against all 6,000 images in the original BRISC2025 training and test partitions identified two further exact matches, which were excluded. The retained counts were 368 glioma, 327 meningioma, 341 no tumor, and 372 pituitary images.

In that class order, training counts were 245/218/227/248, validation counts were 62/54/57/62, and test counts were 61/55/57/62. Total partition sizes were 938/235/235. A class-stratified split first reserved one-sixth of the images for testing, then divided the remainder 80/20 into training and validation sets, using split seed 42 for both steps. These partitions were fixed, and five seeds varied model initialization and training order. Training used the common RGB resize and intensity scaling, AdamW at $10^{-3}$, zero weight decay, batch size 64, at most 500 epochs, minimum-raw-validation-loss checkpoint selection, and five-epoch-moving-average early stopping. PMSLK-Net was pruned at 50/70 from each dense checkpoint and followed the same fixed-mask retraining procedure. All four architectures were trained from scratch on PMRAM.

PMSLK-Net's accuracy increased from its corresponding dense checkpoint after pruning and retraining in all five runs. The fixed pruning pair therefore supported effective learning with fewer active connections on this MRI task. Table~\ref{tab:pmram_seeds} includes the results before pruning, after masking, and after retraining alongside the baselines.

{\small
\begin{longtable}{@{}lrr@{}}
\caption{PMRAM test performance by seed. All conditions use the same 235 test images. Mean $\pm$ SD summarizes the five training runs.}\label{tab:pmram_seeds}\\
\toprule
\bfseries Seed / summary & \bfseries Accuracy (\%) & \bfseries Macro-F1 (\%) \\
\midrule
\endfirsthead
\multicolumn{3}{l}{\tablename\ \thetable\ (continued)}\\
\toprule
\bfseries Seed / summary & \bfseries Accuracy (\%) & \bfseries Macro-F1 (\%) \\
\midrule
\endhead
\bottomrule
\endfoot
\multicolumn{3}{@{}l}{\textbf{PMSLK-Net before pruning}} \\*
1 & 83.83 & 83.56 \\*
10 & 87.66 & 86.96 \\*
11 & 90.21 & 90.17 \\*
100 & 88.51 & 88.43 \\*
110 & 84.68 & 84.18 \\*
Mean $\pm$ SD & 86.98 $\pm$ 2.67 & 86.66 $\pm$ 2.80 \\ \addlinespace[4pt]
\multicolumn{3}{@{}l}{\textbf{PMSLK-Net after masking}} \\*
1 & 51.91 & 39.39 \\*
10 & 28.51 & 14.79 \\*
11 & 54.47 & 48.78 \\*
100 & 50.64 & 37.98 \\*
110 & 32.77 & 22.47 \\*
Mean $\pm$ SD & 43.66 $\pm$ 12.06 & 32.68 $\pm$ 13.75 \\ \addlinespace[4pt]
\multicolumn{3}{@{}l}{\textbf{PMSLK-Net-50/70}} \\*
1 & 91.91 & 91.83 \\*
10 & 94.47 & 94.38 \\*
11 & 92.77 & 92.62 \\*
100 & 91.49 & 91.32 \\*
110 & 92.77 & 92.64 \\*
Mean $\pm$ SD & 92.68 $\pm$ 1.14 & 92.56 $\pm$ 1.16 \\ \addlinespace[4pt]
\multicolumn{3}{@{}l}{\textbf{DenseNet-121}} \\*
1 & 91.06 & 90.94 \\*
10 & 85.53 & 85.46 \\*
11 & 91.49 & 91.42 \\*
100 & 81.70 & 81.01 \\*
110 & 85.96 & 85.57 \\*
Mean $\pm$ SD & 87.15 $\pm$ 4.12 & 86.88 $\pm$ 4.34 \\ \addlinespace[4pt]
\multicolumn{3}{@{}l}{\textbf{Xception}} \\*
1 & 84.68 & 84.73 \\*
10 & 86.38 & 86.13 \\*
11 & 87.66 & 87.50 \\*
100 & 84.68 & 84.33 \\*
110 & 83.40 & 83.20 \\*
Mean $\pm$ SD & 85.36 $\pm$ 1.66 & 85.18 $\pm$ 1.67 \\ \addlinespace[4pt]
\multicolumn{3}{@{}l}{\textbf{Inception-ResNet-v2}} \\*
1 & 90.21 & 90.02 \\*
10 & 84.68 & 84.19 \\*
11 & 89.79 & 89.64 \\*
100 & 91.91 & 91.84 \\*
110 & 89.79 & 89.53 \\*
Mean $\pm$ SD & 89.28 $\pm$ 2.71 & 89.04 $\pm$ 2.87 \\ \addlinespace[4pt]
\end{longtable}
}
\FloatBarrier

\section{Controlled spatial-relation configurations and results}
Table~\ref{tab:synthetic_all} reports the controlled spatial-relation results and parameter counts. Shallow GAP/GMP models use both signal conditions at distances 4, 6, 8, and 10; compact models use both conditions at distance 8; DeepPlain, TinyVGG, and TinyResNet use the weak condition at distance 8. Section~\ref{sec:supp_protocol} defines the generator; the main Methods subsection ``Controlled spatial-relation task'' specifies split sizes and optimization settings.

With clear cues, the larger shallow kernel improves both GAP and GMP performance at every distance. Under weak signal, the shallow GAP models remain near chance, while the larger-kernel GMP model exceeds 89\% at all four distances. This dependence on readout is consistent with strong local cue responses being retained by maximum aggregation. At distance 8, the deeper $3\times3$-stem models also classify the weak cues accurately and exceed their $15\times15$ counterparts. The experiment therefore supports early broad spatial support for the shallow architecture, while showing that subsequent spatial processing changes the value of a larger stem kernel.

\begin{figure}[!htbp]
\centering
\includegraphics[width=\textwidth]{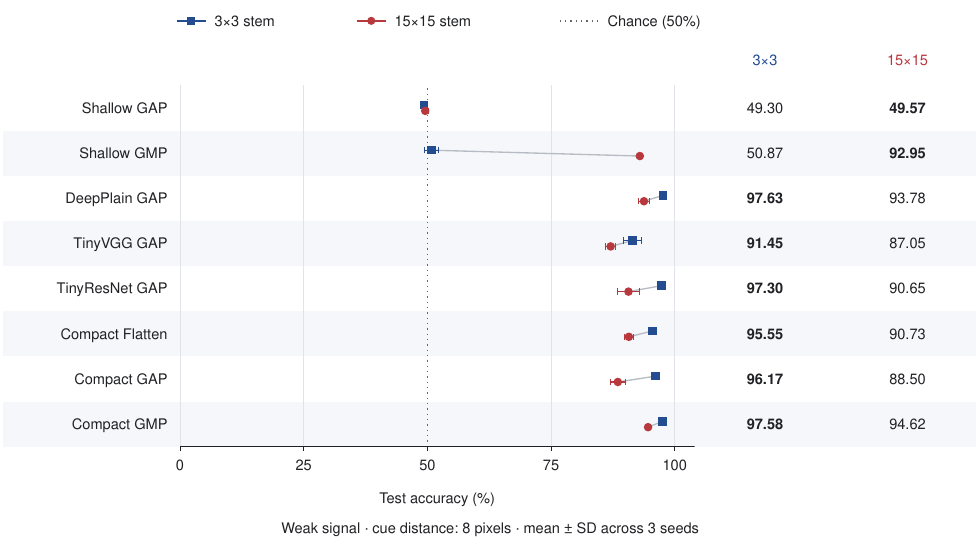}
\caption{Stem-kernel comparisons for shallow GAP/GMP and six deeper model families under weak signal at distance 8. Points and aligned numerical labels show mean accuracy; horizontal error bars give sample SD across three seeds. The dotted line marks 50\% chance; bold values identify the larger mean within each stem pair. Each run uses 4,000 training, 1,000 validation, and 2,000 test images, with no pruning. Within a family, changing the stem preserves channel widths and downstream architecture while changing parameter count. Cross-family comparisons also change the architecture. Table~S9 gives parameter counts and metrics for the configurations described here.}
\label{fig:supp_synthetic_families}
\end{figure}

\paragraph{Synthetic architecture definitions.}
All stems use stride 1 and symmetric padding, mapping one input channel to a fixed family-specific width with a $3\times3$ or $15\times15$ kernel. All subsequent spatial convolutions have $3\times3$ kernels and padding 1. Pooling transitions use $2\times2$ max pooling with stride 2. The family definitions are as follows.

\begin{description}[leftmargin=0pt,style=nextline]
\item[Shallow GAP/GMP.]
A 16-channel stem and ReLU are followed by global average or max pooling and a 16-to-2 linear classifier. The stem has no BN. These models contain 194 parameters with the smaller stem and 3,650 with the larger stem.
\item[DeepPlain.]
A 16-channel stem is followed by six additional 16-to-16 convolutions. All seven convolutions have BN and ReLU. Spatial resolution remains $32\times32$ throughout. GAP and a 16-to-2 linear classifier form the head.
\item[TinyVGG.]
A 16-channel stem with BN and ReLU precedes three pooling--convolution sequences with channel transitions 16-to-32, 32-to-64, and 64-to-64. Each convolution has BN and ReLU. The final tensor has shape $64\times4\times4$; GAP and a 64-to-2 linear classifier form the head.
\item[Compact Flatten/GAP/GMP.]
A 16-channel stem with BN and ReLU precedes two Conv--Conv--Pool groups. The first group uses 16-to-16 and 16-to-16 convolutions, and the second uses 16-to-32 and 32-to-32 convolutions. Every convolution has BN and ReLU. The shared feature-extractor architecture produces $32\times8\times8$ features. Flatten gives a 2,048-to-2 linear classifier; GAP and GMP each give a 32-to-2 classifier. The three readout variants are trained independently from the common extractor architecture.
\item[TinyResNet.]
A 16-channel stem with BN and ReLU precedes five two-convolution residual blocks with $(\mathrm{input},\mathrm{output},\mathrm{stride})$ equal to $(16,16,1)$, $(16,32,2)$, $(32,32,1)$, $(32,64,2)$, and $(64,64,1)$. A block applies convolution--BN--ReLU followed by convolution--BN, adds the shortcut, then applies ReLU. Width-changing blocks use a stride-2 $1\times1$ convolution and BN on the shortcut. GAP on the final $64\times8\times8$ tensor and a 64-to-2 linear layer form the head.
\end{description}

Convolutional biases are enabled in the shallow, DeepPlain, and TinyVGG families and disabled in the compact and residual families. Linear layers include biases. Changing the stem kernel preserves a family's channel widths and downstream architecture while changing its parameter count. Comparisons across families additionally change depth, normalization, pooling, residual connections, and readout; the complete parameter counts are reported with the results.

\def\TableCaption{Accuracy and macro-F1 for the controlled spatial-relation configurations described in Section~S9. Stem denotes the square stem-kernel width, and $d$ is the positive-template cue-center distance in pixels. All conditions use 4,000 training, 1,000 validation, and 2,000 test images. Each cell averages three seeds.}
\def\TableLabel{tab:synthetic_all}
{\small\setlength{\tabcolsep}{4pt}\begin{longtable}{lrrrrrr}
\caption{\TableCaption}\label{\TableLabel}\\
\toprule
\bfseries Condition & \bfseries Family & \bfseries Stem & \bfseries $d$ & \bfseries Parameters & \bfseries Accuracy (\%) & \bfseries Macro-F1 (\%) \\
\midrule
\endfirsthead
\multicolumn{7}{@{}l}{\tablename\ \thetable\ (continued)}\\
\toprule
\bfseries Condition & \bfseries Family & \bfseries Stem & \bfseries $d$ & \bfseries Parameters & \bfseries Accuracy (\%) & \bfseries Macro-F1 (\%) \\
\midrule
\endhead
\midrule
\multicolumn{7}{r}{\emph{Continued on next page}}\\
\endfoot
\bottomrule
\endlastfoot
Clear & compact\_flatten & 3 & 8 & 22,898 & 100.00 $\pm$ 0.00 & 100.00 $\pm$ 0.00 \\
Clear & compact\_flatten & 15 & 8 & 26,354 & 100.00 $\pm$ 0.00 & 100.00 $\pm$ 0.00 \\
Clear & compact\_gap & 3 & 8 & 18,866 & 100.00 $\pm$ 0.00 & 100.00 $\pm$ 0.00 \\
Clear & compact\_gap & 15 & 8 & 22,322 & 100.00 $\pm$ 0.00 & 100.00 $\pm$ 0.00 \\
Clear & compact\_gmp & 3 & 8 & 18,866 & 100.00 $\pm$ 0.00 & 100.00 $\pm$ 0.00 \\
Clear & compact\_gmp & 15 & 8 & 22,322 & 100.00 $\pm$ 0.00 & 100.00 $\pm$ 0.00 \\
Clear & shallow\_gap & 3 & 4 & 194 & 67.08 $\pm$ 2.59 & 66.42 $\pm$ 3.28 \\
Clear & shallow\_gap & 3 & 6 & 194 & 50.33 $\pm$ 1.12 & 45.67 $\pm$ 1.99 \\
Clear & shallow\_gap & 3 & 8 & 194 & 50.40 $\pm$ 0.61 & 46.35 $\pm$ 2.24 \\
Clear & shallow\_gap & 3 & 10 & 194 & 50.07 $\pm$ 2.00 & 44.95 $\pm$ 6.62 \\
Clear & shallow\_gap & 15 & 4 & 3,650 & 82.77 $\pm$ 1.45 & 82.72 $\pm$ 1.41 \\
Clear & shallow\_gap & 15 & 6 & 3,650 & 84.25 $\pm$ 3.38 & 84.18 $\pm$ 3.43 \\
Clear & shallow\_gap & 15 & 8 & 3,650 & 82.20 $\pm$ 2.26 & 82.13 $\pm$ 2.23 \\
Clear & shallow\_gap & 15 & 10 & 3,650 & 78.52 $\pm$ 4.40 & 78.47 $\pm$ 4.34 \\
Clear & shallow\_gmp & 3 & 4 & 194 & 82.28 $\pm$ 1.63 & 82.23 $\pm$ 1.67 \\
Clear & shallow\_gmp & 3 & 6 & 194 & 61.20 $\pm$ 2.23 & 56.46 $\pm$ 4.01 \\
Clear & shallow\_gmp & 3 & 8 & 194 & 50.45 $\pm$ 0.51 & 42.33 $\pm$ 3.60 \\
Clear & shallow\_gmp & 3 & 10 & 194 & 50.17 $\pm$ 2.44 & 48.08 $\pm$ 2.08 \\
Clear & shallow\_gmp & 15 & 4 & 3,650 & 97.63 $\pm$ 0.29 & 97.63 $\pm$ 0.29 \\
Clear & shallow\_gmp & 15 & 6 & 3,650 & 100.00 $\pm$ 0.00 & 100.00 $\pm$ 0.00 \\
Clear & shallow\_gmp & 15 & 8 & 3,650 & 100.00 $\pm$ 0.00 & 100.00 $\pm$ 0.00 \\
Clear & shallow\_gmp & 15 & 10 & 3,650 & 100.00 $\pm$ 0.00 & 100.00 $\pm$ 0.00 \\
Weak & compact\_flatten & 3 & 8 & 22,898 & 95.55 $\pm$ 0.40 & 95.55 $\pm$ 0.40 \\
Weak & compact\_flatten & 15 & 8 & 26,354 & 90.73 $\pm$ 0.86 & 90.73 $\pm$ 0.86 \\
Weak & compact\_gap & 3 & 8 & 18,866 & 96.17 $\pm$ 0.63 & 96.16 $\pm$ 0.64 \\
Weak & compact\_gap & 15 & 8 & 22,322 & 88.50 $\pm$ 1.55 & 88.48 $\pm$ 1.55 \\
Weak & compact\_gmp & 3 & 8 & 18,866 & 97.58 $\pm$ 0.24 & 97.58 $\pm$ 0.24 \\
Weak & compact\_gmp & 15 & 8 & 22,322 & 94.62 $\pm$ 0.13 & 94.62 $\pm$ 0.13 \\
Weak & deep\_plain & 3 & 8 & 14,338 & 97.63 $\pm$ 0.65 & 97.63 $\pm$ 0.65 \\
Weak & deep\_plain & 15 & 8 & 17,794 & 93.78 $\pm$ 1.05 & 93.78 $\pm$ 1.05 \\
Weak & shallow\_gap & 3 & 4 & 194 & 48.85 $\pm$ 2.56 & 47.88 $\pm$ 3.39 \\
Weak & shallow\_gap & 3 & 6 & 194 & 48.97 $\pm$ 1.09 & 40.49 $\pm$ 6.98 \\
Weak & shallow\_gap & 3 & 8 & 194 & 49.30 $\pm$ 0.52 & 44.05 $\pm$ 4.50 \\
Weak & shallow\_gap & 3 & 10 & 194 & 49.62 $\pm$ 2.33 & 46.02 $\pm$ 4.57 \\
Weak & shallow\_gap & 15 & 4 & 3,650 & 48.97 $\pm$ 1.86 & 46.01 $\pm$ 3.73 \\
Weak & shallow\_gap & 15 & 6 & 3,650 & 49.30 $\pm$ 0.75 & 40.66 $\pm$ 7.39 \\
Weak & shallow\_gap & 15 & 8 & 3,650 & 49.57 $\pm$ 0.60 & 45.77 $\pm$ 1.84 \\
Weak & shallow\_gap & 15 & 10 & 3,650 & 51.30 $\pm$ 2.52 & 49.12 $\pm$ 5.97 \\
Weak & shallow\_gmp & 3 & 4 & 194 & 60.78 $\pm$ 1.78 & 60.61 $\pm$ 1.71 \\
Weak & shallow\_gmp & 3 & 6 & 194 & 50.13 $\pm$ 1.14 & 48.39 $\pm$ 1.91 \\
Weak & shallow\_gmp & 3 & 8 & 194 & 50.87 $\pm$ 1.43 & 48.70 $\pm$ 1.83 \\
Weak & shallow\_gmp & 3 & 10 & 194 & 50.52 $\pm$ 0.12 & 49.61 $\pm$ 1.06 \\
Weak & shallow\_gmp & 15 & 4 & 3,650 & 89.02 $\pm$ 0.63 & 89.02 $\pm$ 0.62 \\
Weak & shallow\_gmp & 15 & 6 & 3,650 & 93.48 $\pm$ 0.65 & 93.48 $\pm$ 0.65 \\
Weak & shallow\_gmp & 15 & 8 & 3,650 & 92.95 $\pm$ 0.23 & 92.95 $\pm$ 0.23 \\
Weak & shallow\_gmp & 15 & 10 & 3,650 & 92.02 $\pm$ 0.58 & 92.02 $\pm$ 0.58 \\
Weak & tiny\_resnet & 3 & 8 & 169,778 & 97.30 $\pm$ 0.23 & 97.30 $\pm$ 0.23 \\
Weak & tiny\_resnet & 15 & 8 & 173,234 & 90.65 $\pm$ 2.29 & 90.65 $\pm$ 2.29 \\
Weak & tiny\_vgg & 3 & 8 & 60,706 & 91.45 $\pm$ 1.78 & 91.43 $\pm$ 1.80 \\
Weak & tiny\_vgg & 15 & 8 & 64,162 & 87.05 $\pm$ 1.05 & 87.02 $\pm$ 1.08 \\
\end{longtable}
}

\section{Effective receptive field (ERF) analysis under the common recipe}
\label{sec:erf_supp}
\subsection{Sampling, endpoints, and gradient definition}
The matched-resolution analysis compares feature maps whose width and height are one-half ($112\times112$) or one-eighth ($28\times28$) of the $224\times224$ input dimensions. At each endpoint, the gradient map measures input sensitivity at the center of the feature map.

All ERF analyses use the same 128 BRISC2025 test images (32 per class) and five trained checkpoints per model. Baseline checkpoints come from the common training configuration; PMSLK-Net uses the corresponding 50/70 retrained checkpoints. Within each class, images were ranked by the SHA-256 hash of the UTF-8 string \texttt{erf-cohort-v1|42|} followed by the test-relative image path with forward slashes; the first 32 were selected. The standard RGB resize and tensor conversion were retained. Each model was evaluated in FP32 with fixed BN statistics; TF32 and stochastic training operations were disabled.

\begin{samepage}
Let $F_c(u,v)$ denote channel $c$ at the central feature index $(u,v)=(\lfloor H/2\rfloor,\lfloor W/2\rfloor)$. For input channel $q$ and location $(i,j)$, the positive-gradient map is
\begin{equation}
 z=\sum_c\max(F_c(u,v),0),\qquad
 G(i,j)=\sum_{q=1}^{3}\max\!\left(\frac{\partial z}{\partial x_q(i,j)},0\right).
\end{equation}
\end{samepage}
This follows the central-cell positive-gradient aggregation used in the official RepLKNet analysis \citep{ding2022replknet}, within the input-sensitivity framework of \citet{luo2016effective}. Absolute-gradient maps replace the final positive-part operation by an absolute value while retaining the same objective $z$.

For each seed, raw maps are averaged over the 128 images and normalized to sum to one. Each normalized pixel value is its share of the total gradient mass. We rank these values from largest to smallest and count the fewest pixels needed to reach 90\% of that mass. With descending pixel masses $g_{(1)}\geq\cdots\geq g_{(N)}$ and $N=224^2$, this count is expressed as a percentage of the input pixels:
\begin{equation}
 A_{90}=\frac{100}{N}\min\left\{k:\sum_{i=1}^{k}g_{(i)}\geq0.90\right\}.
\end{equation}
The pixels contributing to this area can form separate regions; they need not be contiguous. Each seed contributes one $A_{90}$ measurement. Display maps average the five normalized seed maps and divide by the resulting panel peak; all panels share the same logarithmic color scale. Both rows of Figure~\ref{fig:erf_matched28} preserve the $224\times224$ input grid; $112\times112$ and $28\times28$ denote the feature maps at which the gradients are evaluated. $A_{90}$ uses all $224^2$ input pixels as its denominator.

The $28\times28$ endpoints are \texttt{stages.2}, \texttt{features.denseblock2}, \texttt{layer2}, and \texttt{block2} for PMSLK-Net, DenseNet-121, ResNet-18, and Xception, respectively. Their central feature index is $(14,14)$; adjacent feature positions correspond to steps of eight pixels on the input grid (cumulative stride 8). The corresponding reference centers in input coordinates (input anchors), indexed from zero, are $(112,112)$, $(114,114)$, $(112,112)$, and $(115,115)$ because padding and pooling offsets differ. All heatmaps preserve input coordinates. The matched-resolution design is informed by stage-wise ERF analyses in Conv2Former and TransMorph \citep{hou2024conv2former,chen2022transmorph}.

At $112\times112$ (one-half the input width and height), PMSLK-Net is sampled after its first multi-scale block, while DenseNet-121 and ResNet-18 are sampled after their stem activations and before max pooling. The maximum numbers of spatial convolutions along these paths are two, one, and one, respectively; PMSLK-Net also contains a $1\times1$ fusion. Their channel counts are 96, 64, and 64. Xception's two valid stem convolutions produce $109\times109$ features for the same input; this endpoint is reported separately in Table~\ref{tab:erf}.

\begin{figure}[!htbp]
\centering
\includegraphics[width=\textwidth]{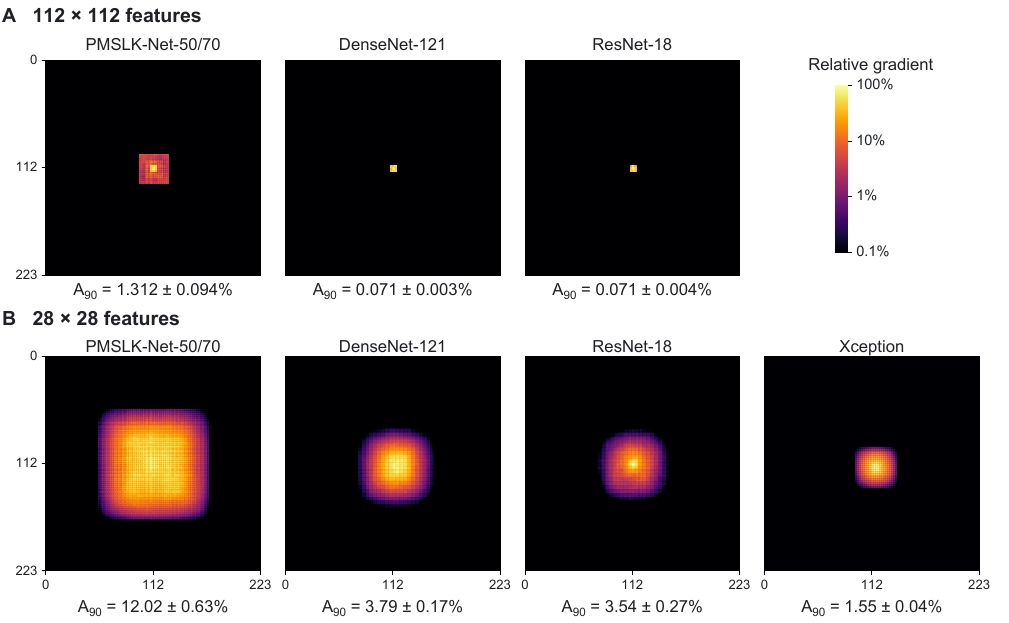}
\caption{Effective receptive fields under the common training recipe at (A) $112\times112$ and (B) $28\times28$ feature maps. Only row B includes Xception because its early feature map is $109\times109$. All panels use the same $224\times224$ input coordinates and logarithmic scale for peak-normalized gradients. Labels give $A_{90}$ (mean $\pm$ sample SD across five seeds on 128 shared images).}
\label{fig:erf_matched28}
\end{figure}

\subsection{Architectural support and interpretation}
For a convolution or pooling operation with kernel $k_\ell$, dilation $d_\ell$, and stride $s_\ell$, the receptive-field side $r_\ell$ and input sampling interval $j_\ell$ satisfy
\begin{equation}
 r_\ell=r_{\ell-1}+(k_\ell-1)d_\ell j_{\ell-1},\qquad
 j_\ell=s_\ell j_{\ell-1},\qquad r_0=j_0=1.
\end{equation}
For PMSLK-Net's spatially aligned branches, the maximal architectural support follows the widest contributing path \citep{araujo2019computing}. PMSLK-Net's stride-2 stem gives $r=3,j=2$. The first-stage $3\times3$, $9\times9$, and $15\times15$ branches consequently have support sides 7, 19, and 31 input pixels. The widest paths through Stages~1--3 have support sides 31, 59, and 115, with output sampling intervals 2, 4, and 8. These values are bounds from the architecture; the measured gradient distribution additionally depends on weights, masks, activations, and inputs. GAP aggregates the final $28\times28$ spatial grid, while the reported ERF objective selects one feature cell.

The same recurrence gives a theoretical receptive field (TRF) side of 7 pixels at the early DenseNet-121 and ResNet-18 endpoints. At $28\times28$, ResNet-18 has $r=11$ after stem pooling, $r=43$ after its first residual stage, and $r=99$ after its second. DenseNet-121 has $r=11$ after stem pooling; its six first-block $3\times3$ convolutions give a maximal path of $r=59$, transition pooling gives $r=63$, and twelve second-block $3\times3$ convolutions give $r=255$. Thus the maximal TRF sides at the matched-$28\times28$ endpoints are 115, 255, and 99 for PMSLK-Net, DenseNet-121, and ResNet-18. The theoretical size describes architectural reach, while $A_{90}$ describes how learned input sensitivity is distributed within that reach.

Table~\ref{tab:erf} also gives native final-feature measurements. PMSLK-Net's final feature map is $28\times28$; the other final maps are $7\times7$. These rows describe each model's own final representation. The matched-$28\times28$ rows address a common spatial resolution. Channel widths, depth, connectivity, and training history remain model-specific in both analyses.

Both positive- and absolute-gradient measurements place PMSLK-Net above the compared baselines at the matched resolutions. At the native final endpoints, the three deeper baselines have larger $A_{90}$ values, approximately 49\% for positive gradients versus 12\% for PMSLK-Net. These measurements show that PMSLK-Net's sensitivity spans more input pixels at the sampled high-resolution stages, whereas the deeper baselines have broader sensitivity at their own final endpoints. The result addresses spatial sensitivity at these measured feature cells; the final GAP classifier aggregates responses across the entire feature grid.

\begin{table}[!htbp]
\centering
\caption{ERF area at the stated native endpoints. A90 is the percentage of input pixels accumulating 90\% gradient mass (mean $\pm$ sample SD across five seeds). Positive and absolute refer to input-gradient aggregation. The early Xception row has a distinct feature-grid size. PMSLK-Net's matched-$28\times28$ and final rows refer to the same measured endpoint.}
\label{tab:erf}
\small
\renewcommand{\arraystretch}{1.0}
\begin{tabular}{@{}llrrr@{}}
\toprule
\bfseries Endpoint & \bfseries Model & \bfseries $C\times H\times W$ & \bfseries Positive A90 (\%) & \bfseries Absolute A90 (\%)\\
\midrule
Stride 2 & PMSLK-Net-50/70 & $96\times112\times112$ & 1.312 $\pm$ 0.094 & 1.393 $\pm$ 0.054 \\
 & DenseNet-121 & $64\times112\times112$ & 0.071 $\pm$ 0.003 & 0.083 $\pm$ 0.002 \\
 & ResNet-18 & $64\times112\times112$ & 0.071 $\pm$ 0.004 & 0.082 $\pm$ 0.000 \\
 & Xception & $64\times109\times109$ & 0.066 $\pm$ 0.005 & 0.081 $\pm$ 0.002 \\
\midrule
Stride 8 & PMSLK-Net-50/70 & $384\times28\times28$ & 12.023 $\pm$ 0.626 & 12.172 $\pm$ 0.667 \\
 & DenseNet-121 & $512\times28\times28$ & 3.794 $\pm$ 0.169 & 3.824 $\pm$ 0.194 \\
 & ResNet-18 & $128\times28\times28$ & 3.542 $\pm$ 0.268 & 3.546 $\pm$ 0.121 \\
 & Xception & $256\times28\times28$ & 1.550 $\pm$ 0.041 & 1.562 $\pm$ 0.039 \\
\midrule
Final & PMSLK-Net-50/70 & $384\times28\times28$ & 12.023 $\pm$ 0.626 & 12.172 $\pm$ 0.667 \\
 & DenseNet-121 & $1024\times7\times7$ & 48.855 $\pm$ 5.348 & 51.180 $\pm$ 5.601 \\
 & ResNet-18 & $512\times7\times7$ & 49.591 $\pm$ 8.072 & 51.692 $\pm$ 8.663 \\
 & Xception & $2048\times7\times7$ & 49.351 $\pm$ 4.089 & 50.859 $\pm$ 5.112 \\
\bottomrule
\end{tabular}
\end{table}

\section{Convolutional and linear computation}
\label{sec:mac_comparison}
Table~\ref{tab:mac_comparison} uses one RGB $224\times224$ input and the four-class heads used in the experiments. Each convolution contributes $H_oW_oC_o(C_i/g)k_hk_w$ MACs, where $H_o,W_o$ are output dimensions, $C_i,C_o$ are channel counts, $g$ is the number of groups, and $k_h,k_w$ are kernel dimensions. Linear layers contribute the product of input and output dimensions for each processed vector. Counts use dense tensor shapes. Attention projections are included; attention mixing and softmax are excluded, as are normalization, activation, pooling, bias and residual additions, and elementwise gating. The counts describe the specified arithmetic components; latency was not measured in this analysis.

Layer-wise counts were cross-checked against traced convolutional and linear operations. SLaK's custom depthwise layers were counted from their actual weights and output dimensions. UniRepLKNet was counted in the training-form branch structure used for evaluation. The MaxPool variant reduces the count from 61.072G to 24.656G by moving the Stage~2--3 spatial processing to smaller grids, quantifying the cost of the main model's higher-resolution processing.

\begin{table}[!htbp]
\centering
\caption{Convolutional and linear MACs under dense execution. M and G denote $10^6$ parameters and $10^9$ MACs. $\dagger$ marks attention-based or hybrid models: projections are counted, while attention mixing and softmax are excluded.}
\label{tab:mac_comparison}
\small
\begin{tabular}{@{}lrr@{}}
\toprule
\bfseries Model & \bfseries Parameters (M) & \bfseries Conv.+Linear MACs (G) \\
\midrule
PMSLK-Net & 10.845 & 61.072 \\
PMSLK-Net, MaxPool & 10.845 & 24.656 \\
DenseNet-121 & 6.958 & 2.833 \\
Xception & 20.815 & 4.551 \\
Inception-ResNet-v2 & 54.313 & 6.467 \\
ResNet-18 & 11.179 & 1.814 \\
EfficientNet-B0 & 4.013 & 0.385 \\
MobileNetV2 & 2.229 & 0.299 \\
MobileViTv2-1.0$^{\dagger}$ & 4.391 & 1.412 \\
TinyViT-5M$^{\dagger}$ & 5.073 & 1.158 \\
InceptionNeXt-Tiny & 25.760 & 4.186 \\
SLaK-T & 49.709 & 8.704 \\
DeiT-Tiny$^{\dagger}$ & 5.525 & 1.075 \\
UniRepLKNet-P & 10.570 & 1.628 \\
Swin-Tiny$^{\dagger}$ & 27.522 & 4.350 \\
ConvNeXt-Pico & 8.535 & 1.367 \\
\bottomrule
\end{tabular}
\end{table}

\FloatBarrier
\section{Distribution of removed connections}
\label{sec:mask_allocation}
We counted zero entries in the saved binary pruning masks for five runs of each policy. All policies removed exactly 6,690,816 weights from the same dense starting checkpoints. Table~\ref{tab:mask_allocation} divides removed entries by the total weights in each group. Under global all-convolution and spatial-convolution ranking, the $9\times9$ and $15\times15$ branches together accounted for 96.12$\,\pm\,$0.21\% and 97.25$\,\pm\,$0.11\% of all removals. The denominator for these two percentages is the total number of removed weights.

\begin{table}[!htbp]
\centering
\caption{Pruned weights within each group (\%): mean $\pm$ sample SD across five runs. Fixed values are shown without SD. Stage groups aggregate the three stages. Both global policies exclude the stem.}
\label{tab:mask_allocation}
\small
\begin{tabular}{@{}lrrr@{}}
\toprule
\bfseries Weight group & \bfseries Selective 50/70 & \bfseries Global all conv. & \bfseries Global spatial conv. \\
\midrule
Stem $3\times3$ & 0.00 & 0.00 & 0.00 \\
Stage $3\times3$ branches & 0.00 & 59.67 $\pm$ 2.28 & 60.46 $\pm$ 2.35 \\
Stage $9\times9$ branches & 50.00 & 66.24 $\pm$ 1.15 & 67.00 $\pm$ 1.15 \\
Stage $15\times15$ branches & 70.00 & 60.73 $\pm$ 0.48 & 61.46 $\pm$ 0.45 \\
$1\times1$ fusion & 0.00 & 40.54 $\pm$ 3.73 & 0.00 \\
\bottomrule
\end{tabular}
\end{table}

\begin{samepage}
All three policies left the stem unmasked. Both global masks reduced connections in the stage-wise local and regional branches, and the all-convolution policy also pruned the $1\times1$ fusion layers. Selective 50/70 preserved all stage-wise $3\times3$ branches and $1\times1$ fusion layers. The two approaches achieved similar mean classification results while retaining different connectivity patterns. This distribution supports explicit branch-wise control as a property of selective pruning.
\end{samepage}

\FloatBarrier
\section{Statistical comparisons under the common recipe}
\label{sec:stat_contrasts}
Five run-specific scores on the fixed 894-image test partition were used for each model. Two-sided $t$-tests with Welch's correction compared PMSLK-Net-50/70 with DenseNet-121, Xception, and Inception-ResNet-v2. Two-sided paired $t$-tests compared it with the two global-pruning policies, paired by the shared dense starting checkpoint and retraining seed. Holm correction covered the ten tests for five contrasts and two metrics \citep{holm1979simple}. Confidence intervals are pointwise, unadjusted 95\% intervals for mean differences.

DenseNet-121, Xception and Inception-ResNet-v2 use the common training recipe reported in Table~\ref{tab:common_all}; PMSLK-Net uses the common dense recipe followed by 50/70 pruning and retraining. The two global-pruning comparisons use the stem-excluded conditions described in Section~S1. These are exploratory comparisons of training-run variability on the fixed partition already used to compare pruning pairs. The additional-recipe comparison is reported separately in Section~S14 and Table~\ref{tab:recipe_stat_contrasts}.

\begin{table}[!htbp]
\centering
\caption{Exploratory common-recipe comparisons on the fixed test partition. Differences are PMSLK-Net-50/70 minus comparator, in percentage points (pp). Five runs per model; Holm-adjusted $p$ values cover the ten common-recipe tests. Confidence intervals are pointwise and unadjusted.}
\label{tab:stat_contrasts}
\small
\begin{tabular}{@{}llrrr@{}}
\toprule
\bfseries Comparator & \bfseries Metric & \bfseries Difference (pp) & \bfseries Pointwise 95\% CI (pp) & \bfseries Holm $p$ \\
\midrule
DenseNet-121 & Accuracy & +1.25 & $[-0.02, 2.53]$ & 0.3161 \\
DenseNet-121 & Macro-F1 & +1.22 & $[-0.09, 2.54]$ & 0.3161 \\
Xception & Accuracy & +1.32 & $[0.83, 1.81]$ & 0.0046 \\
Xception & Macro-F1 & +1.36 & $[0.91, 1.81]$ & 0.0017 \\
Inception-ResNet-v2 & Accuracy & +1.48 & $[0.76, 2.19]$ & 0.0250 \\
Inception-ResNet-v2 & Macro-F1 & +1.59 & $[0.77, 2.41]$ & 0.0285 \\
Global pruning (branches + fusion) & Accuracy & +0.07 & $[-0.24, 0.37]$ & 1.0000 \\
Global pruning (branches + fusion) & Macro-F1 & +0.07 & $[-0.22, 0.36]$ & 1.0000 \\
Global pruning (branches only) & Accuracy & +0.07 & $[-0.17, 0.30]$ & 1.0000 \\
Global pruning (branches only) & Macro-F1 & +0.07 & $[-0.15, 0.29]$ & 1.0000 \\
\bottomrule
\end{tabular}
\end{table}

Under the common recipe, PMSLK-Net-50/70 had higher accuracy and macro-F1 than Xception and Inception-ResNet-v2 at the 0.05 level after Holm correction. The accuracy differences were 1.32 percentage points versus Xception (Holm-adjusted $p=0.0046$) and 1.48 points versus Inception-ResNet-v2 ($p=0.0250$). The mean accuracy gap from DenseNet-121, the strongest baseline under the common recipe, was 1.25 points (pointwise 95\% CI, $-0.02$--2.53; $p=0.3161$). Neither metric detected a difference from DenseNet-121 or the two global-pruning policies after correction. These results summarize variability across five training runs on this fixed test partition; a non-significant comparison does not establish equivalence.

\section{Training-recipe sensitivity}
\label{sec:baseline_sensitivity}

\subsection{Scope and common conditions}
The common initial recipe provides the reference comparison in Table~\ref{tab:common_all} under shared optimization settings. This section reports the additional-recipe comparison separately. The additional experiments cover all fourteen baselines: eight Transformer, hybrid and modern convolutional models; DenseNet-121; and five further CNNs (Xception, Inception-ResNet-v2, ResNet-18, EfficientNet-B0 and MobileNetV2). PMSLK-Net is also evaluated with three additional dense-training recipes, each followed by the same selective pruning and retraining procedure. This assessment follows the benchmarking principle of considering suitable training settings for each model~\citep{isensee2024revisited}. FP32 comparisons for ConvNeXt-Pico and UniRepLKNet-P additionally examine numerical sensitivity.

Every configuration uses the same 3,969 training, 993 validation and 894 test images, the same five model seeds, and random initialization. RGB conversion, bilinear resizing to $224\times224$, scaling to $[0,1]$, cross-entropy loss, and the absence of augmentation and channel-wise standardization are unchanged. The common and additional configurations share a maximum of 500 epochs. Early stopping monitors the five-epoch moving average of validation loss with patience 10; each run retains the earliest checkpoint attaining its minimum raw validation loss. All five runs contribute to each summary.

Tables~\ref{tab:adapted_settings} and \ref{tab:extended_settings} specify the additional optimizer settings; Table~\ref{tab:recipe_sources} and the descriptions below separate source values from local adaptations. Adam and AdamW use $\beta_1=0.9$, $\beta_2=0.999$ and $\epsilon=10^{-8}$. SGD uses momentum 0.9; SGD-N denotes SGD with Nesterov momentum. For AdamW in the eight-model adapted comparison, biases, scalar and one-dimensional parameters, and model-declared exclusions receive no weight decay. All other configurations apply their stated decay to all trainable parameters. No additional gradient clipping or exponential moving average is used.

Warmup increases LR linearly from zero over the first five epochs of the eight architecture-specific configurations. Cosine schedules span 100 epochs including warmup, then hold the stated minimum; early stopping remains active. Plateau schedules monitor raw validation loss. Their observations begin after warmup where applicable. The DenseNet sensitivity configurations use no warmup. These schedule lengths and stopping rules are study-specific adaptations.

Published configurations supplied optimizer choices and starting values, with their dataset, initialization and model variant identified in Table~\ref{tab:recipe_sources}. For ConvNeXt-Pico, UniRepLKNet-P, MobileViTv2-1.0 and SLaK-T, the large global batches of the source recipes were reduced to 64 for the available hardware. The learning rates were scaled as $\eta=\eta_{\mathrm{source}}(B/B_{\mathrm{source}})$; MobileViTv2's minimum learning rate was scaled by the same factor. The other eight-model configurations retain the source batch sizes listed in Table~\ref{tab:adapted_settings}. The cosine decay horizon was shortened from 300 to 100 epochs, with validation-based early stopping retained. These choices adapt the optimization schedule to the study's training protocol; preprocessing and the classification objective remain fixed.

DenseNet's additional configurations cover two optimizer families. The AdamW-low configuration borrows its optimizer, learning rate, batch size and constant schedule from a randomly initialized DenseNet-121 in a brain-MRI study~\citep{kakon2026stability}. The SGD configurations use the original DenseNet family's Nesterov momentum and weight decay~\citep{huang2017densely}. Comparing learning rates 0.1 and 0.01 assesses initial step-size sensitivity with the remaining SGD settings fixed. Validation-triggered learning-rate reductions replace the source's fixed-epoch reductions so that the schedule responds to observed progress under early stopping. The lower SGD learning rate and Plateau settings are local sensitivity choices; Table~\ref{tab:recipe_sources} records them separately from the published values.

\begin{table}[!htbp]
\centering
\caption{Additional training configurations. LR is the peak learning rate; WD is weight decay; B is batch size; WU is the number of warmup epochs. A schedule's floor is its minimum LR. SGD-N denotes SGD with Nesterov momentum. The common setting is included for comparison.}
\label{tab:adapted_settings}
\small\setlength{\tabcolsep}{4pt}
\begin{tabularx}{\textwidth}{@{}l@{\hspace{12pt}}l r r r r >{\raggedright\arraybackslash}X@{}}
\toprule
\bfseries Model / condition & \bfseries Optimizer & \bfseries LR & \bfseries WD & \bfseries B & \bfseries WU & \bfseries LR schedule \\
\midrule
Common & AdamW & $10^{-3}$ & 0 & 64 & 0 & Constant \\
Swin-Tiny & AdamW & $10^{-4}$ & $10^{-4}$ & 32 & 5 & Plateau: $\times0.5$, patience 7, floor $10^{-7}$ \\
ConvNeXt-Pico & AdamW & $6.25\!\times\!10^{-5}$ & 0.05 & 64 & 5 & Cosine 100; floor $10^{-6}$ \\
UniRepLKNet-P & AdamW & $6.25\!\times\!10^{-5}$ & 0.05 & 64 & 5 & Cosine 100; floor $10^{-6}$ \\
DeiT-Tiny & Adam & $10^{-4}$ & 0 & 32 & 5 & Constant after warmup \\
TinyViT-5M & SGD & $10^{-4}$ & $10^{-3}$ & 100 & 5 & One $\times0.9$ change after epoch 30 \\
MobileViTv2-1.0 & AdamW & $4.6875\!\times\!10^{-4}$ & 0.013 & 64 & 5 & Cosine 100; floor $4.6875\!\times\!10^{-5}$ \\
InceptionNeXt-Tiny & SGD & 0.004 & $5\!\times\!10^{-4}$ & 16 & 5 & Cosine 100; floor $4\!\times\!10^{-5}$ \\
SLaK-T & AdamW & $6.25\!\times\!10^{-5}$ & 0.05 & 64 & 5 & Cosine 100; floor $10^{-6}$ \\
\midrule
DenseNet: AdamW-low & AdamW & $10^{-4}$ & 0 & 32 & 0 & Constant \\
DenseNet: SGD-0.1 & SGD-N & 0.1 & $10^{-4}$ & 64 & 0 & Plateau: $\times0.1$, patience 3, floor $10^{-6}$ \\
DenseNet: SGD-0.01 & SGD-N & 0.01 & $10^{-4}$ & 64 & 0 & Plateau: $\times0.1$, patience 3, floor $10^{-6}$ \\
\bottomrule
\end{tabularx}
\end{table}

{\small
\begin{longtable}{@{}>{\raggedright\arraybackslash}p{0.23\textwidth}>{\raggedright\arraybackslash}p{0.34\textwidth}>{\raggedright\arraybackslash}p{0.38\textwidth}@{}}
\caption{Recipe sources and adaptations. Global batch size is the total number of samples per update across all devices. Data processing, the 500-epoch ceiling, validation-loss stopping, and checkpoint selection follow the study protocol.}\label{tab:recipe_sources}\\
\toprule
\bfseries Model & \bfseries Source configuration & \bfseries Application in this study \\
\midrule
\endfirsthead
\multicolumn{3}{@{}l}{\tablename\ \thetable\ (continued)}\\
\toprule \bfseries Model & \bfseries Source configuration & \bfseries Application in this study \\
\midrule\endhead
\bottomrule\endfoot
Swin-Tiny~\citep{lu2026mtaswin} & MRI study: AdamW, LR $10^{-4}$, WD $10^{-4}$, batch size 32; Plateau $\times0.5$/patience 7; maximum 200 and stopping patience 20. Includes a scratch control. & Retain optimizer, LR, WD, batch size and Plateau settings; add five-epoch warmup. \\
\addlinespace[3pt]
DeiT-Tiny~\citep{waema2026convdeit} & Scratch plant-image control: Adam, LR $10^{-4}$, WD 0, batch size 32, constant LR; maximum 200 and stopping patience 20. & Retain these optimizer and batch settings; add five-epoch warmup. Use the non-distilled model. \\
\addlinespace[3pt]
TinyViT-5M~\citep{ramirez2026small} & Scratch TinyViT ShapeNet experiment; the paper does not specify the model size. SGD, LR $10^{-4}$, momentum 0.9, WD 0.001, batch size 100; one 10\% LR reduction after 30 of 50 epochs. & Apply the reported optimizer settings to TinyViT-5M; retain the single $\times0.9$ reduction and add five-epoch warmup. \\
\addlinespace[3pt]
ConvNeXt-Pico~\citep{liu2022convnext} & Official family ImageNet-1K recipe: AdamW, LR 0.004, WD 0.05, global batch size 4,096, warmup 20, cosine 300. & Apply to Pico; batch size 64 and linear LR scaling give $6.25\times10^{-5}$; warmup 5 and cosine 100. \\
\addlinespace[3pt]
UniRepLKNet-P~\citep{ding2024unireplknet} & Official P ImageNet-1K recipe: AdamW, LR 0.004, WD 0.05, global batch size 4,096, warmup 5, cosine 300. & Use the authors' batch-based linear LR scaling at batch size 64 and shorten the cosine horizon to 100. \\
\addlinespace[3pt]
MobileViTv2-1.0~\citep{mehta2022mobilevitv2} & Official ImageNet-1K settings for width 1.0: AdamW, LR 0.0075, WD 0.013, global batch size 1,024, minimum LR 0.00075, warmup 20,000 updates, cosine 300. & Locally scale LR and its minimum by 64/1024; use warmup 5 and cosine 100. \\
\addlinespace[3pt]
InceptionNeXt-Tiny~\citep{liu2026geocean} & Cytology scratch controls using InceptionNeXt-S/B: SGD, LR 0.004, momentum 0.9, WD 0.0005, batch size 16, cosine 300. & Apply to Tiny; add warmup 5 and cosine 100 with a local floor of $4\times10^{-5}$. \\
\addlinespace[3pt]
SLaK-T~\citep{liu2023slak} & Official T ImageNet-1K optimizer recipe: AdamW, LR 0.004, WD 0.05, global batch size 4,096, warmup 20, cosine 300. & Locally scale LR at batch size 64; use warmup 5 and cosine 100. Dynamic-sparsity settings are specified below. \\
\addlinespace[3pt]
DenseNet: AdamW-low~\citep{kakon2026stability} & Randomly initialized DenseNet-121: AdamW, LR $10^{-4}$, batch size 32, constant LR, maximum 25 and stopping patience 5. WD is unreported. & Borrow optimizer, LR, batch size and constant schedule; retain WD 0 from our common protocol. \\
\addlinespace[3pt]
DenseNet: SGD~\citep{huang2017densely} & SGD with Nesterov momentum 0.9, WD $10^{-4}$ and LR0.1. CIFAR family uses B64; ImageNet DenseNet-121 uses B256 and tenfold epoch-based LR decreases. & Borrow SGD/Nesterov/WD and family B64. Test LR0.1 and a local LR0.01 alternative; use validation-driven tenfold decreases with patience 3. \\
\addlinespace[3pt]
\end{longtable}
}

\subsection{Additional CNN configurations and PMSLK-Net training}
The five remaining CNN baselines each received three additional configurations (Table~\ref{tab:extended_settings}). The Adam-med settings borrow scratch-training optimizer choices from medical-image studies: Xception uses Adam with LR $10^{-3}$ and batch 32 from \citet{reyes2024brain}; Inception-ResNet-v2 uses Adam with LR $10^{-4}$ from \citet{hou2023fundus}; ResNet-18 uses Adam with LR $10^{-3}$ and batch 128 from MedMNIST~\citep{yang2023medmnist}; and MobileNetV2 and EfficientNet-B0 use Adam with LR $10^{-4}$ and batch size 32 from the triplet- and focal-loss conditions in \citet{patel2026sickle}. These studies use different datasets and objectives. Their preprocessing, pretrained variants, classification heads and selection metrics are not transferred. Weight decay remains zero, and the study's validation-loss protocol replaces their stopping and checkpoint rules.

Each CNN also received two settings based on its original optimizer family: SGD for Xception and ResNet-18, and RMSProp for Inception-ResNet-v2, MobileNetV2 and EfficientNet-B0~\citep{chollet2017xception,he2016deep,szegedy2017inceptionresnet,sandler2018mobilenetv2,tan2019efficientnet}. The high/low settings differ only in initial LR, with the low value one-tenth of the high value. EfficientNet's high LR, 0.004, follows the official implementation's batch scaling, $0.016\times64/256$, rather than the paper's reported LR of 0.256; its five-epoch warmup also follows that implementation. The other family settings use no warmup. All Plateau settings in Table~\ref{tab:extended_settings} monitor raw validation loss with patience 3, a tenfold LR reduction, an absolute improvement threshold of zero and minimum LR $10^{-6}$. Plateau replaces the source decay schedules; it also replaces MedMNIST's epoch-50/75 reductions for ResNet's Adam-med condition. The other Adam-med settings use constant LR. Batch sizes, the lower family LRs and Plateau timing are local adaptations, not established optima for BRISC2025.

RMSProp-TF denotes the TensorFlow-style implementation provided by \texttt{timm.optim.RMSpropTF}: $\epsilon$ is inside the square root and LR is applied inside momentum. All RMSProp conditions use decay 0.9 and momentum 0.9. Inception-ResNet-v2 and MobileNetV2 use $\epsilon=1$ and WD $4\times10^{-5}$; EfficientNet-B0 uses $\epsilon=10^{-3}$ and WD $10^{-5}$. CNN SGD uses ordinary momentum 0.9 without Nesterov acceleration. All fifteen additional CNN conditions use FP16 training and FP32 validation/testing. Each condition was evaluated across five seeds. We reused the existing Xception Adam-med runs and trained the other conditions anew. Inception-ResNet-v2 Adam-med used a physical batch size of 64.

PMSLK-Net received three additional dense-training settings: AdamW at LR $10^{-4}$, and SGD with Nesterov momentum 0.9 at LR 0.1 or 0.01. AdamW-low is a local tenfold reduction from the common dense LR. The SGD settings transfer DenseNet's optimizer family and weight decay as alternatives for PMSLK-Net~\citep{huang2017densely}; their Plateau schedule is a local choice. Every condition uses the canonical single-$3\times3$, stride-2 stem and 10,845,028 parameters. For each of five seeds, dense training starts from random initialization, and its validation-selected checkpoint is pruned at the fixed 50/70 setting: 50\% of the $9\times9$ branch weights and 70\% of the $15\times15$ branch weights are removed. The stem, stage-wise $3\times3$ branches and $1\times1$ fusion layers remain dense. Each resulting mask is held fixed during retraining with a newly initialized AdamW optimizer, constant LR $10^{-4}$, zero weight decay and a batch size of 64. Both training stages use FP16, FP32 validation, the 500-epoch ceiling and the same validation-loss stopping rule. This adds fifteen complete dense--prune--retrain pipelines, with two fitted stages per seed. The test-accuracy comparison and all PMSLK-Net results in Table~\ref{tab:recipe_comparison} use the retrained checkpoints. For the new conditions, checkpoints before pruning and after masking were not tested.

\subsection{Dynamic sparsity and numerical precision}
Both recipes use the dynamic-sparsity settings in Section~S1.2. The official SLaK-T command uses an update interval of 2,000 and rate 0.5, whereas the paper's Appendix B.3 reports 100 and 0.3~\citep{liu2023slak}. The 400-step interval and 100-epoch decay are local settings shared by the common and adapted conditions. The common optimizer LR is constant; the adapted optimizer LR follows Table~\ref{tab:adapted_settings}. Drop-path remains zero for SLaK-T, ConvNeXt-Pico and UniRepLKNet-P; other models retain their original implementation settings.

Common precision settings and the SLaK-T exceptions are specified in Sections~S1.1 and S1.2. The adapted FP16 ConvNeXt-Pico and UniRepLKNet-P runs recorded 17--19 overflow-related skipped optimizer steps per run. Each model was also trained in FP32 with the same configuration and five seeds. These paired settings assess sensitivity to numerical precision; both sets of results are retained.

\subsection{Checkpoint selection, test-accuracy comparison and results}
Checkpoint selection is performed within each run using its minimum raw validation cross-entropy. The additional-recipe comparison reports each model's configuration with the highest mean test accuracy across all five fixed seeds, considering every evaluated common, adapted and precision condition. Macro-F1 and sample SDs are reported from the same configuration and all five runs. PMSLK-Net is compared using the retrained checkpoints after the complete 50/70 pruning--retraining procedure. The reporting configurations are identified after the test results are available, making this an exploratory comparison on a reused test partition. The original validation-based configuration choices remain in the unchanged execution records; they coincide with the configurations attaining the highest mean test accuracy for all fifteen models. Candidate counts and training costs differ across models; the comparison does not represent an equal-compute hyperparameter search. No seed is excluded for poor performance. Table~\ref{tab:recipe_comparison} reports all 46 conditions, and main Table~2 reports each model's configuration with the highest mean test accuracy. Table~\ref{tab:common_all} reports the common-recipe results.

Additional configurations improve mean test accuracy over the common setting for ten of the fourteen baselines. PMSLK-Net-50/70 retains the highest mean accuracy among the evaluated models at 97.90\%. The common configuration gives the highest mean test accuracy for TinyViT-5M, MobileViTv2-1.0, InceptionNeXt-Tiny and SLaK-T. Adapted settings give the highest means for Swin-Tiny and DeiT-Tiny, and their FP32 variants for ConvNeXt-Pico and UniRepLKNet-P. DenseNet-121 performs best with AdamW-low. The literature-informed configurations produce different outcomes across models and numerical precision settings. For the five CNNs, the highest mean test accuracies are obtained with Xception and ResNet-18 Adam-med, Inception-ResNet-v2 and EfficientNet-B0 RMSProp-low, and MobileNetV2 RMSProp-high. All five have higher mean test accuracy than their common settings, although several other tested configurations perform worse. PMSLK-Net achieves its highest mean test accuracy with the common dense recipe followed by 50/70 pruning and retraining. Its mean retrained validation CE is 0.0927, compared with 0.1006, 0.1153 and 0.1019 for the additional AdamW-low, SGD-0.1 and SGD-0.01 dense recipes, respectively. These results characterize sensitivity within the evaluated configurations.

The architectural ablations and pruning comparisons retain their original configurations and checkpoints. Sections~S6--S8 and S10 report the reduced-data, natural-image, PMRAM and ERF results under the common recipe. The corresponding results under the model-specific recipes used in the main text are given in Section~S16.

\clearpage
{\small
\begin{longtable}{@{}p{0.23\textwidth}p{0.23\textwidth}rrr@{}}
\caption{Results of all common and additional training conditions. Values are means and sample SDs over five seeds. Validation CE summarizes each run's minimum validation cross-entropy. Bold rows identify each model's configuration with the highest mean test accuracy for the additional-recipe comparison; Macro-F1 is taken from the same configuration. Every test uses the same 894 images. PMSLK-Net configuration names identify the dense-training recipe, while its validation and test scores are measured after fixed 50/70 pruning and retraining.}\label{tab:recipe_comparison}\\
\toprule
\bfseries Model & \bfseries Configuration & \bfseries Validation CE & \bfseries Accuracy (\%) & \bfseries Macro-F1 (\%) \\
\midrule
\endfirsthead
\multicolumn{5}{@{}l}{\tablename\ \thetable\ (continued)}\\
\toprule
\bfseries Model & \bfseries Configuration & \bfseries Validation CE & \bfseries Accuracy (\%) & \bfseries Macro-F1 (\%) \\
\midrule\endhead
\bottomrule\endfoot
Swin-Tiny & Common (FP16) & $1.2848\pm0.1392$ & $39.46\pm9.05$ & $23.48\pm15.97$ \\*
 & \textbf{Adapted (FP16)} & \textbf{0.3084$\,\pm\,$0.0345} & \textbf{90.94$\,\pm\,$0.57} & \textbf{90.83$\,\pm\,$0.56} \\
\addlinespace[4pt]
ConvNeXt-Pico & Common (FP16) & $1.2929\pm0.0994$ & $32.55\pm12.87$ & $20.29\pm14.91$ \\*
 & Adapted (FP16) & $1.2395\pm0.0402$ & $46.13\pm1.27$ & $41.33\pm3.46$ \\*
 & \textbf{Adapted (FP32)} & \textbf{0.3482$\,\pm\,$0.0230} & \textbf{85.50$\,\pm\,$0.58} & \textbf{85.33$\,\pm\,$0.69} \\
\addlinespace[4pt]
UniRepLKNet-P & Common (FP16) & $1.2516\pm0.0808$ & $43.36\pm6.10$ & $31.88\pm11.07$ \\*
 & Adapted (FP16) & $1.2214\pm0.0935$ & $47.23\pm8.93$ & $40.64\pm16.56$ \\*
 & \textbf{Adapted (FP32)} & \textbf{0.3153$\,\pm\,$0.0145} & \textbf{85.21$\,\pm\,$0.81} & \textbf{85.25$\,\pm\,$0.76} \\
\addlinespace[4pt]
DeiT-Tiny & Common (FP16) & $0.4623\pm0.0415$ & $78.70\pm2.31$ & $79.42\pm2.17$ \\*
 & \textbf{Adapted (FP16)} & \textbf{0.2770$\,\pm\,$0.0139} & \textbf{88.03$\,\pm\,$1.30} & \textbf{88.11$\,\pm\,$1.30} \\
\addlinespace[4pt]
TinyViT-5M & \textbf{Common (FP16)} & \textbf{0.2245$\,\pm\,$0.0079} & \textbf{90.34$\,\pm\,$1.15} & \textbf{90.39$\,\pm\,$1.24} \\*
 & Adapted (FP16) & $0.4952\pm0.0320$ & $78.84\pm1.53$ & $78.85\pm1.70$ \\
\addlinespace[4pt]
MobileViTv2-1.0 & \textbf{Common (FP16)} & \textbf{0.2900$\,\pm\,$0.0219} & \textbf{90.78$\,\pm\,$1.43} & \textbf{90.97$\,\pm\,$1.38} \\*
 & Adapted (FP16) & $0.4949\pm0.0781$ & $84.68\pm2.76$ & $84.67\pm2.93$ \\
\addlinespace[4pt]
InceptionNeXt-Tiny & \textbf{Common (FP16)} & \textbf{0.2553$\,\pm\,$0.0502} & \textbf{88.99$\,\pm\,$2.61} & \textbf{88.79$\,\pm\,$2.75} \\*
 & Adapted (FP16) & $0.6661\pm0.0894$ & $72.62\pm2.69$ & $71.83\pm2.93$ \\
\addlinespace[4pt]
SLaK-T & \textbf{Common (FP16)} & \textbf{0.2722$\,\pm\,$0.0773} & \textbf{86.62$\,\pm\,$4.54} & \textbf{86.92$\,\pm\,$4.06} \\*
 & Adapted (FP16) & $0.3468\pm0.0257$ & $84.23\pm1.10$ & $84.11\pm1.17$ \\
\addlinespace[4pt]
DenseNet-121 & Common (FP16) & $0.1070\pm0.0285$ & $96.64\pm1.04$ & $96.72\pm1.07$ \\*
 & \textbf{AdamW-low (FP16)} & \textbf{0.0984$\,\pm\,$0.0125} & \textbf{97.11$\,\pm\,$0.44} & \textbf{97.14$\,\pm\,$0.42} \\*
 & SGD-0.1 (FP16) & $0.2033\pm0.0284$ & $91.57\pm1.34$ & $91.51\pm1.27$ \\*
 & SGD-0.01 (FP16) & $0.1070\pm0.0096$ & $95.17\pm0.47$ & $95.39\pm0.47$ \\
\addlinespace[4pt]
Xception & Common (FP16) & $0.0902\pm0.0129$ & $96.58\pm0.39$ & $96.59\pm0.35$ \\*
 & \textbf{Adam-med (FP16)} & \textbf{0.0847$\,\pm\,$0.0187} & \textbf{96.91$\,\pm\,$0.94} & \textbf{96.97$\,\pm\,$0.93} \\*
 & SGD-high (FP16) & $0.3468\pm0.0713$ & $85.44\pm3.44$ & $85.45\pm3.40$ \\*
 & SGD-low (FP16) & $0.1014\pm0.0146$ & $96.62\pm0.30$ & $96.67\pm0.28$ \\
\addlinespace[4pt]
Inception-ResNet-v2 & Common (FP16) & $0.1002\pm0.0124$ & $96.42\pm0.59$ & $96.35\pm0.67$ \\*
 & Adam-med (FP16) & $0.1400\pm0.0186$ & $95.50\pm1.37$ & $95.37\pm1.62$ \\*
 & RMSProp-high (FP16) & $0.2234\pm0.1137$ & $90.78\pm6.52$ & $90.97\pm6.12$ \\*
 & \textbf{RMSProp-low (FP16)} & \textbf{0.0934$\,\pm\,$0.0118} & \textbf{97.16$\,\pm\,$0.54} & \textbf{97.14$\,\pm\,$0.55} \\
\addlinespace[4pt]
ResNet-18 & Common (FP16) & $0.1427\pm0.0202$ & $95.23\pm1.68$ & $95.17\pm1.74$ \\*
 & \textbf{Adam-med (FP16)} & \textbf{0.1243$\,\pm\,$0.0088} & \textbf{96.24$\,\pm\,$0.58} & \textbf{96.20$\,\pm\,$0.59} \\*
 & SGD-high (FP16) & $0.2289\pm0.1088$ & $91.05\pm4.30$ & $90.92\pm4.39$ \\*
 & SGD-low (FP16) & $0.1665\pm0.0168$ & $95.26\pm0.43$ & $95.20\pm0.42$ \\
\addlinespace[4pt]
EfficientNet-B0 & Common (FP16) & $0.2003\pm0.0209$ & $93.24\pm0.72$ & $93.29\pm0.73$ \\*
 & Adam-med (FP16) & $0.5557\pm0.0589$ & $83.36\pm0.80$ & $83.55\pm0.52$ \\*
 & RMSProp-high (FP16) & $0.2383\pm0.0522$ & $89.06\pm3.34$ & $88.90\pm3.36$ \\*
 & \textbf{RMSProp-low (FP16)} & \textbf{0.1278$\,\pm\,$0.0137} & \textbf{95.30$\,\pm\,$1.29} & \textbf{95.25$\,\pm\,$1.33} \\
\addlinespace[4pt]
MobileNetV2 & Common (FP16) & $0.2465\pm0.0478$ & $91.16\pm1.50$ & $91.23\pm1.39$ \\*
 & Adam-med (FP16) & $0.4816\pm0.0349$ & $79.93\pm2.29$ & $79.86\pm2.39$ \\*
 & \textbf{RMSProp-high (FP16)} & \textbf{0.1716$\,\pm\,$0.0128} & \textbf{96.00$\,\pm\,$0.50} & \textbf{95.98$\,\pm\,$0.45} \\*
 & RMSProp-low (FP16) & $0.1906\pm0.0232$ & $93.22\pm1.14$ & $93.22\pm1.22$ \\
\addlinespace[4pt]
PMSLK-Net-50/70 & \textbf{Common dense (FP16)} & \textbf{0.0927$\,\pm\,$0.0065} & \textbf{97.90$\,\pm\,$0.22} & \textbf{97.94$\,\pm\,$0.25} \\*
 & AdamW-low dense (FP16) & $0.1006\pm0.0100$ & $96.85\pm0.66$ & $96.90\pm0.63$ \\*
 & SGD-0.1 dense (FP16) & $0.1153\pm0.0131$ & $95.97\pm1.39$ & $96.07\pm1.41$ \\*
 & SGD-0.01 dense (FP16) & $0.1019\pm0.0059$ & $96.58\pm0.61$ & $96.65\pm0.60$ \\
\end{longtable}
}

{\small\setlength{\tabcolsep}{4pt}
\begin{table}[!htbp]
\centering
\caption{Additional CNN settings and PMSLK-Net dense-training settings. Labels match Table~\ref{tab:recipe_comparison}. All use FP16 training and FP32 validation/testing. LR, WD, B and WU denote initial/peak learning rate, weight decay, physical batch size and warmup epochs. Plateau uses factor 0.1, patience 3 and floor $10^{-6}$. PMSLK-Net subsequently uses the fixed 50/70 pruning and common retraining protocol described above.}\label{tab:extended_settings}
\begin{tabular}{@{}>{\raggedright\arraybackslash}p{0.32\textwidth}lrrrrl@{}}
\toprule
\bfseries Model / condition & \bfseries Optimizer & \bfseries LR & \bfseries WD & \bfseries B & \bfseries WU & \bfseries Schedule \\
\midrule
Xception: Adam-med & Adam & 0.001 & 0 & 32 & 0 & Constant \\
Xception: SGD-high & SGD & 0.045 & $10^{-5}$ & 64 & 0 & Plateau \\
Xception: SGD-low & SGD & 0.0045 & $10^{-5}$ & 64 & 0 & Plateau \\
\addlinespace[3pt]
Inception-ResNet-v2: Adam-med & Adam & $10^{-4}$ & 0 & 64 & 0 & Constant \\
Inception-ResNet-v2: RMSProp-high & RMSProp-TF & 0.045 & $4\!\times\!10^{-5}$ & 64 & 0 & Plateau \\
Inception-ResNet-v2: RMSProp-low & RMSProp-TF & 0.0045 & $4\!\times\!10^{-5}$ & 64 & 0 & Plateau \\
\addlinespace[3pt]
ResNet-18: Adam-med & Adam & 0.001 & 0 & 128 & 0 & Plateau \\
ResNet-18: SGD-high & SGD & 0.1 & $10^{-4}$ & 64 & 0 & Plateau \\
ResNet-18: SGD-low & SGD & 0.01 & $10^{-4}$ & 64 & 0 & Plateau \\
\addlinespace[3pt]
EfficientNet-B0: Adam-med & Adam & $10^{-4}$ & 0 & 32 & 0 & Constant \\
EfficientNet-B0: RMSProp-high & RMSProp-TF & 0.004 & $10^{-5}$ & 64 & 5 & Plateau \\
EfficientNet-B0: RMSProp-low & RMSProp-TF & $4\!\times\!10^{-4}$ & $10^{-5}$ & 64 & 5 & Plateau \\
\addlinespace[3pt]
MobileNetV2: Adam-med & Adam & $10^{-4}$ & 0 & 32 & 0 & Constant \\
MobileNetV2: RMSProp-high & RMSProp-TF & 0.045 & $4\!\times\!10^{-5}$ & 96 & 0 & Plateau \\
MobileNetV2: RMSProp-low & RMSProp-TF & 0.0045 & $4\!\times\!10^{-5}$ & 96 & 0 & Plateau \\
\addlinespace[3pt]
PMSLK-Net: AdamW-low dense & AdamW & $10^{-4}$ & 0 & 64 & 0 & Constant \\
PMSLK-Net: SGD-0.1 dense & SGD-N & 0.1 & $10^{-4}$ & 64 & 0 & Plateau \\
PMSLK-Net: SGD-0.01 dense & SGD-N & 0.01 & $10^{-4}$ & 64 & 0 & Plateau \\
\bottomrule
\end{tabular}
\end{table}
}

\FloatBarrier

\subsection{Statistical comparisons after additional recipe exploration}
Table~\ref{tab:recipe_stat_contrasts} compares PMSLK-Net-50/70 with the highest-mean-test-accuracy configurations of DenseNet-121, Xception and Inception-ResNet-v2 in main Table~2. It also includes the two stem-excluded global-pruning conditions. The test forms and pairing rules follow Section~\ref{sec:stat_contrasts}. Holm correction covers the ten tests in this additional-recipe analysis, separately from the ten common-recipe tests in Table~\ref{tab:stat_contrasts}. Both families use the same stem-excluded global-pruning results. These exploratory comparisons use a test partition already examined during recipe and pruning comparisons.

\begin{table}[!htbp]
\centering
\caption{Exploratory comparisons after additional recipe exploration. Differences are PMSLK-Net-50/70 minus comparator, in percentage points (pp). Five runs per model; Holm-adjusted $p$ values cover the ten tests in this table. Confidence intervals are pointwise and unadjusted.}
\label{tab:recipe_stat_contrasts}
\small
\begin{tabular}{@{}llrrr@{}}
\toprule
\bfseries Comparator & \bfseries Metric & \bfseries Difference (pp) & \bfseries Pointwise 95\% CI (pp) & \bfseries Holm $p$ \\
\midrule
DenseNet-121 & Accuracy & +0.78 & $[0.25, 1.32]$ & 0.1071 \\
DenseNet-121 & Macro-F1 & +0.80 & $[0.28, 1.33]$ & 0.0907 \\
Xception & Accuracy & +0.98 & $[-0.18, 2.14]$ & 0.4657 \\
Xception & Macro-F1 & +0.98 & $[-0.16, 2.11]$ & 0.4657 \\
Inception-ResNet-v2 & Accuracy & +0.74 & $[0.08, 1.40]$ & 0.2406 \\
Inception-ResNet-v2 & Macro-F1 & +0.80 & $[0.13, 1.48]$ & 0.2189 \\
Global pruning (branches + fusion) & Accuracy & +0.07 & $[-0.24, 0.37]$ & 1.0000 \\
Global pruning (branches + fusion) & Macro-F1 & +0.07 & $[-0.22, 0.36]$ & 1.0000 \\
Global pruning (branches only) & Accuracy & +0.07 & $[-0.17, 0.30]$ & 1.0000 \\
Global pruning (branches only) & Macro-F1 & +0.07 & $[-0.15, 0.29]$ & 1.0000 \\
\bottomrule
\end{tabular}
\end{table}

None of these ten tests detected a difference at the 0.05 level after Holm correction. The mean accuracy gap from the strongest baseline in the additional-recipe comparison, Inception-ResNet-v2, was 0.74 percentage points (pointwise 95\% CI, 0.08--1.40; Holm-adjusted $p=0.2406$). These results do not establish equivalence; the table reports uncertainty across the five-run observations.

\FloatBarrier
\section{Common-recipe reference comparison}
\begin{table}[!htbp]
\centering
\caption{BRISC2025 performance with the common initial training recipe. Values are mean $\pm$ sample SD across five seeds. PMSLK-Net-50/70 is evaluated after pruning and retraining.}
\label{tab:common_all}
\small
\begin{tabular*}{\linewidth}{@{\extracolsep{\fill}}lrrr@{}}
\toprule
\textbf{Model} & \shortstack{\textbf{Params}\\\textbf{(M)}} & \shortstack{\textbf{Accuracy}\\\textbf{(\%)}} & \shortstack{\textbf{Macro-F1}\\\textbf{(\%)}} \\
\midrule
\textbf{PMSLK-Net-50/70} & 10.85 & \textbf{97.90 $\pm$ 0.22} & \textbf{97.94 $\pm$ 0.25} \\
DenseNet-121 & 6.96 & 96.64 $\pm$ 1.04 & 96.72 $\pm$ 1.07 \\
Xception & 20.82 & 96.58 $\pm$ 0.39 & 96.59 $\pm$ 0.35 \\
Inception-ResNet-v2 & 54.31 & 96.42 $\pm$ 0.59 & 96.35 $\pm$ 0.67 \\
\begin{tabular}[c]{@{}l@{}}PMSLK-Net\\before pruning\end{tabular} & 10.85 & 95.44 $\pm$ 0.66 & 95.42 $\pm$ 0.74 \\
ResNet-18 & 11.18 & 95.23 $\pm$ 1.68 & 95.17 $\pm$ 1.74 \\
EfficientNet-B0 & 4.01 & 93.24 $\pm$ 0.72 & 93.29 $\pm$ 0.73 \\
MobileNetV2 & 2.23 & 91.16 $\pm$ 1.50 & 91.23 $\pm$ 1.39 \\
MobileViTv2-1.0 & 4.39 & 90.78 $\pm$ 1.43 & 90.97 $\pm$ 1.38 \\
TinyViT-5M & 5.07 & 90.34 $\pm$ 1.15 & 90.39 $\pm$ 1.24 \\
InceptionNeXt-Tiny & 25.76 & 88.99 $\pm$ 2.61 & 88.79 $\pm$ 2.75 \\
SLaK-T & 49.71 & 86.62 $\pm$ 4.54 & 86.92 $\pm$ 4.06 \\
DeiT-Tiny & 5.53 & 78.70 $\pm$ 2.31 & 79.42 $\pm$ 2.17 \\
UniRepLKNet-P & 10.57 & 43.36 $\pm$ 6.10 & 31.88 $\pm$ 11.07 \\
Swin-Tiny & 27.52 & 39.46 $\pm$ 9.05 & 23.48 $\pm$ 15.97 \\
ConvNeXt-Pico & 8.53 & 32.55 $\pm$ 12.87 & 20.29 $\pm$ 14.91 \\
\bottomrule
\end{tabular*}
\par\vspace{3pt}
\begin{minipage}{\linewidth}\small\raggedright
Params denotes total trainable tensor entries; PMSLK-Net-50/70 retains 4.154M of 10.845M positions. The two PMSLK-Net rows share the same initial-training checkpoints. Section~S14 reports additional training configurations and results.
\end{minipage}
\end{table}

\FloatBarrier
\section{Results under fixed model-specific BRISC2025 recipes}
Inception-ResNet-v2 used RMSProp-low (learning rate 0.0045, batch size 64), DenseNet-121 used AdamW-low (0.0001, 32), and Xception used Adam-med (0.001, 32). Each baseline was trained from scratch with its fixed BRISC2025 recipe and five seeds at each of the four reduced BRISC2025 data fractions and on PMRAM, Barcelona PBC, Imagenette-4, and Imagewoof-4. For the four reduced-data fractions, PMRAM, Imagenette-4, and Imagewoof-4, the selected PMSLK-Net recipe matched the common recipe. We therefore reused its existing results for the same splits and seeds. For Barcelona PBC, we trained a five-class PMSLK-Net from scratch for each of the five seeds, applied the 50/70 configuration, and retrained with the pruning masks fixed (Section~\ref{sec:pbc}).
\begin{table}[!htbp]\centering\small
\caption{BRISC2025 5\% under fixed BRISC2025 recipes. Test accuracy and macro-F1 (\%) by training seed.}\begin{tabular*}{\linewidth}{@{\extracolsep{\fill}}llrrrrr@{}}\toprule
Model & Metric & 1 & 10 & 11 & 100 & 110 \\\midrule
PMSLK-Net-50/70 & Accuracy & 78.64 & 79.08 & 79.31 & 78.41 & 77.96 \\
 & Macro-F1 & 78.18 & 78.95 & 78.98 & 78.24 & 77.49 \\
PMSLK-Net before pruning & Accuracy & 68.90 & 74.83 & 72.48 & 43.18 & 72.26 \\
 & Macro-F1 & 63.00 & 74.45 & 71.12 & 41.35 & 71.69 \\
Inception-ResNet-v2 & Accuracy & 71.14 & 72.48 & 72.93 & 71.92 & 68.68 \\
 & Macro-F1 & 70.88 & 71.72 & 73.81 & 71.43 & 69.31 \\
DenseNet-121 & Accuracy & 79.31 & 78.08 & 82.10 & 77.40 & 75.73 \\
 & Macro-F1 & 79.58 & 76.44 & 81.55 & 77.84 & 76.20 \\
Xception & Accuracy & 59.40 & 63.42 & 74.38 & 70.58 & 67.23 \\
 & Macro-F1 & 57.99 & 63.16 & 74.12 & 68.29 & 65.94 \\
\bottomrule\end{tabular*}\end{table}
\begin{table}[!htbp]\centering\small
\caption{BRISC2025 10\% under fixed BRISC2025 recipes. Test accuracy and macro-F1 (\%) by training seed.}\begin{tabular*}{\linewidth}{@{\extracolsep{\fill}}llrrrrr@{}}\toprule
Model & Metric & 1 & 10 & 11 & 100 & 110 \\\midrule
PMSLK-Net-50/70 & Accuracy & 83.78 & 82.44 & 86.02 & 81.77 & 83.00 \\
 & Macro-F1 & 83.31 & 82.36 & 85.61 & 81.77 & 82.94 \\
PMSLK-Net before pruning & Accuracy & 82.10 & 71.14 & 76.62 & 76.06 & 72.93 \\
 & Macro-F1 & 81.64 & 71.43 & 74.03 & 77.03 & 74.91 \\
Inception-ResNet-v2 & Accuracy & 84.68 & 85.68 & 86.13 & 85.12 & 84.56 \\
 & Macro-F1 & 84.80 & 85.79 & 85.99 & 84.89 & 84.52 \\
DenseNet-121 & Accuracy & 81.77 & 84.68 & 84.56 & 85.23 & 80.09 \\
 & Macro-F1 & 81.43 & 84.47 & 83.90 & 84.75 & 77.99 \\
Xception & Accuracy & 82.89 & 78.64 & 81.10 & 75.84 & 75.50 \\
 & Macro-F1 & 83.28 & 77.97 & 81.21 & 75.71 & 75.93 \\
\bottomrule\end{tabular*}\end{table}
\begin{table}[!htbp]\centering\small
\caption{BRISC2025 25\% under fixed BRISC2025 recipes. Test accuracy and macro-F1 (\%) by training seed.}\begin{tabular*}{\linewidth}{@{\extracolsep{\fill}}llrrrrr@{}}\toprule
Model & Metric & 1 & 10 & 11 & 100 & 110 \\\midrule
PMSLK-Net-50/70 & Accuracy & 90.83 & 90.94 & 91.28 & 89.49 & 91.16 \\
 & Macro-F1 & 90.71 & 90.84 & 91.26 & 89.57 & 91.12 \\
PMSLK-Net before pruning & Accuracy & 78.52 & 87.36 & 75.28 & 78.64 & 78.52 \\
 & Macro-F1 & 79.41 & 87.83 & 76.87 & 78.63 & 79.66 \\
Inception-ResNet-v2 & Accuracy & 90.38 & 89.93 & 89.71 & 91.83 & 92.73 \\
 & Macro-F1 & 90.52 & 89.73 & 89.75 & 91.73 & 92.64 \\
DenseNet-121 & Accuracy & 89.49 & 87.47 & 90.38 & 89.04 & 88.03 \\
 & Macro-F1 & 89.38 & 87.20 & 90.56 & 89.23 & 88.02 \\
Xception & Accuracy & 89.93 & 92.51 & 92.62 & 92.17 & 91.05 \\
 & Macro-F1 & 90.08 & 92.50 & 92.62 & 92.21 & 91.16 \\
\bottomrule\end{tabular*}\end{table}
\begin{table}[!htbp]\centering\small
\caption{BRISC2025 50\% under fixed BRISC2025 recipes. Test accuracy and macro-F1 (\%) by training seed.}\begin{tabular*}{\linewidth}{@{\extracolsep{\fill}}llrrrrr@{}}\toprule
Model & Metric & 1 & 10 & 11 & 100 & 110 \\\midrule
PMSLK-Net-50/70 & Accuracy & 94.52 & 96.09 & 94.18 & 93.06 & 95.41 \\
 & Macro-F1 & 94.61 & 96.09 & 94.37 & 93.07 & 95.52 \\
PMSLK-Net before pruning & Accuracy & 84.00 & 92.51 & 74.83 & 83.45 & 83.33 \\
 & Macro-F1 & 84.30 & 92.48 & 74.69 & 84.27 & 83.17 \\
Inception-ResNet-v2 & Accuracy & 94.85 & 94.07 & 94.30 & 94.18 & 94.52 \\
 & Macro-F1 & 94.62 & 93.95 & 94.18 & 94.04 & 94.46 \\
DenseNet-121 & Accuracy & 91.16 & 94.52 & 94.30 & 92.51 & 90.38 \\
 & Macro-F1 & 90.93 & 94.47 & 94.24 & 92.46 & 90.34 \\
Xception & Accuracy & 93.85 & 95.30 & 95.86 & 92.06 & 92.17 \\
 & Macro-F1 & 93.83 & 95.52 & 95.98 & 92.15 & 91.92 \\
\bottomrule\end{tabular*}\end{table}
\begin{table}[!htbp]\centering\small
\caption{PMRAM under fixed BRISC2025 recipes. Test accuracy and macro-F1 (\%) by training seed. The last column gives the mean and sample SD.}\begin{tabular*}{\linewidth}{@{\extracolsep{\fill}}llrrrrrr@{}}\toprule
Model & Metric & 1 & 10 & 11 & 100 & 110 & Mean $\pm$ SD \\\midrule
PMSLK-Net-50/70 & Accuracy & 91.91 & 94.47 & 92.77 & 91.49 & 92.77 & 92.68 $\pm$ 1.14 \\
 & Macro-F1 & 91.83 & 94.38 & 92.62 & 91.32 & 92.64 & 92.56 $\pm$ 1.16 \\
PMSLK-Net before pruning & Accuracy & 83.83 & 87.66 & 90.21 & 88.51 & 84.68 & 86.98 $\pm$ 2.67 \\
 & Macro-F1 & 83.56 & 86.96 & 90.17 & 88.43 & 84.18 & 86.66 $\pm$ 2.80 \\
Inception-ResNet-v2 & Accuracy & 91.49 & 93.62 & 92.34 & 90.21 & 91.06 & 91.74 $\pm$ 1.30 \\
 & Macro-F1 & 91.34 & 93.47 & 92.20 & 89.92 & 90.87 & 91.56 $\pm$ 1.35 \\
DenseNet-121 & Accuracy & 91.49 & 93.62 & 87.23 & 92.34 & 90.21 & 90.98 $\pm$ 2.43 \\
 & Macro-F1 & 91.25 & 93.63 & 87.05 & 92.32 & 89.85 & 90.82 $\pm$ 2.53 \\
Xception & Accuracy & 84.68 & 89.36 & 88.51 & 84.26 & 89.36 & 87.23 $\pm$ 2.55 \\
 & Macro-F1 & 84.50 & 89.20 & 88.55 & 84.19 & 89.18 & 87.12 $\pm$ 2.56 \\
\bottomrule\end{tabular*}\end{table}
\begin{table}[!htbp]\centering\small
\caption{Imagenette-4 under fixed BRISC2025 recipes. Test accuracy and macro-F1 (\%) by training seed.}\begin{tabular*}{\linewidth}{@{\extracolsep{\fill}}llrrrrr@{}}\toprule
Model & Metric & 1 & 10 & 11 & 100 & 110 \\\midrule
PMSLK-Net-50/70 & Accuracy & 92.88 & 92.75 & 91.00 & 92.75 & 92.75 \\
 & Macro-F1 & 92.87 & 92.74 & 90.98 & 92.73 & 92.76 \\
PMSLK-Net before pruning & Accuracy & 88.75 & 89.50 & 90.50 & 91.63 & 90.88 \\
 & Macro-F1 & 88.69 & 89.55 & 90.55 & 91.63 & 90.91 \\
Inception-ResNet-v2 & Accuracy & 92.75 & 94.25 & 92.63 & 92.50 & 92.00 \\
 & Macro-F1 & 92.75 & 94.24 & 92.63 & 92.51 & 92.00 \\
DenseNet-121 & Accuracy & 91.13 & 89.38 & 89.38 & 90.63 & 91.63 \\
 & Macro-F1 & 91.11 & 89.45 & 89.33 & 90.65 & 91.61 \\
Xception & Accuracy & 91.25 & 93.63 & 90.75 & 94.25 & 93.25 \\
 & Macro-F1 & 91.26 & 93.63 & 90.77 & 94.25 & 93.27 \\
\bottomrule\end{tabular*}\end{table}
\begin{table}[!htbp]\centering\small
\caption{Imagewoof-4 under fixed BRISC2025 recipes. Test accuracy and macro-F1 (\%) by training seed.}\begin{tabular*}{\linewidth}{@{\extracolsep{\fill}}llrrrrr@{}}\toprule
Model & Metric & 1 & 10 & 11 & 100 & 110 \\\midrule
PMSLK-Net-50/70 & Accuracy & 79.63 & 83.13 & 82.38 & 83.50 & 82.63 \\
 & Macro-F1 & 79.64 & 83.13 & 82.33 & 83.51 & 82.63 \\
PMSLK-Net before pruning & Accuracy & 74.13 & 80.13 & 74.25 & 79.13 & 77.25 \\
 & Macro-F1 & 74.06 & 80.12 & 74.26 & 79.13 & 77.16 \\
Inception-ResNet-v2 & Accuracy & 80.88 & 80.63 & 79.63 & 81.63 & 79.13 \\
 & Macro-F1 & 80.92 & 80.61 & 79.63 & 81.67 & 79.14 \\
DenseNet-121 & Accuracy & 67.88 & 73.25 & 73.75 & 76.50 & 73.00 \\
 & Macro-F1 & 67.80 & 73.16 & 73.66 & 76.68 & 73.05 \\
Xception & Accuracy & 80.13 & 83.25 & 73.75 & 78.50 & 74.50 \\
 & Macro-F1 & 80.15 & 83.27 & 73.09 & 78.44 & 74.35 \\
\bottomrule\end{tabular*}\end{table}
\begin{table}[!htbp]\centering\small
\caption{Input sensitivity under model-specific BRISC2025 recipes. $A_{90}$ is the percentage of input area, summarized as mean $\pm$ sample SD across five runs on 128 shared images. Positive and absolute denote the gradient aggregation. The stride-8 and final rows for PMSLK-Net use the same endpoint.}\label{tab:transfer_erf}
\begin{tabular*}{\linewidth}{@{\extracolsep{\fill}}llcrr@{}}\toprule Model & Stage & Grid & Positive & Absolute \\\midrule
PMSLK-Net-50/70 & Stride 2 & 112$\times$112 & 1.312 $\pm$ 0.094 & 1.393 $\pm$ 0.054 \\
PMSLK-Net-50/70 & Stride 8 & 28$\times$28 & 12.023 $\pm$ 0.626 & 12.172 $\pm$ 0.667 \\
PMSLK-Net-50/70 & Final & 28$\times$28 & 12.023 $\pm$ 0.626 & 12.172 $\pm$ 0.667 \\
Inception-ResNet-v2 & Stride 2 & 109$\times$109 & 0.163 $\pm$ 0.004 & 0.186 $\pm$ 0.002 \\
Inception-ResNet-v2 & Stride 8 & 25$\times$25 & 6.116 $\pm$ 0.102 & 6.154 $\pm$ 0.090 \\
Inception-ResNet-v2 & Final & 5$\times$5 & 37.664 $\pm$ 1.396 & 37.801 $\pm$ 1.421 \\
DenseNet-121 & Stride 2 & 112$\times$112 & 0.071 $\pm$ 0.002 & 0.083 $\pm$ 0.001 \\
DenseNet-121 & Stride 8 & 28$\times$28 & 7.326 $\pm$ 0.165 & 7.353 $\pm$ 0.179 \\
DenseNet-121 & Final & 7$\times$7 & 62.942 $\pm$ 2.250 & 63.233 $\pm$ 2.143 \\
Xception & Stride 2 & 109$\times$109 & 0.065 $\pm$ 0.006 & 0.081 $\pm$ 0.002 \\
Xception & Stride 8 & 28$\times$28 & 1.467 $\pm$ 0.025 & 1.482 $\pm$ 0.023 \\
Xception & Final & 7$\times$7 & 46.830 $\pm$ 7.262 & 48.180 $\pm$ 8.281 \\
\bottomrule\end{tabular*}\end{table}\FloatBarrier

\section{Barcelona PBC neutrophil maturation}
\label{sec:pbc}
We used version~1 of the Barcelona PBC dataset by \citet{acevedo2020pbc}, released under \href{https://creativecommons.org/licenses/by/4.0/}{CC BY 4.0}. The source contains 17,092 images of normal peripheral blood cells. We selected images from the immature granulocyte and neutrophil folders whose filename labels specified one of the five maturation stages in Table~\ref{tab:pbc_split}. These labels define a cell morphology classification task.

Of 6,023 candidate images, three were redundant copies with the same label. One further candidate matched an image outside the five explicitly labeled groups and was excluded. We compared decoded RGB dimensions and pixels before resizing. Using seed~42, we first held out a stratified test set and then took a stratified validation set from the remaining images. No exact pixel match occurred across the three partitions. Patient identifiers were unavailable, so this split and its performance estimates are at image level.

\begin{table}[!htbp]\centering
\caption{Barcelona PBC image counts by maturation stage.}\label{tab:pbc_split}
\begin{tabular*}{.82\linewidth}{@{\extracolsep{\fill}}lrrrr@{}}\toprule Stage & Candidates & Training & Validation & Test \\\midrule
Promyelocyte & 592 & 393 & 98 & 98 \\
Myelocyte & 1,137 & 757 & 190 & 190 \\
Metamyelocyte & 1,015 & 677 & 169 & 169 \\
Band neutrophil & 1,633 & 1,088 & 272 & 272 \\
Segmented neutrophil & 1,646 & 1,097 & 274 & 275 \\
\midrule Total & 6,023 & 4,012 & 1,003 & 1,004 \\\bottomrule
\end{tabular*}\end{table}

We used RGB inputs at $224\times224$ with intensities scaled to $[0,1]$. All models started from random initialization and used no data augmentation. The three baselines used the fixed model-specific recipes listed in Section~S16. The five-output PMSLK-Net has 10,845,413 parameters. It used AdamW (0.001, batch 64, zero weight decay), followed by selective 50/70 pruning and fixed-mask retraining with a new AdamW optimizer (0.0001, batch 64, zero weight decay). Checkpoints minimized raw validation loss. Early stopping monitored five-epoch moving-average validation loss with patience ten, within a 500-epoch limit. Test evaluation used FP32.

\begin{table}[!htbp]\centering
\caption{Barcelona PBC test scores (\%) for each seed. The same 1,004 test images were evaluated in every run. The last column gives the mean and sample SD.}\label{tab:pbc_seed}
\begin{tabular*}{\linewidth}{@{\extracolsep{\fill}}llrrrrrr@{}}\toprule
Model or state & Metric & 1 & 10 & 11 & 100 & 110 & Mean $\pm$ SD \\\midrule
PMSLK-Net-50/70 & Accuracy & 81.87 & 81.27 & 80.28 & 83.57 & 82.87 & 81.97 $\pm$ 1.29 \\
 & Macro-F1 & 80.71 & 81.38 & 79.33 & 82.99 & 81.75 & 81.23 $\pm$ 1.35 \\
PMSLK-Net before pruning & Accuracy & 70.82 & 57.37 & 58.57 & 73.61 & 77.79 & 67.63 $\pm$ 9.17 \\
 & Macro-F1 & 68.88 & 51.79 & 53.05 & 73.94 & 76.72 & 64.88 $\pm$ 11.72 \\
PMSLK-Net after masking & Accuracy & 56.27 & 35.06 & 55.38 & 67.83 & 65.64 & 56.04 $\pm$ 12.96 \\
 & Macro-F1 & 45.04 & 17.77 & 44.11 & 64.10 & 62.47 & 46.70 $\pm$ 18.70 \\
Inception-ResNet-v2 & Accuracy & 80.78 & 79.88 & 79.18 & 79.38 & 81.18 & 80.08 $\pm$ 0.87 \\
 & Macro-F1 & 80.47 & 79.29 & 78.57 & 79.02 & 80.37 & 79.54 $\pm$ 0.84 \\
DenseNet-121 & Accuracy & 70.42 & 65.64 & 68.82 & 78.09 & 72.31 & 71.06 $\pm$ 4.63 \\
 & Macro-F1 & 69.88 & 60.81 & 65.19 & 76.22 & 69.89 & 68.40 $\pm$ 5.77 \\
Xception & Accuracy & 74.70 & 69.92 & 70.12 & 70.52 & 69.02 & 70.86 $\pm$ 2.22 \\
 & Macro-F1 & 72.21 & 67.08 & 68.59 & 68.70 & 68.89 & 69.09 $\pm$ 1.88 \\
\bottomrule\end{tabular*}\end{table}
\FloatBarrier

\section{Filter pruning at matched branch targets}
\label{sec:filter_ablation}
We paired the two pruning methods by seed (1, 10, 11, 100, and 110) and by the target percentages for the $9\times9$ and $15\times15$ branches. Unstructured pruning removed individual weights within each branch (Section~S3). Filter pruning removed entire output channels. We rounded the number of filters to remove to the nearest integer in each stage, where the original branch widths were 32, 64, and 128. We removed the corresponding batch-normalization channels and the matching input columns of the $1\times1$ fusion convolution. The fusion output widths stayed fixed.

Each compact network inherited the surviving weights from the same dense checkpoint used for its paired comparison. Retraining used a new AdamW optimizer (constant learning rate $10^{-4}$, zero weight decay, batch size 64). We selected the checkpoint with the lowest raw validation loss and evaluated it in FP32 on the same 894 BRISC2025 test images. Equal branch targets can leave different numbers of parameters because filters are removed in whole units and narrowing a branch also removes parameters from the following layers. Main Table~4 reports accuracy, macro-F1, retained parameters, dense MACs, and paired differences at all four targets. Weight pruning keeps all 10.845M parameter positions allocated at each target.

\endgroup

\end{document}